\pdfoutput=1
\documentclass[10pt,journal,compsoc]{IEEEtran}
\usepackage[nocompress]{cite}
\usepackage{amsmath,amssymb,bm}
\usepackage{graphicx}
\usepackage{tikz,pifont}
\usetikzlibrary{positioning,fit,backgrounds,calc,arrows.meta,decorations.pathreplacing}
\definecolor{cRec}{HTML}{2E6FAD}   %
\definecolor{cPca}{HTML}{3C8D5A}   %
\definecolor{cUnc}{HTML}{C0662B}   %
\definecolor{cRisk}{HTML}{7A4FA0}  %
\definecolor{cGrey}{HTML}{5B6270}
\definecolor{cAno}{HTML}{C8343A}
\tikzset{
  blk/.style={draw=#1, fill=#1!8, rounded corners=2pt, line width=0.7pt, align=center, font=\footnotesize, inner sep=3pt},
  blk/.default=cGrey,
  arr/.style={-{Stealth[length=2.2mm]}, line width=0.7pt, draw=#1},
  arr/.default=cGrey,
  lbl/.style={font=\scriptsize, text=cGrey, align=center},
  ttl/.style={font=\small\bfseries, anchor=west},
}
\usepackage{booktabs,multirow}
\usepackage{algorithm}
\usepackage{algpseudocode}
\usepackage{adjustbox}
\usepackage{latexml}
\newcommand{\fitbox}[1]{\adjustbox{max width=\linewidth}{#1}}
\iflatexml\renewcommand{\fitbox}[1]{#1}\fi   %
\usepackage[table]{xcolor}
\usepackage[hidelinks]{hyperref}
\usepackage[capitalise,noabbrev]{cleveref}
\crefname{figure}{Fig.}{Figs.}\Crefname{figure}{Fig.}{Figs.}
\crefformat{equation}{Eq.~(#2#1#3)}\Crefformat{equation}{Equation~(#2#1#3)}\crefrangeformat{equation}{Eqs.~(#3#1#4)--(#5#2#6)}
\usepackage{xspace}
\newcommand{\afs}{AFS\xspace}
\newcommand{\rftfmasked}{3.7\,\%}
\newcommand{\rftffigF}{32}
\newcommand{\rftfrandvus}{94.0 (VUS-PR 97.7)}
\iflatexml
\renewcommand{\thesection}{\arabic{section}}

\renewcommand{\thetable}{\arabic{table}}
\fi
\begin{document}
\title{Predicting Anomaly Scores, Not Signals:\\ Anomaly Future Score for Multivariate Time Series Anomaly Prediction}

\iflatexml
\author{Julián Luengo, Alberto D. Cencillo, Leonardo Concepción, Isaac Triguero\thanks{This work has been submitted to the IEEE for possible publication. Copyright may be transferred without notice, after which this version may no longer be accessible. J. Luengo (corresponding author) and I. Triguero are with the Department of Computer Science and Artificial Intelligence (DECSAI) and the Andalusian Research Institute in Data Science and Computational Intelligence (DaSCI), University of Granada, Granada 18071, Spain. E-mail: julianlm@decsai.ugr.es, triguero@decsai.ugr.es. A. D. Cencillo and L. Concepción are with the Andalusian Research Institute in Data Science and Computational Intelligence (DaSCI), University of Granada, Granada 18071, Spain. E-mail: albertodiazcen@ugr.es, leonar2cp@ugr.es.}}
\else
\author{Julián~Luengo,
        Alberto~D.~Cencillo,
        Leonardo~Concepción,
        and~Isaac~Triguero%
\IEEEcompsocitemizethanks{\IEEEcompsocthanksitem This work has been submitted to the IEEE for possible publication. Copyright may be transferred without notice, after which this version may no longer be accessible.
\IEEEcompsocthanksitem J. Luengo (corresponding author) and I. Triguero are with the Department of Computer Science and Artificial Intelligence (DECSAI) and the Andalusian Research Institute in Data Science and Computational Intelligence (DaSCI), University of Granada, Granada 18071, Spain.\protect\\
E-mail: julianlm@decsai.ugr.es, triguero@decsai.ugr.es
\IEEEcompsocthanksitem A. D. Cencillo and L. Concepción are with the Andalusian Research Institute in Data Science and Computational Intelligence (DaSCI), University of Granada, Granada 18071, Spain.\protect\\
E-mail: albertodiazcen@ugr.es, leonar2cp@ugr.es}}
\fi

\markboth{Preprint. Submitted to IEEE Transactions on Knowledge and Data Engineering}%
{Luengo \MakeLowercase{\textit{et al.}}: Predicting Anomaly Scores, Not Signals}

\IEEEtitleabstractindextext{%
\begin{abstract}
Time series anomaly prediction estimates, from the recent history of a multivariate signal, how likely each future step is to be anomalous. Most unsupervised methods forecast the future values of the signal and derive the risk from them, without measuring whether the system is already behaving abnormally. However, in the benchmarks used to compare them, most anomalous steps belong to an anomaly that has already started, and no method has been compared with holding the current score of a detector. In this work, we present the Anomaly Future Score (\afs), which predicts the future anomaly score directly. \afs adds the forecast scores of two state detectors fitted to the training data and the score expected from a forecasting detector, without labels or synthetic anomalies. On fifteen datasets, \afs obtains the best average rank among twelve methods in VUS-ROC and point-wise AUC-ROC. Adding the expected forecasting score to the standardised held score of five other detectors brings them to the level of \afs. We also find that held-score baselines outperform earlier predictors on average but degrade faster than \afs as the horizon grows, and that anomalies starting after a normal history are predicted close to chance by every method.
\end{abstract}

}

\maketitle
\IEEEdisplaynontitleabstractindextext
\IEEEpeerreviewmaketitle

\IEEEraisesectionheading{\section{Introduction}\label{sec:intro}}

\IEEEPARstart{M}{onitoring} systems in industry, IT operations, spacecraft telemetry, critical infrastructures or large scientific facilities such as particle accelerators produce multivariate time series, in which anomalies usually signal faults, attacks or degradations. Time series anomaly \emph{detection} (TSAD) flags anomalous points once they have already been observed \cite{schmidl2022anomaly}. Time series anomaly \emph{prediction} (TSAP), however, tackles a harder problem that is also more useful for an operator: given the observations up to a forecasting origin $o$, it estimates how likely each of the next $F$ steps is to be anomalous. A good predictor provides an early warning and leaves time to act \cite{jhin2023precursor}.

Unsupervised TSAP methods proposed in the specialised literature follow two main approaches. Some of them predict whether the next window will contain anomalies, such as PAD \cite{jhin2023precursor}, IGCL \cite{zhao2025igcl} and FCM \cite{zhao2024fcm}. Others forecast the future signal and derive the risk from that forecast. A2P applies an anomaly detector to it \cite{a2p}, RED-F compares it with the forecast of a reconstructed normal baseline \cite{chen2025redf}, and EVOLVE, a recent method that reports the best results among them, uses the disagreement among several sampled trajectories \cite{evolve}. Therefore, in most of these methods the risk is a by-product of a forecast, and the state of the system at the origin is not measured with a detector trained on normal data. Some of them also depend on synthetic anomalies or on thresholds set with information from the test set. In addition, each method has been proposed with its own data and protocol, and none of them has been compared with the simplest reference, which is to hold the current score of a detector over the horizon. As a result, it is not known how much of what these methods achieve comes from anticipating a change and how much from recognising an anomaly that is already under way.

In this work, we present the Anomaly Future Score (\afs), which predicts the anomaly score of the future steps instead of their values. A future step can receive a high score for two reasons, namely that the system is already in an unusual state or that the observation will differ from what a forecast expects. \afs estimates both of them without applying a detector to a forecast of the signal (\cref{fig:afs}). First, two detectors trained on normal data score the recent history. Then, a risk head forecasts how these scores will evolve over the horizon, and a forecasting head provides the error that a forecast of each step is expected to make. Predicting the output of a detector has precedents, which are reviewed in \cref{sec:methods}. \afs makes it the core of an anomaly predictor without labels or synthetic anomalies.

Since there is still no standard protocol for TSAP, we adopt the one under which the earlier methods have been compared with the same data and evaluation code \cite{evolve}, and we extend it to the fifteen single-series multivariate datasets of the TAB benchmark \cite{tab2025}. \afs obtains the best average rank among twelve methods in VUS-ROC and in point-wise AUC-ROC, and adding the score expected from a forecasting detector to the standardised held score of five other detectors brings them close to it. The evaluation also reveals two properties of the task that affect every method. Holding the score of a detector obtains a higher mean VUS-ROC than the earlier predictors, and once the lead time is controlled, no method predicts the anomalies that start after a normal history much above chance.

The main contributions of this work are the following:
\begin{itemize}
\item We formulate unsupervised TSAP as the prediction of the anomaly scores that detectors trained on normal data will assign to each step of the horizon. The predicted risk is the forecast score of a detector of the current state plus the score expected from a forecasting detector. This formulation needs neither labels nor synthetic anomalies, and it can be applied to any detector trained on normal data.
\item We propose \afs as its default instance, with two state detectors, a risk head whose monotone persistence term has a learned correction bounded by construction, and a single set of hyperparameters for datasets with 1 to 72 channels.
\item We analyse the behaviour of twelve methods run under the same conditions on fifteen datasets, with chance levels, held-score baselines, the point-wise AUC and the separation of the anomalies under way from those that start within the horizon. This analysis shows how much of each result is explained by the state of the history and what remains open. The supplementary material contains further analyses and a case study in a particle accelerator.
\end{itemize}

The rest of this paper is organised as follows. \Cref{sec:related} formulates the problem, reviews the related work and describes the evaluation protocol. \Cref{sec:method} describes \afs. Next, \cref{sec:setup} presents the experimental framework and \cref{sec:results} analyses the results. Finally, in \cref{sec:discussion} some concluding remarks are pointed out.

\section{Background and related work}\label{sec:related}

This section formulates the anomaly prediction problem (\cref{sec:problem}), reviews the related methods (\cref{sec:methods}) and describes the evaluation protocol (\cref{sec:protocol}).

\subsection{Problem formulation}\label{sec:problem}

We consider a multivariate time series $\bm{x}_1,\dots,\bm{x}_n$, with $\bm{x}_t\in\mathbb{R}^C$, that has a training part, unlabelled and treated as normal, and a test part with point-wise anomaly labels $y_t\in\{0,1\}$, which are used only for evaluation. We write $\bm{x}_{a:b}=(\bm{x}_a,\dots,\bm{x}_b)$ for a segment and $x_{c,t}$ for the value of channel $c$. At a forecasting origin $o$, which is the last observed step, a predictor receives the history window $X_o=\bm{x}_{o-T+1:o}\in\mathbb{R}^{C\times T}$ and outputs a risk $\hat R(o+\tau)\in\mathbb{R}$ for each step $\tau=1,\dots,F$ of the horizon. The risk is a score that is higher for the steps that are more likely to be anomalous, and it is not necessarily a probability.

By the law of total probability, the probability that a future step is anomalous can be split into two terms,
\begin{equation}\label{eq:decomp}
\Pr(y_{o+\tau}=1\mid X_o)=\underbrace{\pi(o)\,\rho_\tau(o)}_{\text{persistence}}+\underbrace{(1-\pi(o))\,h_\tau(o)}_{\text{onset}},
\end{equation}
where $\pi(o)=\Pr(y_o=1\mid X_o)$ is the probability that the system is already in an anomalous state at the origin, $\rho_\tau(o)=\Pr(y_{o+\tau}=1\mid y_o=1,X_o)$ is the probability that the anomalous state is also present $\tau$ steps later, and $h_\tau(o)=\Pr(y_{o+\tau}=1\mid y_o=0,X_o)$ is the probability that step $o+\tau$ is anomalous although the origin is normal. The first term depends on recognising the current state, which is the task for which detectors trained on normal data are designed, while the second one requires anticipating a change.

\subsection{Anomaly detection and prediction methods}\label{sec:methods}

Unsupervised TSAD methods learn a model of the normal behaviour and score the deviations from it by means of reconstruction \cite{audibert2020usad,tuli2022tranad}, forecasting error \cite{hundman2018lstm}, likelihood \cite{su2019omni}, association discrepancy \cite{xu2022anomalytransformer} or the geometry of self-supervised embeddings \cite{cencillo2026vace}. Linear subspace methods remain strong and cheap baselines \cite{ku1995dpca,liu2024elephant}, and the masked reconstruction of patches is used as an anomaly score by time series foundation models \cite{goswami2024moment}. Benchmarks such as TSB-AD and TAB have shown that many of the reported gains disappear under a careful evaluation \cite{liu2024elephant,tab2025}. \afs reuses masked reconstruction and a normal subspace as components of a predictor.

Anomaly prediction, that is, the estimation of $\hat R(o+\tau)$ from $X_o$, has received much less attention. Precursor-of-anomaly detection (PAD) \cite{jhin2023precursor} trains, jointly with an anomaly classifier, a branch that only sees the current window and is distilled to reproduce the output of the classifier on the next window. A2P \cite{a2p} forecasts the future values with the help of anomaly prompts and detects the anomalies in the forecast. IGCL \cite{zhao2025igcl} contrasts normal windows with generated anomalous ones, while TAP \cite{hu2026tap} combines adaptive period modelling with dual representation learning. FCM \cite{zhao2024fcm} scores the observation jointly with a forecast of its future context, and RED-F \cite{chen2025redf} compares the forecast of the current window with that of a reconstructed normal baseline. Other approaches adapt foundation models \cite{hassan2025f2a}, learn latent predictive representations \cite{he2026scjepa} or combine forward forecasting with backward reconstruction \cite{olmos2026proactive}. EVOLVE \cite{evolve} builds perturbations through an adaptive prototype memory and estimates the risk from the disagreement among the decoded trajectories, outperforming PAD, A2P, IGCL, TAP, FCM and RED-F on six benchmarks. Most of these methods derive the risk from a forecast of the signal or of its representation.

Two recent works are the closest to our approach. Aoki et al. \cite{aoki2026outlier} fit a recurrent model to the outlier scores of a detector and forecast their future values without labels, evaluating it on synthetic and perturbed univariate and bivariate series without baselines. FATE \cite{kang2026fate} uses the disagreement among an ensemble of forecasters as a precursor score and evaluates it with a lead-time-aware metric on five datasets. \afs shares the idea of the former and is related to the latter. Its risk is the forecast of the scores of detectors trained on normal data, to which the expected error of a single heteroscedastic forecaster is added \cite{zhu2017deep}. Its forecast also has an explicit and bounded persistence term. Outside anomaly prediction, prognostics extrapolates unsupervised health indicators \cite{malhotra2016multisensor,lei2018prognostics}, and process monitoring forecasts fault magnitudes from a principal component model \cite{li2010prognosis}.

\subsection{Evaluation protocol}\label{sec:protocol}

We must point out that there is still no standard protocol for TSAP in the specialised literature, nor a fixed collection of benchmarks, since each method uses its own datasets. PAD and IGCL predict whether the next window will contain anomalies \cite{jhin2023precursor,zhao2025igcl}, while FCM shifts the labels of each event to the preceding window and keeps only its first window \cite{zhao2024fcm}. On the other hand, A2P detects the anomalies on a forecast of the signal \cite{a2p}, and its thresholds, like those of FCM and FATE \cite{kang2026fate}, are set with information from the test set. In this work, we have adopted the most comprehensive protocol that we have found in the recent literature \cite{evolve}, for three reasons. First, it is the only one under which the six earlier methods have been compared with the same data and evaluation code, which allows us to check our results against the published ones (\cref{tab:stats}). Second, it requires a risk for every step of four horizons, the most general output, since the label of a window can be derived from these risks. Finally, its metrics do not need a threshold, and its datasets, splits and evaluation code are those of TAB \cite{tab2025}.

In this protocol, each history window contains $T=96$ observations and the origins $o_k=T+kF$, $k=0,1,\dots$, are placed so that consecutive horizons cover the test series without overlap and the concatenated risks form one score per test step. The horizons are $F\in\{32,64,128,192\}$, and the last 20\,\% of the training part is used as validation split. Performance is measured on the resulting score series by means of the volume under the surface of the range-based ROC and PR curves (VUS-ROC and VUS-PR) \cite{paparrizos2022vus}. They are computed with the evaluation code of TAB distributed with EVOLVE, which also reports the affiliation F1 \cite{huet2022affiliation}.

However, this protocol has some weaknesses. The VUS window is set to twice the median length of the test anomalies, that is, from the test labels, and the affiliation F1 is computed at the best of 50 thresholds chosen on the same labels. The range-based VUS also gives credit to the scores near an event. In addition, the results of EVOLVE come from a single seed on six datasets, without chance levels, and the protocol does not separate the anomalies already under way at the origin from those that start within the horizon. These weaknesses are addressed in \cref{sec:setup,sec:results}.

\section{Anomaly Future Score}\label{sec:method}

\begin{figure*}[t]
\centering
\iflatexml\includegraphics[width=\textwidth]{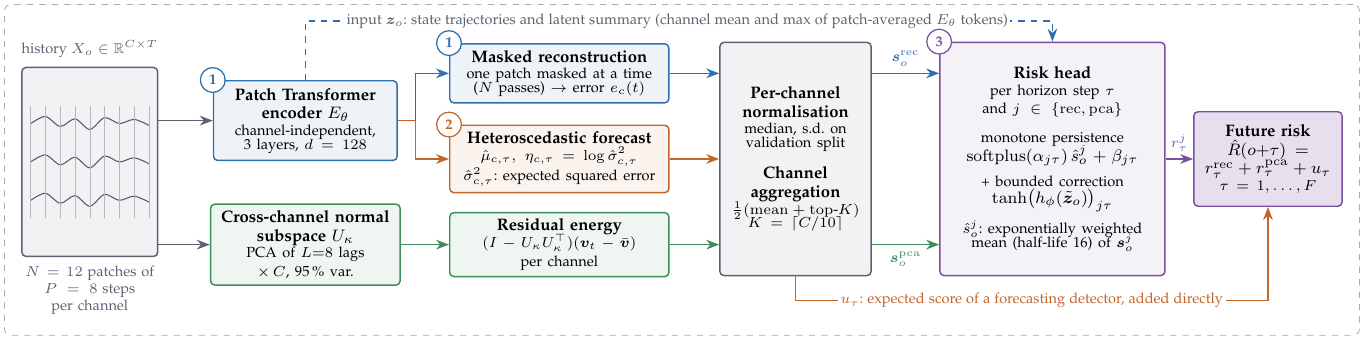}\else
\resizebox{\textwidth}{!}{%
\begin{tikzpicture}[x=1cm,y=1cm]

\node[blk=cGrey, minimum width=2.3cm, minimum height=3.2cm] (inp) at (1.25,-0.05) {};
\begin{scope}[shift={(0.25,-1.15)}]
  \foreach \yy in {1.75,1.1,0.45} {
    \draw[cGrey!90!black, line width=0.5pt, smooth] plot coordinates {(0,\yy) (0.25,\yy+0.12) (0.5,\yy-0.05) (0.75,\yy+0.08) (1.0,\yy-0.1) (1.25,\yy+0.1) (1.5,\yy) (1.75,\yy+0.07) (2.0,\yy-0.03)};
  }
  \foreach \k in {0,...,8} { \draw[cGrey!45, line width=0.3pt] (0.25*\k,0.15) -- (0.25*\k,2.05); }
\end{scope}
\node[lbl, above=1pt of inp] {history $X_o\in\mathbb{R}^{C\times T}$};
\node[lbl, below=1pt of inp, text width=2.6cm] {$N=12$ patches of\\ $P=8$ steps per channel};

\node[blk=cRec, text width=2.9cm, minimum height=1.35cm] (enc) at (4.9,0.65)
  {\textbf{Patch Transformer}\\ \textbf{encoder} $E_\theta$\\[-1pt] {\scriptsize channel-independent,}\\[-2.5pt] {\scriptsize 3 layers, $d=128$}};
\node[blk=cPca, text width=3.0cm, minimum height=1.15cm] (pca) at (4.9,-1.45)
  {\textbf{Cross-channel normal}\\ \textbf{subspace} $U_\kappa$\\[-1pt] {\scriptsize PCA of $L{=}8$ lags $\times\,C$, 95\,\% var.}};
\draw[arr] (inp.east |- enc.west) -- (enc.west);
\draw[arr] (inp.east |- pca.west) -- (pca.west);

\node[blk=cRec, text width=3.5cm, minimum height=1.0cm] (rec) at (9.2,1.45)
  {\textbf{Masked reconstruction}\\[-1pt] {\scriptsize one patch masked at a time}\\[-2.5pt] {\scriptsize ($N$ passes) $\to$ error $e_c(t)$}};
\node[blk=cUnc, text width=3.5cm, minimum height=1.0cm] (fc) at (9.2,0.0)
  {\textbf{Heteroscedastic forecast}\\[-1pt] {\scriptsize $\hat\mu_{c,\tau},\ \eta_{c,\tau}=\log\hat\sigma^2_{c,\tau}$}\\[0.5pt] {\scriptsize $\hat\sigma^2_{c,\tau}$: expected squared error}};
\node[blk=cPca, text width=3.5cm, minimum height=1.0cm] (res) at (9.2,-1.45)
  {\textbf{Residual energy}\\[-1pt] {\scriptsize $(I-U_\kappa U_\kappa^{\top})(\bm v_t-\bar{\bm v})$ per channel}};
\draw[arr=cRec] (enc.east) -- ++(0.3,0) |- (rec.west);
\draw[arr=cUnc] (enc.east) -- ++(0.3,0) |- (fc.west);
\draw[arr=cPca] (pca.east) -- (res.west);

\node[blk=cGrey, text width=2.35cm, minimum height=3.95cm] (cal) at (13.2,0.0)
  {\textbf{Per-channel}\\ \textbf{normalisation}\\[-1pt] {\scriptsize median, s.d. on}\\[-2.5pt] {\scriptsize validation split}\\[6pt]
   \textbf{Channel}\\ \textbf{aggregation}\\[-1pt] {\scriptsize $\tfrac12(\mathrm{mean}+\mathrm{top}\text{-}K)$}\\[-2.5pt] {\scriptsize $K=\lceil C/10\rceil$}};
\draw[arr=cRec] (rec.east) -- (rec.east -| cal.west);
\draw[arr=cUnc] (fc.east) -- (fc.east -| cal.west);
\draw[arr=cPca] (res.east) -- (res.east -| cal.west);

\node[blk=cRisk, minimum height=3.95cm, text width=3.6cm] (risk) at (17.55,0.0)
  {\textbf{Risk head}\\[-1pt] {\scriptsize per horizon step $\tau$ and $j\in\{\mathrm{rec},\mathrm{pca}\}$}\\[5pt]
   {\scriptsize monotone persistence}\\[-1pt]
   $\mathrm{softplus}(\alpha_{j\tau})\,\hat s^{j}_{o}+\beta_{j\tau}$\\[3pt]
   {\scriptsize + bounded correction}\\[-1pt]
   $\tanh\!\big(h_\phi(\tilde{\bm z}_o)\big)_{j\tau}$\\[4pt]
   {\scriptsize $\hat s^j_o$: exponentially weighted}\\[-2.5pt]
   {\scriptsize mean (half-life 16) of $\bm s^j_o$}};
\draw[arr=cRec] (rec.east -| cal.east) -- node[above, font=\scriptsize, text=cRec] {$\bm s^{\mathrm{rec}}_{o}$} (rec.east -| risk.west);
\draw[arr=cPca] (res.east -| cal.east) -- node[below, font=\scriptsize, text=cPca] {$\bm s^{\mathrm{pca}}_{o}$} (res.east -| risk.west);

\node[blk=cRisk, fill=cRisk!18, minimum height=1.6cm, text width=2.3cm] (out) at (21.2,0.0)
  {\textbf{Future risk}\\ $\hat R(o{+}\tau)=$\\ $r^{\mathrm{rec}}_\tau+r^{\mathrm{pca}}_\tau+u_\tau$\\[-1pt] {\scriptsize $\tau=1,\dots,F$}};
\draw[arr=cRisk] (risk.east) -- node[above, font=\scriptsize, text=cRisk] {$r^{j}_\tau$} (out.west);
\draw[arr=cUnc] (cal.south) -- (cal.south |- 0,-2.4) -| (out.south);
\node[lbl, text=cUnc, fill=white, inner sep=1.5pt] at (17.2,-2.4) {$u_\tau$: expected score of a forecasting detector, added directly};

\draw[arr=cRec, dashed] (enc.north) -- ++(0,1.0) -| (risk.north);
\node[lbl, fill=white, inner sep=1pt] at (11.2,2.33) {input $\bm z_o$: state trajectories and latent summary (channel mean and max of patch-averaged $E_\theta$ tokens)};

\tikzset{stg/.style={circle, draw=#1, fill=white, text=#1, line width=0.6pt, inner sep=0.6pt, minimum size=4.2mm, font=\scriptsize\bfseries}}
\node[stg=cRec]  at (enc.north west) {1};
\node[stg=cRec]  at (rec.north west) {1};
\node[stg=cUnc]  at (fc.north west)  {2};
\node[stg=cRisk] at (risk.north west) {3};

\begin{scope}[on background layer]
  \node[draw=cGrey!55, dashed, rounded corners=3pt, fit=(inp)(out)(cal)(pca)(res)(risk), inner sep=8pt, yshift=-3pt, minimum height=5.6cm] (box) {};
\end{scope}
\end{tikzpicture}}\fi
\caption{Architecture of the Anomaly Future Score. A patch Transformer and a cross-channel subspace give two state trajectories over the history, and a heteroscedastic head predicts the future uncertainty. The risk head forecasts each state score over the horizon as a persistence term plus a bounded correction, and the uncertainty is added. Circled numbers: training stages, all on normal data without labels.}\label{fig:afs}
\end{figure*}

The design of \afs, summarised in \cref{fig:afs}, follows \cref{eq:decomp}. Two detectors trained on normal data measure the current state and play the role of $\pi$, and a risk head forecasts how that state will evolve along the horizon, which is the counterpart of $\rho_\tau$. A third score looks forward instead. It is the error that a forecast of the continuation is expected to make, that is, the score that a forecasting detector would assign to each future step, and it does not require the state to have changed already. Since no labels are available, \afs works with anomaly scores rather than with probabilities: it forecasts the scores that the detectors will assign to the future steps, and it adds the three components once each of them has been standardised. Any detector trained on normal data can provide the state term, as we do in \cref{sec:ablation} with five other detectors.

Every channel is standardised with the mean and standard deviation of the training split. For channel $c$, the history $X_{o,c}=x_{c,o-T+1:o}$ is split into $N=T/P=12$ non-overlapping patches $\bm q_{o,c,n}\in\mathbb{R}^P$ of $P=8$ steps, with $n=1,\dots,N$, and $n(t)$ denotes the patch that contains step $t$. The two state streams are indexed by $j\in\{\mathrm{rec},\mathrm{pca}\}$.

Next, we describe the two state detectors (\cref{sec:det-rec,sec:det-pca}), the normalisation of their scores (\cref{sec:norm}), the future uncertainty (\cref{sec:unc}), the risk head (\cref{sec:risk}), and the output, training and inference (\cref{sec:output}).

\subsection{State detector 1: masked patch reconstruction}\label{sec:det-rec}

A patch Transformer encoder $E_\theta$ \cite{nie2023patchtst} processes each channel independently. Given a set $\mathcal{M}\subseteq\{1,\dots,N\}$ of masked patches, the input token of patch $n$ is $W\bm q_{o,c,n}+\bm p_n$ if $n\notin\mathcal{M}$ and $\bm m+\bm p_n$ otherwise, where $W\in\mathbb{R}^{d\times P}$ is a linear embedding, $\bm p_n$ is a learned positional embedding and $\bm m$ is a learned mask token, with $d=128$. Three pre-norm Transformer layers, with 8 heads, a feed-forward width of 256 and dropout 0.1, produce the tokens $H=E_\theta(X_{o,c};\mathcal{M})\in\mathbb{R}^{N\times d}$, and a linear head $g:\mathbb{R}^d\to\mathbb{R}^P$ maps each token $n$ back to its patch. With $\hat{\bm q}^{\mathcal{M}}_{o,c,n}=g\big(E_\theta(X_{o,c};\mathcal{M})_n\big)$, $E_\theta$ and $g$ are trained by masked reconstruction \cite{he2022mae} on batches $\mathcal{B}$ of random windows and channels of the training split, in which each patch is masked independently with probability 0.4, by minimising the mean squared error over the set $\mathcal{M}_{\mathcal{B}}$ of all the masked patches of the batch,
\begin{equation}\label{eq:lrec}
\mathcal{L}_{\mathrm{rec}}(\theta,g)=\frac{1}{P\,|\mathcal{M}_{\mathcal{B}}|}\sum_{(o,c,n)\in\mathcal{M}_{\mathcal{B}}}\big\lVert\hat{\bm q}^{\mathcal{M}}_{o,c,n}-\bm q_{o,c,n}\big\rVert^2.
\end{equation}

In order to score a window, each patch is masked in turn and reconstructed from the other patches of the same window, which requires $N$ forward passes that are run as one batch. Let $\hat x_{c,t}$ be the reconstruction of $x_{c,t}$ obtained with $\mathcal{M}=\{n(t)\}$. The point-wise score of channel $c$ is the log squared error
\begin{equation}\label{eq:erec}
e_c(t)=\log\big((\hat x_{c,t}-x_{c,t})^2+\epsilon\big),\qquad\epsilon=10^{-6}.
\end{equation}
Only the data inside the window are used.

\subsection{State detector 2: cross-channel normal subspace}\label{sec:det-pca}

The second detector of \afs is a linear model of the normal cross-channel behaviour. The vector $\bm{v}_t=\mathrm{vec}(\bm{x}_{t-L+1:t})\in\mathbb{R}^{LC}$ stacks the last $L=8$ observations of all the channels. We compute the mean $\bar{\bm v}$ of up to $2\cdot10^5$ such vectors drawn from the training split and the eigendecomposition $U\Lambda U^\top$ of their covariance matrix, with eigenvalues $\lambda_1\ge\lambda_2\ge\dots$. The normal subspace is spanned by the first $\kappa$ eigenvectors $U_\kappa$, where $\kappa$ is the smallest number that retains 95\,\% of the variance, $\sum_{i\le\kappa}\lambda_i\ge0.95\sum_i\lambda_i$. The residual $\bm{\delta}_t=(I-U_\kappa U_\kappa^\top)(\bm{v}_t-\bar{\bm v})$ is squared and averaged over the $L$ lags of each channel,
\begin{equation}\label{eq:epca}
p_c(t)=\log\Big(\tfrac1L\textstyle\sum_{\ell=1}^{L}\delta_{t,(\ell,c)}^2+\epsilon\Big),
\end{equation}
which is large when the recent values of channel $c$ break their normal correlations with the other channels. Only the vectors that lie entirely inside the history window are used, and the first $L-1$ steps take the score of step $L$.

\subsection{Per-channel normalisation and channel aggregation}\label{sec:norm}

The raw scores are not comparable across channels. Therefore, each channel score is normalised with the median and standard deviation of the same score on the validation split, where the reconstruction error is computed in aligned blocks of $T$ steps, that is, $\tilde e_c(t)=(e_c(t)-m^{e}_c)/d^{e}_c$, and likewise $\tilde p_c(t)$ with $(m^{p}_c,d^{p}_c)$. Since anomalies often affect only a few channels, the normalised scores of the $C$ channels are aggregated with
\begin{equation}\label{eq:agg}
A(\bm a)=\frac12\Big(\frac1C\sum_{c=1}^{C}a_c+\frac1K\sum_{c\in\mathrm{top}_K(\bm a)}a_c\Big),
\end{equation}
which is the average of the mean and of the mean of the $K=\lceil C/10\rceil$ largest values. For $C=1$, $A$ is the identity. In this way, we obtain the point-wise state scores $s^{\mathrm{rec}}(t)=A(\tilde{\bm e}(t))$ and $s^{\mathrm{pca}}(t)=A(\tilde{\bm p}(t))$ and their trajectories over the history window, $\bm s^{j}_o=(s^{j}(o-T+1),\dots,s^{j}(o))$.

\subsection{Future uncertainty: the expected score of a forecasting detector}\label{sec:unc}

A forecasting detector scores each step by the error of its forecast \cite{hundman2018lstm}. This error is not available for the future steps, but its expected size is, since the variance that a heteroscedastic forecaster predicts for a step is the squared error that it expects to make there. \afs uses the logarithm of this predicted variance as its third forecast score \cite{zhu2017deep}, and we refer to it as the future uncertainty. It is high when the history has left the regime in which the continuation is predictable, whether or not the state detectors have reacted. The forecasting head $f$ is a network with one hidden layer of 256 units that maps the flattened tokens of each channel without masking, $\mathrm{vec}\,E_\theta(X_{o,c};\emptyset)\in\mathbb{R}^{Nd}$, to the mean $\hat\mu_{c,\tau}(o)$ and the log-variance $\eta_{c,\tau}(o)=\log\hat\sigma^2_{c,\tau}(o)$ of the next $F$ values. With $E_\theta$ frozen, it is trained with the Gaussian negative log-likelihood \cite{nix1994mean,kendall2017uncertainties} of the true continuation of the training windows,
\begin{equation}\label{eq:lunc}
\mathcal{L}_{\mathrm{unc}}(f)=\mathbb{E}_{o,c}\Big[\frac{1}{2F}\sum_{\tau=1}^{F}\Big(\eta_{c,\tau}+\big(x_{c,o+\tau}-\hat\mu_{c,\tau}\big)^2e^{-\eta_{c,\tau}}\Big)\Big],
\end{equation}
where the dependence on $o$ is omitted and $\eta$ is clipped to $[-10,10]$. The predicted log-variances are normalised per channel with their median and standard deviation $(m^{\eta}_c,d^{\eta}_c)$ over the validation origins and aggregated with \cref{eq:agg}. Then, they are standardised with the mean and standard deviation $(a_u,b_u)$ of the aggregated validation values, a single scale for all the horizon steps, which gives the uncertainty of each future step,
\begin{equation}\label{eq:unc}
u_\tau(o)=\Big(A\big(\tilde{\bm\eta}_\tau(o)\big)-a_u\Big)/b_u,\qquad \tilde\eta_{c,\tau}(o)=\frac{\eta_{c,\tau}(o)-m^{\eta}_c}{d^{\eta}_c}.
\end{equation}
Unlike sampling-based uncertainty \cite{evolve}, the head needs a single pass of the encoder.

\subsection{Risk head: forecasting the future anomaly score}\label{sec:risk}

The risk head predicts, for each future step, the state score that the detectors will assign to it. Its targets are obtained from the training split without labels, since the true continuation $\bm{x}_{o+1:o+F}$ of a training origin $o$ is known and the detectors can score it. For the reconstruction stream, the series is cut into aligned blocks of $T$ steps, and each block is scored with its own data only. The targets are standardised with the mean $a_j$ and the standard deviation $b_j$ of the training targets, $y^{j}_\tau(o)=\big(s^{j}(o+\tau)-a_j\big)/b_j$. Under the squared loss, the head estimates $\mathbb{E}[\,y^{j}_\tau(o)\mid X_o]$, which is the label-free counterpart of $\Pr(y_{o+\tau}=1\mid X_o)$ in \cref{eq:decomp}.

The input of the head is the vector $\bm z_o\in\mathbb{R}^{3T+2d}$ formed by the trajectories $\bm s^{\mathrm{rec}}_o$ and $\bm s^{\mathrm{pca}}_o$, the trajectory of the top-$K$ part of \cref{eq:agg} for the reconstruction stream, and the mean and maximum over channels of the unmasked encoder tokens averaged over patches. This vector is standardised with its training statistics and clipped to $[-5,5]$, giving $\tilde{\bm z}_o$. Since the training data are mostly normal, an unconstrained regressor never sees the high anomaly levels that matter, and it extrapolates arbitrarily to them. For this reason, we structure the prediction as a monotone persistence term plus a bounded correction,
\begin{equation}\label{eq:risk}
r^{j}_\tau(o)=\mathrm{softplus}(\alpha_{j\tau})\,\hat s^{j}_o+\beta_{j\tau}+\tanh\big(h_\phi(\tilde{\bm z}_o)\big)_{j\tau},
\end{equation}
where $\alpha_{j\tau},\beta_{j\tau}\in\mathbb{R}$ are learned for each stream and horizon step, so that the persistence of the state can change along the horizon. The network $h_\phi:\mathbb{R}^{3T+2d}\to\mathbb{R}^{2F}$ is an MLP with two hidden layers of 256 units, GELU activations and dropout 0.1, and $\hat s^{j}_o$ is the exponentially weighted mean of the trajectory, with a half-life of 16 steps, in target units,
\begin{equation}\label{eq:ewm}
\hat s^{j}_o=\frac{1}{b_j}\Big(\textstyle\sum_{i=0}^{T-1}w_i\,s^{j}(o-i)-a_j\Big),\qquad w_i=\frac{2^{-i/16}}{\sum_{i'=0}^{T-1}2^{-i'/16}}.
\end{equation}
The head is trained with the mean squared error $\mathcal{L}_{\mathrm{risk}}(\alpha,\beta,\phi)$ between $r^{j}_\tau(o)$ and $y^{j}_\tau(o)$ over both streams and all the horizon steps. Only the training origins are used, while the validation origins serve for early stopping.

Since $|\tanh(\cdot)|<1$, the risk never departs from the persistence term by more than one standard deviation of the targets, whatever the input,
\begin{equation}\label{eq:bound}
\big|\,r^{j}_\tau(o)-\mathrm{softplus}(\alpha_{j\tau})\,\hat s^{j}_o-\beta_{j\tau}\big|<1 .
\end{equation}
Up to this bounded correction, the forecast score grows with the current state at the positive rate $\mathrm{softplus}(\alpha_{j\tau})$, including state levels never seen during training. That is, the learned correction cannot reverse the order of two origins whose states differ by more than $2/\mathrm{softplus}(\alpha_{j\tau})$: if $\hat s^{j}_o-\hat s^{j}_{o'}>2/\mathrm{softplus}(\alpha_{j\tau})$, then $r^{j}_\tau(o)>r^{j}_\tau(o')$. This guarantee concerns the forecast score of each stream, so the uncertainty, which is added to them, is not bounded by it.

\subsection{Output, training and inference}\label{sec:output}

The predicted risk is the sum of the three components, all of them in standardised units,
\begin{equation}\label{eq:output}
\hat R(o+\tau)=r^{\mathrm{rec}}_\tau(o)+r^{\mathrm{pca}}_\tau(o)+u_\tau(o),\qquad \tau=1,\dots,F.
\end{equation}
The state term $r^{\mathrm{rec}}_\tau+r^{\mathrm{pca}}_\tau$ is the forecast score of the two detectors. Its simplest forecast is persistence, that is, the current score held over the horizon. With this forecast, \cref{eq:output} can be applied to the score of any detector trained on normal data, which we use in \cref{sec:ablation}.

The three training stages use only the training split, without anomaly labels, and early stopping on the validation split. First, $\mathcal{L}_{\mathrm{rec}}$ is minimised for $E_\theta$ and $g$ with AdamW, a learning rate of $10^{-3}$, a weight decay of $10^{-4}$ and batches of 512 channel windows, with validation every 500 steps, a patience of 6 and at most $4\cdot10^4$ steps. Then, $\mathcal{L}_{\mathrm{unc}}$ is minimised for $f$ with $E_\theta$ frozen, using the same optimiser, a patience of 6 and at most $2\cdot10^4$ steps. Finally, $\mathcal{L}_{\mathrm{risk}}$ is minimised for $(\alpha,\beta,\phi)$, initialised at $\alpha=\beta=0$, with batches of 512 origins, a patience of 10 epochs and at most 200 epochs, on origins taken every $\max(4,\lfloor n_{\mathrm{train}}/40000\rfloor)$ steps. All the hyperparameters are the same for every dataset and horizon.

At test time, the risk of a whole horizon is obtained from $X_o$ alone, with batched passes of the encoder per channel, $N$ with one patch masked and the others on the unmasked window. Therefore, for a given number of principal components, the cost is linear in the number of channels, and it does not depend on sampled trajectories.

\section{Experimental framework}\label{sec:setup}

This section describes the datasets and the development protocol (\cref{sec:datasets}), the compared methods (\cref{sec:compared}), and the evaluation and implementation (\cref{sec:evaluation}).

\subsection{Datasets and development protocol}\label{sec:datasets}

Since there is no fixed collection of benchmarks for TSAP, we have combined the protocol of \cref{sec:protocol} with the fifteen multivariate datasets of TAB \cite{tab2025} that consist of a single series, in the versions and with the train/test splits distributed by TAB (\cref{tab:datasets}). Six of them are the benchmarks of EVOLVE \cite{evolve}, where we use for MSL the univariate channel considered by EVOLVE, and the other nine are additional datasets. Their original sources are listed in the supplementary material. The remaining 14 multivariate datasets of TAB are collections of 2 to 48 series each, which are not covered by the protocol since it trains one model per dataset and horizon. Some datasets contain very few events (three on Genesis, and one on NYC and on DLR), and the anomalies of SWAN, ECG, CICIDS and Creditcard are mostly isolated points, which persistence cannot exploit. The training parts are used without labels and are not always free of anomalies, since TAB labels as anomalous 15.0\,\% of the training steps of SWAN and 17.4\,\% of those of ECG (\cref{tab:datasets}).

\begin{table}[t]
\centering\footnotesize\setlength{\tabcolsep}{2.5pt}
\caption{Datasets of TAB \cite{tab2025}: the six benchmarks of EVOLVE (top) and the nine additional ones. Anom.: \% of anomalous steps of the training and test parts according to the labels of TAB (--: no training labels); Events: labelled test segments; Len.: their median length.}\label{tab:datasets}
\fitbox{\begin{tabular}{lrrrrrrr}
\toprule
Dataset & Channels & Train & Anom. (\%) & Test & Anom. (\%) & Events & Len. \\
\midrule
MSL & 1 & 58{,}317 & -- & 73{,}729 & 10.53 & 36 & 121 \\
PSM & 25 & 132{,}481 & -- & 87{,}841 & 27.76 & 72 & 5 \\
SMD & 38 & 708{,}405 & -- & 708{,}420 & 4.16 & 327 & 11 \\
SWAN & 38 & 60{,}000 & 15.00 & 60{,}000 & 32.60 & 6{,}139 & 1 \\
GECCO & 9 & 69{,}260 & 1.44 & 69{,}261 & 1.05 & 22 & 23 \\
Genesis & 18 & 3{,}604 & 0.00 & 12{,}616 & 0.40 & 3 & 22 \\
\midrule
CalIt2 & 2 & 2{,}520 & 5.24 & 2{,}520 & 2.94 & 13 & 4 \\
NYC & 3 & 13{,}104 & 0.00 & 4{,}416 & 2.24 & 1 & 99 \\
ECG & 32 & 56{,}104 & 17.38 & 56{,}105 & 15.17 & 4{,}788 & 1 \\
PUMP & 44 & 76{,}901 & 0.00 & 143{,}401 & 10.05 & 6 & 1{,}129 \\
CICIDS & 72 & 85{,}115 & 2.47 & 85{,}116 & 0.09 & 70 & 1 \\
Creditcard & 29 & 142{,}403 & 0.19 & 142{,}404 & 0.16 & 204 & 1 \\
DLR & 9 & 11{,}565 & 3.63 & 11{,}565 & 0.93 & 1 & 108 \\
SMAP & 25 & 135{,}183 & 0.00 & 427{,}617 & 12.79 & 67 & 131 \\
SWaT & 51 & 495{,}000 & 0.00 & 449{,}919 & 12.14 & 35 & 444 \\
\bottomrule
\end{tabular}}
\end{table}

Since the protocol has no labelled validation data, the architecture and hyperparameters of \afs were chosen by comparing variants on the test sets of MSL, PSM and SMD, which are therefore development data. Then, the model was fixed and run on the other twelve datasets as they were added to the study. With the model fixed, we have used all fifteen datasets to examine alternative designs (supplementary material). None of them was adopted, so no component of the reported model was chosen on those twelve datasets.

\subsection{Compared methods}\label{sec:compared}

We run seven anomaly prediction methods on the fifteen datasets, with the four horizons, the three seeds and the same data, splits, origins and evaluation code as \afs. These methods are EVOLVE \cite{evolve}, A2P \cite{a2p}, FCM \cite{zhao2024fcm}, IGCL \cite{zhao2025igcl}, TAP \cite{hu2026tap}, PAD \cite{jhin2023precursor} and RED-F \cite{chen2025redf}. EVOLVE and A2P are run from their official code, and FCM uses the model of its official code, with its training loop and scoring reproduced from that code. For the other four methods, we have written our own implementations from the papers, since TAP and RED-F have no public code and the public codes of IGCL and PAD differ from the methods described in their papers (supplementary material). The two closest works \cite{aoki2026outlier,kang2026fate} provide no code, so they are not included. We also consider four TSAD models of the TSLib library \cite{wang2024tslib} distributed with TAB and EVOLVE, namely TimesNet \cite{wu2023timesnet}, PatchTST \cite{nie2023patchtst}, DLinear \cite{zeng2023dlinear} and iTransformer \cite{liu2024itransformer}, which are used as \emph{held-score} predictors. Each of them is trained by window reconstruction with its TAB adapter, scores the history window at each origin with the exponentially weighted mean of its reconstruction error (half-life of 16 steps, as in \cref{eq:ewm}), and holds that score over the horizon. These baselines are complemented with two chance levels, uniform random scores drawn at every step or once per origin, since the benchmarks for anomaly detection have been criticised for containing trivial or mislabelled anomalies \cite{wu2023flawed} and simple methods often match deep ones \cite{schmidl2022anomaly}.

None of these methods was tuned on any dataset. Each one uses its published configuration when there is one, and otherwise values fixed once for all the datasets and horizons, which are documented in our code. All of them use $T=96$, except A2P, whose history equals the window of its detector (32, 64, 64 and 96 steps for the four horizons). EVOLVE and A2P keep the training settings of their code, while the other methods use the last 20\,\% of the training part for early stopping and train for at most 10 epochs (50 for PAD). On the large datasets, they use a random subset of at most 60{,}000 training windows per epoch (2{,}048 for PAD). The methods that score windows rather than steps, that is, FCM, IGCL, TAP and PAD, assign the score of the history window to the whole horizon.

For EVOLVE, only MSL and GECCO have official configurations for each horizon, so we use those of MSL for the other datasets. Our runs reproduce the published MSL results closely, but they are lower on the other benchmarks, by 8.5 VUS-ROC points on GECCO even with its official configuration, for reasons that we could not identify. For this reason, we report both references, taking into account that the results published in \cite{evolve} for EVOLVE and for the six earlier methods only cover the six benchmarks. We also run EVOLVE without the per-window normalisation of its forecaster on all the datasets, horizons and seeds. This configuration is better than the official one in our runs, and it is reported next to it, outside the ranking.

\subsection{Evaluation and implementation}\label{sec:evaluation}

In addition to VUS-ROC and VUS-PR, we report the point-wise AUC-ROC on the steps covered by the origins, with ties counted as half. We do not use the affiliation F1, since it does not rank predictors under the adopted protocol (supplementary material) \cite{liu2024elephant}. The first $T$ test steps and those after the last complete horizon receive the minimum score of the run, and all the results are averages over the four horizons and three seeds (2021, 2022 and 2023), that is, twelve runs per dataset. The differences given in the text are computed from the unrounded values.

We follow the non-parametric methodology recommended for comparing algorithms over multiple problems \cite{demsar2006statistical,garcia2010advanced}, in which the datasets, averaged over horizons and seeds, are the independent blocks. For each metric, the Friedman test is used to check whether all the methods perform equally, and \afs is compared with each other method by means of the exact Wilcoxon signed-rank test with Holm's correction over the methods, at $\alpha=0.05$. On the six benchmarks, where the smallest $p$-value of the exact Wilcoxon test (0.031) could not remain significant after Holm's correction over seven comparisons, we use instead the post-hoc test of the Friedman ranks with \afs as control. Since failing to reject the null hypothesis does not establish equivalence, we also use the Bayesian signed-rank test \cite{benavoli2017time} with a region of practical equivalence of one point, which gives the probabilities that a method is worse than, practically equivalent to, or better than another one.

\afs is implemented in PyTorch, and every run trains all the stages from scratch. The normal subspace retains between 2 (MSL) and 193 (Creditcard) components. As in EVOLVE, the windows that span the boundaries between the entities concatenated in MSL and SMD are scored like any other window. The experiments have been run on NVIDIA RTX 5090 and 4090 GPUs and on V100 GPUs. The code, the configurations of every method and the per-run results are available at \url{https://github.com/ari-dasci/S-AFS}.

\section{Experimental results}\label{sec:results}

This section presents the comparison with eleven methods (\cref{sec:rerun}), the ablation and other instances of the formulation (\cref{sec:ablation}), onsets and persistence (\cref{sec:onsets}), and configuration selection and cost (\cref{sec:selection}).

\subsection{Comparison with anomaly predictors and held-score baselines}\label{sec:rerun}

\begin{table*}[t]
\centering\footnotesize
\caption{\afs and eleven methods on the fifteen datasets (four horizons, three seeds). Bench./Add./All: mean over the six benchmarks of EVOLVE, the nine additional datasets and all; Rank: average rank among the twelve methods. $^*$Our implementation. $^{\ddagger}$Official code without per-window normalisation, not ranked, like the random scores drawn at every step or once per origin. Best in bold.}\label{tab:baselines}
\fitbox{%
\begin{tabular}{lcccccccccccc}
\toprule
 & \multicolumn{4}{c}{VUS-ROC} & \multicolumn{4}{c}{VUS-PR} & \multicolumn{4}{c}{Point-wise AUC-ROC} \\
\cmidrule(lr){2-5}\cmidrule(lr){6-9}\cmidrule(lr){10-13}
Method & Bench. & Add. & All & Rank & Bench. & Add. & All & Rank & Bench. & Add. & All & Rank \\
\midrule
\afs & \textbf{62.4} & \textbf{63.1} & \textbf{62.8} & \textbf{2.87} & 21.2 & 14.2 & 17.0 & 4.27 & 65.4 & \textbf{66.7} & \textbf{66.2} & \textbf{4.07} \\
\multicolumn{13}{l}{\emph{Anomaly prediction methods}} \\
EVOLVE & 53.1 & 51.6 & 52.2 & 6.40 & 17.7 & 10.8 & 13.6 & 8.00 & 57.3 & 50.8 & 53.4 & 7.87 \\
\quad without window normalisation$^{\ddagger}$ & 51.9 & 59.4 & 56.4 & -- & 18.4 & 15.3 & 16.5 & -- & 59.5 & 62.9 & 61.6 & -- \\
A2P & 51.0 & 49.3 & 50.0 & 6.27 & 15.1 & 8.7 & 11.2 & 8.73 & 50.4 & 48.4 & 49.2 & 8.07 \\
FCM & 43.6 & 55.9 & 51.0 & 7.00 & 17.2 & \textbf{18.7} & \textbf{18.1} & 5.20 & 53.9 & 63.4 & 59.6 & 5.73 \\
IGCL$^*$ & 43.9 & 47.8 & 46.2 & 7.60 & 15.8 & 9.1 & 11.8 & 7.67 & 52.7 & 52.0 & 52.3 & 6.80 \\
TAP$^*$ & 41.4 & 39.0 & 40.0 & 10.53 & 14.6 & 6.7 & 9.9 & 10.73 & 48.9 & 40.9 & 44.1 & 10.00 \\
PAD$^*$ & 36.9 & 42.8 & 40.4 & 9.60 & 14.7 & 9.7 & 11.7 & 7.87 & 45.4 & 46.3 & 45.9 & 8.93 \\
RED-F$^*$ & 57.7 & 52.2 & 54.4 & 5.53 & 18.8 & 12.8 & 15.2 & 6.93 & 60.5 & 51.7 & 55.2 & 6.93 \\
\multicolumn{13}{l}{\emph{Held-score baselines (TSLib detectors)}} \\
TimesNet & 56.5 & 53.5 & 54.7 & 6.00 & \textbf{21.4} & 13.8 & 16.8 & \textbf{4.13} & 66.4 & 56.1 & 60.2 & 5.20 \\
PatchTST & 57.8 & 53.0 & 55.0 & 5.27 & 20.1 & 15.1 & 17.1 & 4.47 & \textbf{66.7} & 54.7 & 59.5 & 4.47 \\
DLinear & 55.8 & 55.4 & 55.5 & 5.07 & 19.1 & 15.2 & 16.7 & 4.87 & 63.9 & 58.4 & 60.6 & 4.73 \\
iTransformer & 55.2 & 54.4 & 54.7 & 5.87 & 18.7 & 15.1 & 16.5 & 5.13 & 63.7 & 56.7 & 59.5 & 5.20 \\
\midrule
Random, every step & 52.7 & 50.9 & 51.6 & -- & 14.3 & 8.0 & 10.5 & -- & 50.2 & 48.9 & 49.4 & -- \\
Random, held over the horizon & 43.6 & 45.6 & 44.8 & -- & 14.4 & 8.1 & 10.6 & -- & 49.9 & 48.5 & 49.1 & -- \\
\bottomrule
\end{tabular}
}
\end{table*}

\Cref{tab:baselines} compares \afs with the seven predictors and four baselines. The Friedman test rejects that the twelve methods perform equally in the three metrics ($p<10^{-5}$). As we can observe in \cref{tab:baselines}, \afs obtains in VUS-ROC the highest mean and the best average rank (62.8 and 2.87), with the highest mean on both the benchmarks and the additional datasets, and it is ahead of each of the other methods on at least eleven of the fifteen datasets. The exact Wilcoxon test with Holm's correction finds \afs significantly better than EVOLVE, A2P, FCM, IGCL, TAP and PAD ($p_{\mathrm{Holm}}\le0.011$). Its margin over RED-F and the four held-score baselines, which ranges from 7.3 to 8.4 points, narrowly misses the corrected significance threshold ($p_{\mathrm{Holm}}=0.051$, uncorrected $p\le0.022$), while the Bayesian test gives a probability of at least 0.97 that \afs is better than each of the eleven methods. On the twelve datasets that were not used for development, \afs obtains 62.6 VUS-ROC and is ahead of every other method on at least nine.

The differences are smaller in VUS-PR, where \afs obtains 17.0 and FCM and the held-score baselines range from 16.5 to 18.1. In this metric TimesNet has the best average rank (4.13, against 4.27 for \afs), and \afs is significantly better than EVOLVE, A2P and TAP. With respect to the official EVOLVE code, \afs gains 10.6 VUS-ROC and 3.4 VUS-PR points on average and wins on twelve of the fifteen datasets in both metrics ($p=0.002$ and 0.003, respectively). EVOLVE performs better without its per-window normalisation, with 56.4 VUS-ROC. \afs is still ahead of this configuration in VUS-ROC on eleven datasets ($p=0.012$), whereas the differences in VUS-PR and in point-wise AUC-ROC, 0.4 and 4.6 points, are not significant.

\Cref{tab:baselines} also shows two properties of the benchmark itself, which affect every method and not only \afs. From these results we can point out the following:
\begin{itemize}
\item The held-score baselines are a demanding reference. None of the seven anomaly prediction methods was compared with them when proposed, and yet they obtain a higher mean VUS-ROC than all seven (RED-F is 0.3 points below two of them), while five of the seven methods fall below the per-step random reference.
\item The range-based VUS does not treat all the scores alike, since a score that is constant over each horizon is penalised with respect to one that varies along it. Uniform random scores obtain 51.6 VUS-ROC when they are drawn at every step and 44.8 when they are held over the horizon, and breaking the ties of the held scores with a negligible perturbation changes this value by less than 0.1 points.
\end{itemize}
The four window-level predictors and the held-score baselines are affected by the second property. In the point-wise AUC-ROC, where both random references obtain 49, \afs again obtains the highest mean and the best average rank (66.2 and 4.07). It is ahead of the held-score baselines (59.5 to 60.6) and of FCM (59.6), and it is significantly better than EVOLVE, A2P, TAP and PAD, although its advantage over the held-score baselines is not significant. Therefore, the ranking is not an artefact of the tolerance of VUS.

\begin{figure}[t]
\centering
\includegraphics[width=\columnwidth]{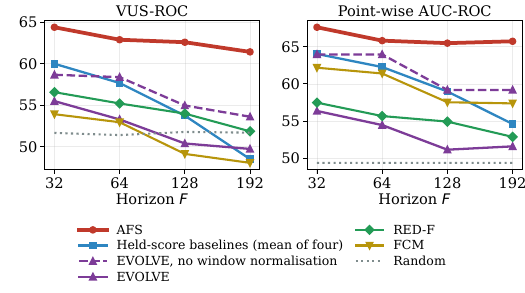}
\caption{VUS-ROC and point-wise AUC-ROC by horizon (mean over datasets and seeds).}\label{fig:horizon}
\end{figure}

\Cref{fig:horizon} shows that the length of the horizon has a large influence on these differences. At $F=32$, the held-score baselines are close to \afs, with 60.0 VUS-ROC on average against 64.4. However, they fall steadily as the horizon grows, down to 48.5 at $F=192$, which is below the per-step random reference, since a held score cannot indicate where an anomaly lies or ends within a long horizon. Over the same range, \afs loses three points (61.4 at $F=192$), and its point-wise AUC-ROC stays between 65.5 and 67.6. EVOLVE falls from 55.5 to 49.7 with its normalisation and from 58.7 to 53.6 without it. Thus, the advantage of forecasting the score instead of holding it increases with the horizon.

\begin{table*}[t]
\centering\footnotesize\setlength{\tabcolsep}{4pt}
\caption{\afs and EVOLVE by dataset (four horizons; mean$\,\pm\,$standard deviation over three seeds). EVOLVE$^{\dagger}$: published in \cite{evolve}; EVOLVE: our runs of the official code; Rand.: random scores at every step. Best of the two runs in bold.}\label{tab:main}
\fitbox{\begin{tabular}{lcccccccc}
\toprule
 & \multicolumn{4}{c}{VUS-ROC} & \multicolumn{4}{c}{VUS-PR} \\
\cmidrule(lr){2-5}\cmidrule(lr){6-9}
Dataset & Rand. & EVOLVE$^{\dagger}$ & EVOLVE & \afs & Rand. & EVOLVE$^{\dagger}$ & EVOLVE & \afs \\
\midrule
MSL & 58.6 & 70.2 & \textbf{72.6\,{\scriptsize$\pm$0.6}} & 68.5\,{\scriptsize$\pm$0.9} & 15.5 & 23.8 & \textbf{25.3\,{\scriptsize$\pm$0.7}} & 24.6\,{\scriptsize$\pm$0.4} \\
PSM & 47.7 & 52.7 & 48.7\,{\scriptsize$\pm$0.1} & \textbf{60.6\,{\scriptsize$\pm$1.6}} & 28.0 & 36.1 & 32.9\,{\scriptsize$\pm$0.7} & \textbf{44.2\,{\scriptsize$\pm$1.6}} \\
SMD & 51.6 & 57.8 & 56.5\,{\scriptsize$\pm$0.3} & \textbf{62.5\,{\scriptsize$\pm$0.3}} & 4.53 & 6.93 & 7.76\,{\scriptsize$\pm$0.58} & \textbf{8.53\,{\scriptsize$\pm$0.23}} \\
SWAN & 40.6 & 42.5 & 40.5\,{\scriptsize$\pm$0.7} & \textbf{46.8\,{\scriptsize$\pm$1.9}} & 35.2 & 37.8 & 35.9\,{\scriptsize$\pm$0.5} & \textbf{43.2\,{\scriptsize$\pm$2.0}} \\
GECCO & 58.8 & 65.6 & 57.1\,{\scriptsize$\pm$1.2} & \textbf{58.3\,{\scriptsize$\pm$0.7}} & 1.66 & 3.98 & 3.52\,{\scriptsize$\pm$0.33} & \textbf{4.34\,{\scriptsize$\pm$0.96}} \\
Genesis & 59.1 & 72.0 & 43.3\,{\scriptsize$\pm$2.8} & \textbf{77.5\,{\scriptsize$\pm$2.4}} & 0.70 & 2.08 & 1.06\,{\scriptsize$\pm$0.24} & \textbf{2.24\,{\scriptsize$\pm$0.42}} \\
\midrule
CalIt2 & 51.7 & -- & 39.4\,{\scriptsize$\pm$2.6} & \textbf{63.5\,{\scriptsize$\pm$0.8}} & 4.31 & -- & 3.64\,{\scriptsize$\pm$0.19} & \textbf{7.13\,{\scriptsize$\pm$0.50}} \\
NYC & 62.1 & -- & \textbf{64.7\,{\scriptsize$\pm$3.2}} & 64.4\,{\scriptsize$\pm$1.0} & 4.44 & -- & \textbf{5.31\,{\scriptsize$\pm$1.57}} & 4.71\,{\scriptsize$\pm$0.10} \\
ECG & 41.0 & -- & 55.8\,{\scriptsize$\pm$0.8} & \textbf{66.6\,{\scriptsize$\pm$0.1}} & 17.3 & -- & 24.6\,{\scriptsize$\pm$0.5} & \textbf{31.5\,{\scriptsize$\pm$0.2}} \\
PUMP & 57.8 & -- & 56.8\,{\scriptsize$\pm$2.0} & \textbf{74.4\,{\scriptsize$\pm$2.0}} & 14.2 & -- & 18.0\,{\scriptsize$\pm$1.0} & \textbf{20.7\,{\scriptsize$\pm$1.1}} \\
CICIDS & 37.2 & -- & 37.8\,{\scriptsize$\pm$2.7} & \textbf{44.5\,{\scriptsize$\pm$1.7}} & 0.11 & -- & 0.11\,{\scriptsize$\pm$0.01} & \textbf{0.13\,{\scriptsize$\pm$0.01}} \\
Creditcard & 38.7 & -- & 40.4\,{\scriptsize$\pm$0.6} & \textbf{46.4\,{\scriptsize$\pm$0.7}} & 0.19 & -- & 0.20\,{\scriptsize$\pm$0.00} & \textbf{0.29\,{\scriptsize$\pm$0.01}} \\
DLR & 61.7 & -- & 90.5\,{\scriptsize$\pm$1.3} & \textbf{91.7\,{\scriptsize$\pm$0.8}} & 1.79 & -- & 21.2\,{\scriptsize$\pm$2.2} & \textbf{21.9\,{\scriptsize$\pm$7.1}} \\
SMAP & 53.4 & -- & \textbf{44.8\,{\scriptsize$\pm$0.5}} & 44.0\,{\scriptsize$\pm$0.2} & 14.6 & -- & \textbf{12.9\,{\scriptsize$\pm$0.1}} & \textbf{12.9\,{\scriptsize$\pm$0.1}} \\
SWaT & 54.9 & -- & 34.3\,{\scriptsize$\pm$0.4} & \textbf{72.8\,{\scriptsize$\pm$1.2}} & 14.8 & -- & 11.7\,{\scriptsize$\pm$0.0} & \textbf{28.2\,{\scriptsize$\pm$0.4}} \\
\midrule
Average, six benchmarks & 52.7 & 60.1 & 53.1 & \textbf{62.4} & 14.3 & 18.5 & 17.7 & \textbf{21.2} \\
Average, fifteen datasets & 51.6 & -- & 52.2 & \textbf{62.8} & 10.5 & -- & 13.6 & \textbf{17.0} \\
\bottomrule
\end{tabular}}
\end{table*}

\begin{table}[t]
\centering\footnotesize\setlength{\tabcolsep}{3pt}
\caption{\afs and the results published in \cite{evolve} on the six benchmarks (four horizons). Rank: average rank among the eight methods; $p_{\mathrm{Holm}}$: Friedman post-hoc test with \afs as control and Holm's correction. EVOLVE: our runs, not ranked. Best in bold.}\label{tab:stats}
\fitbox{\begin{tabular}{lcccccc}
\toprule
 & \multicolumn{3}{c}{VUS-ROC} & \multicolumn{3}{c}{VUS-PR} \\
\cmidrule(lr){2-4}\cmidrule(lr){5-7}
Method & Mean & Rank & $p_{\mathrm{Holm}}$ & Mean & Rank & $p_{\mathrm{Holm}}$ \\
\midrule
\afs & \textbf{62.4} & \textbf{1.33} & -- & \textbf{21.2} & \textbf{1.00} & -- \\
EVOLVE$^\dagger$ & 60.1 & 1.67 & 0.81 & 18.5 & 2.00 & 0.48 \\
IGCL & 52.5 & 4.50 & 0.055 & 16.9 & 4.50 & 0.029 \\
A2P & 51.6 & 4.67 & 0.055 & 16.4 & 6.00 & 0.002 \\
TAP & 51.0 & 5.33 & 0.023 & 16.9 & 4.67 & 0.029 \\
FCM & 50.4 & 5.33 & 0.023 & 15.8 & 5.50 & 0.007 \\
RED-F & 49.2 & 6.17 & 0.004 & 16.5 & 4.83 & 0.027 \\
PAD & 46.9 & 7.00 & $<10^{-3}$ & 15.3 & 7.50 & $<10^{-4}$ \\
\midrule
EVOLVE & 53.1 & -- & -- & 17.7 & -- & -- \\
\bottomrule
\end{tabular}}
\end{table}

\Cref{tab:main} gives the comparison with EVOLVE for each dataset. On the six benchmarks, our runs do not always agree with the results published in \cite{evolve}. Those of A2P match them and those of RED-F are higher, whereas those of IGCL, TAP, PAD, FCM and EVOLVE are lower (for EVOLVE, 53.1 VUS-ROC against 60.1). For this reason, we also compare \afs with the published results in \cref{tab:stats}. Against them, \afs obtains the best average rank among the eight methods in both metrics, and it is significantly better than PAD, RED-F, TAP and FCM in VUS-ROC and than the six earlier methods in VUS-PR, while the test does not separate it from the published EVOLVE. In a paired comparison with the published EVOLVE, \afs gains 2.7 VUS-PR points (95\,\% bootstrap interval $[+0.6,+5.3]$), gaining on all six benchmarks, and 2.2 VUS-ROC points ($[-2.3,+5.9]$), on four of them.

Some datasets are difficult for every method. On SMAP, all twelve methods are below the random scores in VUS-ROC. On CICIDS and Creditcard, whose anomalies are isolated points, every method is close to chance in VUS-PR. We have also carried out two further checks of the evaluation. First, with a VUS window equal to the horizon $F$, which uses no labels, \afs obtains 70.9 VUS-ROC against 63.3 for the next methods, RED-F and DLinear, with an average rank of 2.73, and it is ahead of each of the eleven methods on at least eleven datasets. Second, since Genesis, NYC and DLR have fewer than five labelled events, we have repeated the comparison without them, and \afs is still better than each of the other methods in VUS-ROC (59.1 against at most 50.5). Both analyses are given in the supplementary material, together with a comparison of VUS-PR relative to chance.

\subsection{Ablation and other instances of the formulation}\label{sec:ablation}

\begin{table}[t]
\centering\footnotesize\setlength{\tabcolsep}{3pt}
\caption{Components of \afs and instances of the formulation with other state detectors, from the same trained models (fifteen datasets). AUC-ROC: point-wise. Instances: standardised held score plus $u_\tau$ (held score alone in brackets).}\label{tab:ablation}
\fitbox{%
\begin{tabular}{lccccc}
\toprule
 & \multicolumn{3}{c}{VUS-ROC} & VUS-PR & AUC-ROC \\
\cmidrule(lr){2-4}
Variant & Bench. & Add. & All & All & All \\
\midrule
\multicolumn{6}{l}{\emph{Components of the default instance}} \\
\afs (default) & 62.4 & 63.1 & 62.8 & 17.0 & 66.2 \\
without future uncertainty & 61.0 & 58.9 & 59.7 & 16.3 & 63.4 \\
persistence terms only & 58.6 & 52.2 & 54.8 & 18.8 & 60.3 \\
held state, no risk head & 58.0 & 51.5 & 54.1 & 18.6 & 60.5 \\
future uncertainty $u_\tau$ only & 58.3 & 65.2 & 62.4 & 18.6 & 66.0 \\
\midrule
\multicolumn{6}{l}{\emph{Instances with the persistence forecast: held score $+\,u_\tau$ (held score alone in brackets)}} \\
\afs detectors & 62.2 & 59.8 & 60.8 (54.1) & 17.7 (18.6) & 65.1 (60.5) \\
TimesNet & 61.5 & 65.2 & 63.7 (54.7) & 19.1 (16.8) & 67.8 (60.2) \\
PatchTST & 60.5 & 63.4 & 62.2 (55.0) & 18.5 (17.1) & 65.9 (59.5) \\
DLinear & 59.8 & 63.8 & 62.2 (55.5) & 18.7 (16.7) & 66.1 (60.6) \\
iTransformer & 59.7 & 63.2 & 61.8 (54.7) & 18.5 (16.5) & 65.6 (59.5) \\
VACE & 59.0 & 65.5 & 62.9 (54.9) & 19.0 (14.8) & 67.8 (63.2) \\
\bottomrule
\end{tabular}
}
\end{table}

\Cref{tab:ablation} analyses the contribution of the components of \afs by means of four reduced variants. \emph{Without future uncertainty} uses $r^{\mathrm{rec}}_\tau+r^{\mathrm{pca}}_\tau$, \emph{persistence terms only} keeps $\sum_j\big(\mathrm{softplus}(\alpha_{j\tau})\hat s^{j}_o+\beta_{j\tau}\big)$ of \cref{eq:risk}, the \emph{held state} uses no risk head and holds $\hat s^{\mathrm{rec}}_o+\hat s^{\mathrm{pca}}_o$ over the horizon, and \emph{future uncertainty only} uses $u_\tau$. On the six benchmarks, the held state of our detectors is already a reasonable predictor, with 58.0 VUS-ROC against 62.4 for the full model. However, on the nine additional datasets it drops to 51.5, while the full model obtains 63.1. On these datasets, removing the score expected from a forecasting detector costs 4.2 VUS-ROC points, and this score alone obtains 65.2. On the other hand, the future uncertainty alone is less effective on the benchmarks (58.3, against 61.0 for the variant without it), where the state term is what makes a sustained anomaly visible. Therefore, the full model is the only variant that is close to the best one on both groups of datasets. The supplementary material shows that the uncertainty does not act through its growth along the horizon.

The lower part of \cref{tab:ablation} instantiates the formulation of \cref{eq:output} with other state detectors and the persistence forecast, that is, the score of each detector held over the horizon plus $u_\tau$. In addition to the four TSLib models, we include VACE \cite{cencillo2026vace}, a recent detector trained on normal data only, with its official code and published configuration. Its score is made causal for this purpose, that is, each step is scored by the patch that ends at it and the two components of the score are scaled on the validation split (Section~S7 of the supplementary material). For the four TSLib models, the held score is the logarithm of the score described in \cref{sec:compared}, as for our detectors in \cref{eq:erec}. The held score is standardised at each origin with the mean and standard deviation of the scores of the earlier origins of the run, in an expanding window without labels, where the first two origins receive zero and the result is clipped to $[-10,10]$. No model is retrained. With respect to the held score alone, the standardised held score plus $u_\tau$ raises the VUS-ROC of these five detectors by 6.6 to 9.0 points, on eleven to fourteen of the fifteen datasets (exact Wilcoxon $p\le0.011$), and adding $u_\tau$ raises that of our held state by 6.7 points, while the point-wise AUC-ROC rises by 4.6 to 7.6 points. The six instances obtain 60.8 to 63.7 VUS-ROC, close to the 62.8 of the default \afs, and none of them differs significantly from it. Each instance is also better than every one of the seven anomaly prediction methods on at least ten of the fifteen datasets. Thus, what carries over to new data is the formulation, that is, the state of a detector trained on normal data combined with the score that a forecasting detector is expected to assign, and not one particular detector. The risk head adds to the held state of our detectors plus the uncertainty (60.8 VUS-ROC) a learned decay along the horizon (61.8, supplementary material) and a bounded correction (62.8).

Finally, we have analysed how much these results depend on the design choices of the default instance, which were fixed on three benchmarks (Sections~S7 and S9 of the supplementary material). We have retrained \afs on the fifteen datasets changing one choice at a time, and we have replaced the risk head by simpler forecasters of the two scores. The six hyperparameter variants are within half a VUS-ROC point of the default configuration. A linear forecaster of the score history, the simplest form of the scheme of \cite{aoki2026outlier}, is close to the risk head, and removing the bound, or the persistence term together with it, does not lower the averages. These two elements are not the source of the accuracy, but we keep them since they guarantee that the learned part of the head cannot reverse the order of two origins whose states differ by more than a fixed margin (\cref{eq:bound}). A variant that forecasts the signal and applies the same detectors to the forecast obtains 60.4 VUS-ROC, against 61.9 for the risk head in the same runs, a difference that the Bayesian test does not decide. None of the eleven further alternatives, such as a pretrained forecaster or self-supervised training with injected anomalies, improves the average rank of \afs.

\subsection{Onsets and persistence}\label{sec:onsets}

By means of the decomposition of \cref{eq:decomp}, we now analyse how much of the score of each method comes from tracking the anomalies that are under way, and how much from anticipating new ones. In order to illustrate the weight of the first term, we have used as a diagnostic the fraction of the observed history that is labelled anomalous, predicted for the whole horizon. Please note that it is not a predictor, since it uses the labels of the history, although never those of the future. It obtains 74.4 VUS-ROC and 48.8 VUS-PR on average over the fifteen datasets, far above every method that we have run. Even the variance of the history window, which is an unsupervised statistic, comes close to the official EVOLVE code in VUS-ROC (51.6 against 52.2) and exceeds it in VUS-PR (17.8 against 13.6), as detailed in the supplementary material. Therefore, the first term explains a large part of what the protocol measures.

\Cref{tab:decomp} separates the anomalous steps of every run into \emph{onset} steps, which lie in the horizon that contains the onset of their event and are therefore predicted before the event can be observed (47\,\% of them), and \emph{persistence} steps, which are the remaining ones and are scored from an origin whose history already contains their event (58\,\% on the six benchmarks and 94\,\% on PSM). Among the onset steps, we single out the \emph{new anomalies}, that is, those of events whose history window contains no anomalous step (28\,\% of the anomalous steps). Each group is compared with the normal steps by means of the point-wise AUC-ROC. For the new anomalies, we only use the normal steps whose history window is also normal, since a normal step that follows an anomaly inherits a high score from any method that holds the state. The onset steps tend to lie late in their horizon, and the last steps of a continuing event early in theirs, so a score that grows with the lead time would obtain a high onset AUC without knowing anything about the anomalies. \Cref{tab:decomp} removes this effect by comparing anomalous and normal steps at similar lead times, in eight bins of $\tau$ weighted by their number of anomalous steps.

\begin{table}[t]
\centering\footnotesize\setlength{\tabcolsep}{3pt}
\caption{Point-wise AUC-ROC of anomalous against normal steps at similar lead times (mean over datasets; Creditcard has no persistence steps). $\ge$10: the ten datasets with at least ten new anomalies. $^{*}$Our implementation. Best in bold.}\label{tab:decomp}
\fitbox{\begin{tabular}{lcccccc}
\toprule
 & \multicolumn{2}{c}{New anomalies} & Onsets & \multicolumn{3}{c}{Persistence} \\
\cmidrule(lr){2-3}\cmidrule(lr){4-4}\cmidrule(lr){5-7}
Method & All & $\ge$10 & All & Bench. & Add. & All \\
\midrule
\afs & \textbf{55.1} & 49.6 & 58.8 & 69.3 & 68.5 & 68.9 \\
\quad future uncertainty only & 54.8 & 48.9 & \textbf{59.2} & 61.2 & \textbf{72.6} & 67.7 \\
\quad held state, no risk head & 51.0 & 48.2 & 54.6 & \textbf{83.3} & 55.0 & 67.1 \\
EVOLVE & 50.7 & 51.5 & 53.4 & 67.3 & 51.9 & 58.5 \\
A2P & 50.1 & 50.0 & 49.8 & 52.4 & 44.3 & 47.8 \\
FCM & 49.4 & 48.7 & 50.7 & 61.6 & 67.7 & 65.1 \\
IGCL$^*$ & 51.5 & 50.6 & 50.8 & 51.5 & 54.0 & 52.9 \\
TAP$^*$ & 49.1 & 50.5 & 48.8 & 48.5 & 34.4 & 40.4 \\
PAD$^*$ & 51.1 & 49.8 & 48.8 & 42.6 & 43.6 & 43.2 \\
RED-F$^*$ & 52.8 & \textbf{52.3} & 55.1 & 66.8 & 53.8 & 59.4 \\
TimesNet (held) & 52.3 & 49.6 & 56.6 & 81.0 & 61.4 & \textbf{69.8} \\
PatchTST (held) & 53.4 & 52.0 & 57.2 & 77.9 & 58.0 & 66.5 \\
DLinear (held) & 53.9 & 51.7 & 58.0 & 73.6 & 58.3 & 64.9 \\
iTransformer (held) & 53.4 & 52.1 & 57.9 & 73.0 & 58.3 & 64.6 \\
\bottomrule
\end{tabular}}
\end{table}

As we can observe in \cref{tab:decomp}, none of the twelve methods predicts the new anomalies clearly above chance. Their AUC lies between 49.1 and 55.1 over the fifteen datasets, and between 48.7 and 52.3 on the ten datasets that contain at least ten such events, where \afs obtains 49.6. A bootstrap over the datasets also gives 95\,\% intervals of the mean that contain 50 for all twelve methods. The predictable signal lies in the persistence steps, where the methods differ widely. \afs obtains 68.9 and the held-score baselines between 64.6 and 69.8, while the seven anomaly prediction methods stay between 40.4 and 65.1, three of them below chance. The components of \afs play different roles. The held state is excellent on the persistence steps of the benchmarks (83.3) but barely above chance on those of the additional datasets (55.0), where the uncertainty is the best component (72.6). The full model is balanced, with 69.3 and 68.5.

\begin{figure*}[t]
\centering
\includegraphics[width=\textwidth]{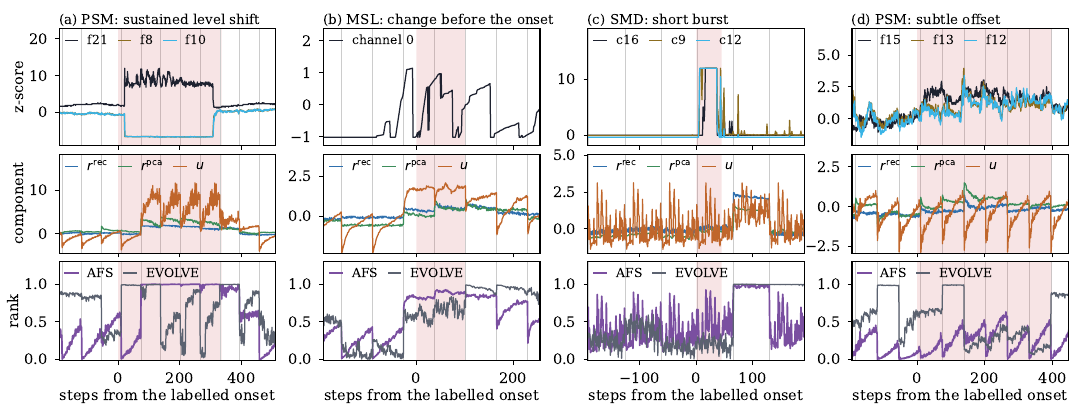}
\caption{Two events that \afs ranks high (a, b) and two that it misses (c, d); $F=64$, seed 2021. Top: up to three channels that deviate most (z-scores); middle: risk components of \afs; bottom: percentile rank of the risk of \afs and EVOLVE. Shading: labelled anomaly; vertical lines: origins.}\label{fig:casesmain}
\end{figure*}

\Cref{fig:casesmain} shows four events of the benchmarks, chosen among those of at least 40 steps to illustrate these mechanisms. The supplementary material contains six events, with their ranks under each component. In (a), three channels of PSM shift and stay at a new level for 331 steps. EVOLVE flags the horizon whose history contains the transition, and then its risk falls as the history fills with the new level. \afs keeps the risk at the top until the end of the event, mostly through the uncertainty, since the forecaster has never seen such levels (mean rank over the event of 0.82 against 0.69). In (b), the MSL signal starts to change about 30 steps before the labelled onset. At the first origin after the change, the uncertainty rises and \afs assigns a high risk to the horizon that contains the onset (0.86 against 0.64). That is, \afs anticipates the label, but only once the change is visible in the history. The two failures have different causes. The burst of 46 steps in (c) starts two steps before an origin and ends before the next one, so both methods raise the risk only after it (0.42 and 0.22). In (d), three channels of PSM drift by one to two standard deviations. Neither state detector reacts, and the risk follows the growth of the uncertainty along each horizon, unrelated to the event (0.26 against 0.44 for EVOLVE).

\subsection{Configuration selection and cost}\label{sec:selection}

\begin{table}[t]
\centering\footnotesize\setlength{\tabcolsep}{3pt}
\caption{Configuration selection per dataset and horizon, with the same rule for both methods. EVOLVE$^{\dagger}$: published (six benchmarks); EVOLVE: our runs (fifteen datasets, 60 cells). Check: chosen with seed 2021, evaluated on seeds 2022 and 2023. Won: cells and datasets where \afs is better; $p$: exact Wilcoxon test.}\label{tab:selection}
\fitbox{\begin{tabular}{lcccccc}
\toprule
Metric & \afs & EVOLVE & Cells won & $p$ & Datasets won & $p$ \\
\midrule
\multicolumn{7}{l}{\emph{Against EVOLVE$^{\dagger}$}} \\
VUS-ROC & \textbf{64.2} & 60.1 & 18/24 & 0.003 & 4/6 & 0.16 \\
VUS-PR & \textbf{22.4} & 18.5 & 20/24 & $<10^{-4}$ & 6/6 & 0.031 \\
VUS-ROC, check & \textbf{63.5} & 60.1 & 18/24 & 0.007 & 4/6 & 0.22 \\
VUS-PR, check & \textbf{22.0} & 18.5 & 20/24 & $<10^{-4}$ & 6/6 & 0.031 \\
\multicolumn{7}{l}{\emph{Against EVOLVE}} \\
VUS-ROC & \textbf{63.9} & 59.0 & 42/60 & $<10^{-3}$ & 12/15 & 0.012 \\
VUS-PR & \textbf{20.1} & 18.0 & 42/60 & 0.008 & 13/15 & 0.035 \\
VUS-ROC, check & \textbf{63.6} & 57.7 & 44/60 & $<10^{-4}$ & 12/15 & 0.015 \\
VUS-PR, check & \textbf{20.0} & 17.6 & 46/60 & 0.002 & 13/15 & 0.030 \\
\bottomrule
\end{tabular}}
\end{table}

All the results of \crefrange{sec:rerun}{sec:onsets} use a single configuration of each method for every dataset and horizon, apart from the official configurations of EVOLVE, which change with the dataset and the horizon. However, this is not the usual practice, since TAB reports the best of several hyperparameter settings \cite{tab2025}, and the official scripts of EVOLVE use a different configuration for each dataset and horizon, selected using the test labels. In \cref{tab:selection}, we have applied such a selection to both methods in the same way. Each method chooses, for every dataset and horizon, the configuration of a grid fixed in advance that has the best mean rank in VUS-ROC and VUS-PR, with ties broken by VUS-PR. The grid of \afs has five entries, namely the model, the model without future uncertainty and three variants with a third state stream, the variance of each channel over the history, which is forecast by the risk head, held over the horizon, or both. The grid of EVOLVE has the official configuration, the configuration without normalisation and, with seed 2021, four configurations that combine the hyperparameters of MSL or GECCO with 10 epochs or with those of the official code. One of these four is the official configuration of each dataset, and at $F=128$ those of MSL and GECCO coincide, but each entry is a separate run, which can only favour EVOLVE. In the comparison with our runs, both methods choose with seed 2021 and are evaluated on the three seeds. \afs remains ahead of the published EVOLVE (64.2 against 60.1 VUS-ROC) and of our runs (63.9 against 59.0, on twelve of fifteen datasets), also when the seed used for the choice is left out. The supplementary material shows how much such a selection inflates the results. On the eleven datasets analysed there, choosing the configuration on the half of each test series on which it is evaluated raises EVOLVE by 16.4 VUS-ROC points and \afs by 1.6, while choosing it on the other half raises them by 3.5 and 0.1, with \afs ahead (62.6 against 51.7).

\afs is also cheap. On the six benchmarks, a run for one horizon and seed takes 35 to 145\,s on an RTX 5090, and the six runs take about one fifteenth of the time of the official EVOLVE code (451 against 6{,}712\,s), although \afs is slower on the smallest dataset, Genesis. Scoring takes between 0.03 and 1.3\,ms per origin (supplementary material).

\section{Concluding remarks}\label{sec:discussion}

In this paper, we have proposed to predict the anomaly score of the future steps instead of their values, and we have presented \afs as the default instance of this formulation. First, we have scored the history with two detectors trained on normal data. Then, we have forecast their scores over the horizon and added the score that a forecasting detector is expected to assign. We have compared \afs with seven state-of-the-art anomaly predictors and four held-score baselines, run under the same conditions on fifteen datasets, and it has obtained the best average rank in VUS-ROC and in point-wise AUC-ROC. The detectors score the history against the normal training data, without per-window normalisation, so a sustained anomaly remains visible while it lasts. In addition, the score expected from a forecasting detector, added to the held state of our detectors or to the standardised held score of the five other detectors that we have tried, reaches the level of the full model, which is why we present \afs as a formulation and not only as a model. The case study of Section~S11 of the supplementary material, on a particle accelerator, points in the same direction.

We must point out that \afs relies on the persistence of anomalies. The events that end before the next origin cannot be tracked from the history, and the persistence term keeps the risk high after an event ends, while it remains in the history. In addition, the anomalies that start after a normal history are predicted little above chance, as with the other methods. From these results, we recommend that the evaluations of anomaly prediction report chance levels, include held-score baselines and separate the onsets from the ongoing anomalies. On the other hand, this work presents new challenges, since the formulation could be extended with stronger state detectors and with predictors of the anomalies that start after a normal history, and evaluated with lead-time-aware metrics \cite{ghorbani2024pate}.

\ifCLASSOPTIONcompsoc\section*{Acknowledgments}\else\section*{Acknowledgment}\fi
This work was supported by the Knowledge Generation Project PID2023-149128NB-I00, funded by MICIU/AEI/10.13039/501100011033 and by ERDF, EU, and by the project DONES-AXIA, ``Integrated multi-agent system to improve the operation, safety and energy efficiency of singular scientific facilities such as IFMIF-DONES''. This work was funded by the European Union under Horizon Europe Grant Agreement No.~101298802. Views and opinions expressed are however those of the author(s) only and do not necessarily reflect those of the European Union or the granting authority. Neither the European Union nor the granting authority can be held responsible for them. A.~D.~Cencillo is supported by a scholarship of the DONITOS-UGR programme. Generative AI tools assisted in translating the text. The authors have reviewed and verified the content and take full responsibility for it.

\begin{IEEEbiography}[{\includegraphics[width=1in,height=1.25in,clip,keepaspectratio]{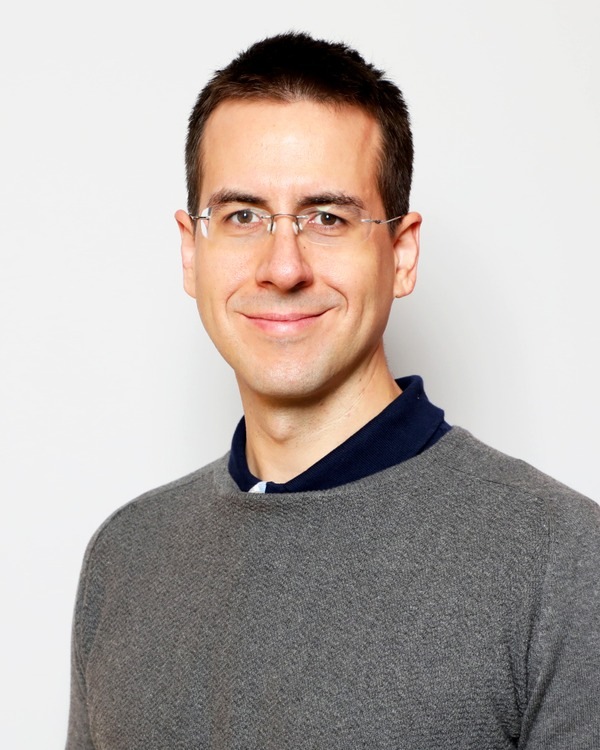}}]{Juli\'an Luengo}
received the M.S. degree in computer science and the Ph.D. degree from the University of Granada, Granada, Spain, in 2006 and 2011, respectively. He is currently a Full Professor with the Department of Computer Science and Artificial Intelligence, University of Granada. His research interests include machine learning and data mining, data preparation in knowledge discovery, missing values, noisy data, data complexity, and deep learning. Dr. Luengo was included in the list of Highly Cited Researchers in the area of computer science from 2015 to 2018 (Clarivate Analytics). He has also been included in the single-year list of the world's top 2\% scientists of Stanford University and Elsevier in every edition since 2020.
\end{IEEEbiography}
\begin{IEEEbiography}[{\includegraphics[width=1in,height=1.25in,clip,keepaspectratio]{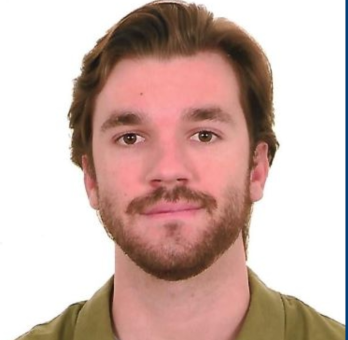}}]{Alberto D. Cencillo}
received the B.Sc. degrees in Computer Science and Mathematics in 2025, and the M.Sc. degree in Data Science in 2026, both from the University of Granada, Granada, Spain. He is currently pursuing the Ph.D. degree with the Department of Computer Science and Artificial Intelligence, University of Granada, where he is a predoctoral researcher of the DaSCI Institute. His research interests include time series anomaly detection and representation learning.
\end{IEEEbiography}
\begin{IEEEbiography}[{\includegraphics[width=1in,height=1.25in,clip,keepaspectratio]{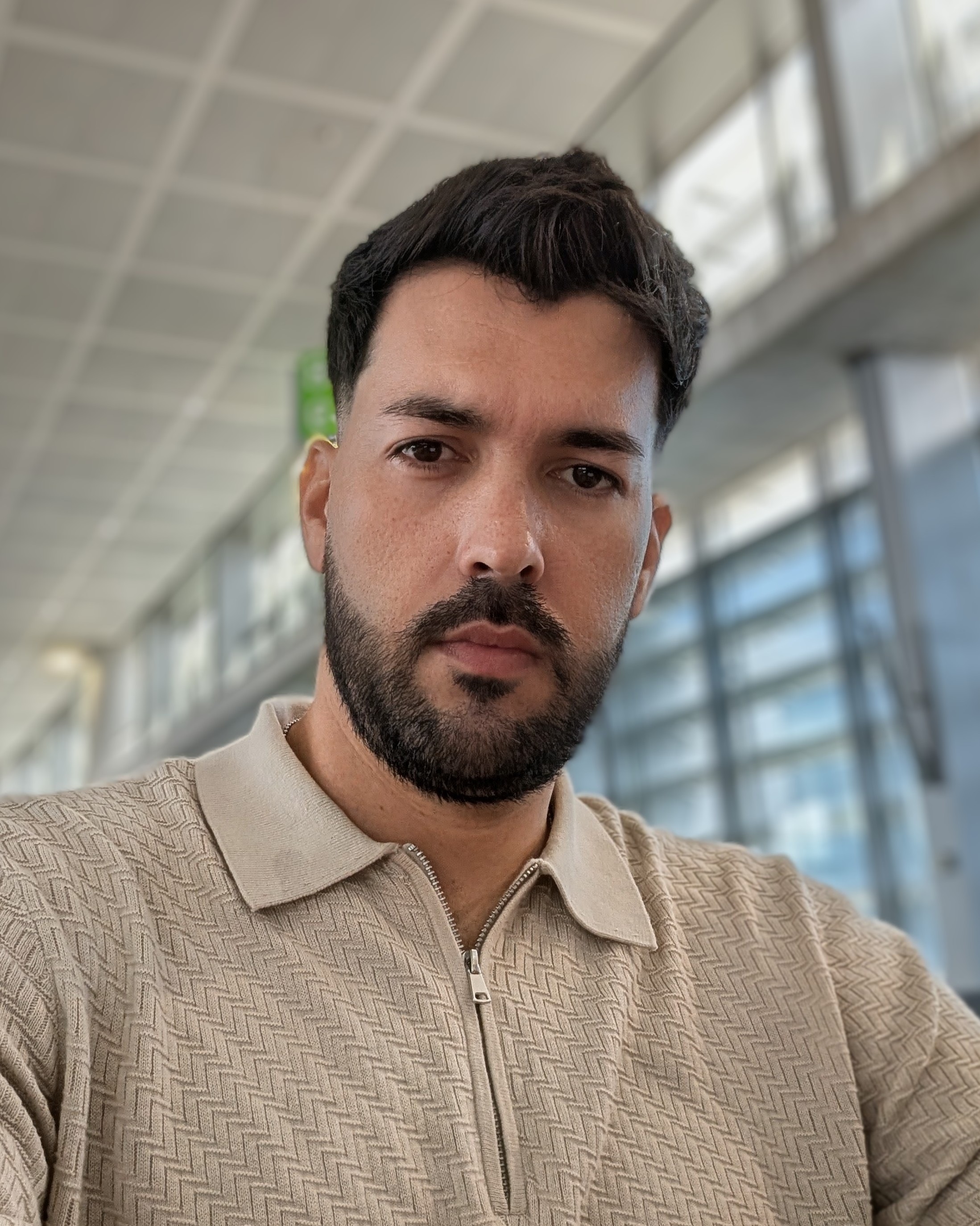}}]{Leonardo Concepci\'on}
received the B.Sc. and M.Sc. degrees in computer science from the Universidad Central ``Marta Abreu'' de Las Villas, Cuba, in 2016 and 2022, respectively, and the Ph.D. degree in information technology from Hasselt University, Belgium, in 2024. He is currently a postdoctoral researcher with the Andalusian Research Institute in Data Science and Computational Intelligence (DaSCI), where he works on the Horizon Europe project KnoWare. Before joining the University of Granada, he was a lecturer and a postdoctoral researcher at the Universidad Central ``Marta Abreu'' de Las Villas. His research interests include fuzzy cognitive maps, recurrent neural networks, explainable artificial intelligence, time series anomaly detection, and the emergent capabilities of general-purpose artificial intelligence. He received the National Award of the Cuban Academy of Sciences in 2024.
\end{IEEEbiography}
\begin{IEEEbiography}[{\includegraphics[width=1in,height=1.25in,clip,keepaspectratio]{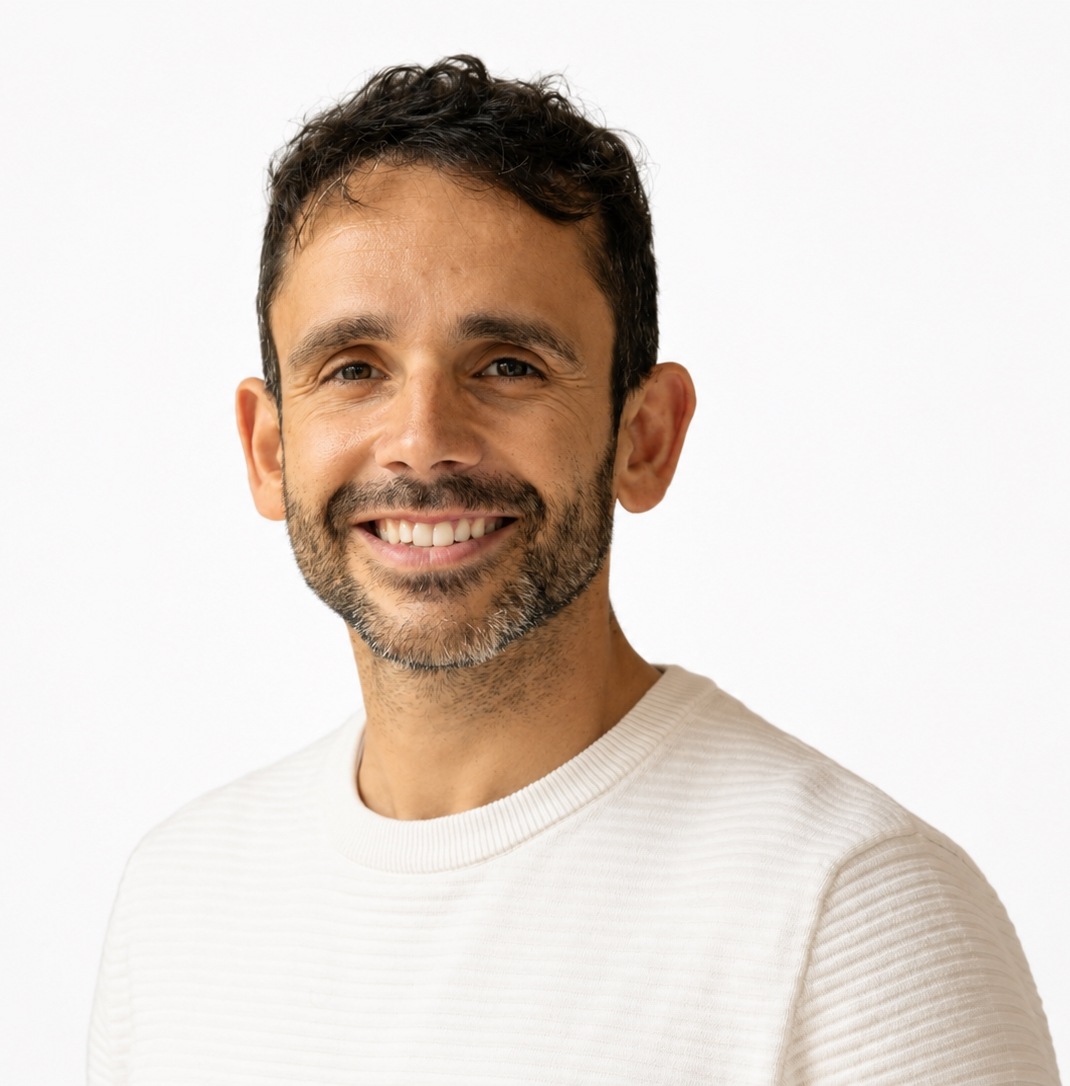}}]{Isaac Triguero}
received his M.Sc. and Ph.D. degrees in Computer Science from the University of Granada, Spain, in 2009 and 2014, respectively. He is an Associate Professor at the University of Granada and, since May 2026, Director of the Andalusian Research Institute in Data Science and Computational Intelligence (DaSCI). Before returning to Granada, he was a postdoctoral researcher at Ghent University and Assistant, then Associate, Professor of Data Science at the University of Nottingham. His work is mostly concerned with novel methodologies for large-scale data analytics and General-Purpose Artificial Intelligence. Dr. Triguero has published more than 100 international publications in AI, and is included in Stanford's list of the world's top 2\% scientists. 
\end{IEEEbiography}

\clearpage
\onecolumn
\begin{center}
{\LARGE Supplementary Material}\\[0.8em]
{\Large Predicting Anomaly Scores, Not Signals:\\ Anomaly Future Score for Multivariate Time Series Anomaly Prediction}\\[0.8em]
{\large Juli\'an~Luengo, Alberto~D.~Cencillo, Leonardo~Concepci\'on, and~Isaac~Triguero}
\end{center}
\vspace{1em}
\setcounter{section}{0}\setcounter{table}{0}\setcounter{figure}{0}\setcounter{equation}{0}
\renewcommand{\thesection}{S\arabic{section}}\renewcommand{\thetable}{S\arabic{table}}\renewcommand{\thefigure}{S\arabic{figure}}\renewcommand{\theequation}{S\arabic{equation}}
\renewcommand{\theHsection}{S\arabic{section}}\renewcommand{\theHtable}{S\arabic{table}}\renewcommand{\theHfigure}{S\arabic{figure}}\renewcommand{\theHequation}{S\arabic{equation}}
\crefformat{equation}{(#2#1#3)}\Crefformat{equation}{Equation~(#2#1#3)}\crefrangeformat{equation}{(#3#1#4)--(#5#2#6)}
This supplementary material accompanies the article and contains analyses that support it. Each section states the protocol of the experiments it reports; the data, the origins, the metrics and the trained models are those of the article unless stated otherwise, and references to sections, tables and equations ``of the article'' point to it. Results are averages over four horizons and three seeds on the fifteen datasets of the article unless stated otherwise, and the differences given in the text are computed from the unrounded values.

\section{Datasets and compared methods}\label{S:sec:setup}

We use the six benchmarks of EVOLVE \cite{s:evolve}: MSL \cite{s:hundman2018lstm}, PSM \cite{s:abdulaal2021psm}, SMD \cite{s:su2019omni}, SWAN \cite{s:angryk2020swan}, GECCO \cite{s:moritz2018gecco} and Genesis \cite{s:vonbirgelen2018genesis}, with the train/test splits of the TAB benchmark \cite{s:tab2025} used by EVOLVE (for MSL, the univariate channel used by EVOLVE). To test generalisation we add the other nine multivariate datasets of TAB that, like these six, consist of a single series: CalIt2 \cite{s:ihler2006calit2}, NYC (the taxi demand series of NAB \cite{s:lavin2015nab}), ECG and DLR \cite{s:yoon2020ultrafast}, PUMP \cite{s:feng2021pump}, CICIDS \cite{s:sharafaldin2018cicids}, Creditcard \cite{s:dalpozzolo2015creditcard}, SMAP \cite{s:hundman2018lstm} and SWaT \cite{s:mathur2016swat}, in the versions distributed by TAB \cite{s:tab2025}. The remaining 14 multivariate datasets of TAB are collections of 2 to 48 series each, which the protocol, with one model per dataset and horizon, does not cover. Table~1 of the article gives, for each dataset, the anomaly rate of the test set and the number and median length of its labelled events. Some datasets have very few events (three on Genesis, one on NYC and on DLR), and the anomalies of SWAN, ECG, CICIDS and Creditcard are mostly isolated points, which persistence cannot exploit. The training parts are used without labels and are not always free of anomalies. Table~1 of the article gives the percentage of training steps that TAB labels as anomalous, which is 15.0\,\% on SWAN, 17.4\,\% on ECG and at most 5.2\,\% on the other datasets with training labels (MSL, PSM and SMD have none).

\paragraph{Implementations of the compared methods} We compare with two sets of baselines. The first is the results published for EVOLVE and, under the same protocol and for each horizon, for the anomaly prediction methods PAD \cite{s:jhin2023precursor}, A2P \cite{s:a2p}, IGCL \cite{s:zhao2025igcl}, TAP \cite{s:hu2026tap}, FCM \cite{s:zhao2024fcm} and RED-F \cite{s:chen2025redf}, taken from the supplementary material of \cite{s:evolve}; they cover the six benchmarks. The second is our own runs of the same seven methods on the fifteen datasets, four horizons and three seeds, with the data, splits, origins and evaluation code of \afs. EVOLVE and A2P are run from their official code, and FCM with the model of its official code and its training loop and scoring reproduced from that code. For the other four we wrote our own implementations from the papers: TAP and RED-F have no public code, the public code of IGCL implements a different model (a graph WaveNet trained with a min--max loss and without the memory bank of the paper), and in the public code of PAD the distillation term that trains the precursor branch compares two binarised outputs and passes no gradient, so that the branch is never trained. The details that the papers leave open are fixed once for all datasets and documented in our code. To these we add four TSAD models of the TSLib library \cite{s:wang2024tslib} distributed with TAB and EVOLVE, TimesNet \cite{s:wu2023timesnet}, PatchTST \cite{s:nie2023patchtst}, DLinear \cite{s:zeng2023dlinear} and iTransformer \cite{s:liu2024itransformer}, used as \emph{detect-and-hold} predictors (the held-score baselines of the article): each is trained by window reconstruction with its TAB adapter, scores the history window at each origin with the exponentially weighted mean of its reconstruction error that \afs uses in its persistence term (Section~3 of the article), and holds that score over the horizon. None of these methods was tuned on any dataset: each uses its published configuration where one exists (for EVOLVE, the official configurations described below; for FCM, that of its only published script, for MSL) and otherwise values fixed once for all datasets and horizons. All use $T=96$, except A2P, whose history equals the window of its detector, which tiles the horizon: 32, 64, 64 and 96 steps for the four horizons. Except EVOLVE and A2P, which keep the training settings of their code (A2P trains on the whole training part for 5 epochs, as in its script), they use the last 20\,\% of the training part for early stopping, train for at most 10 epochs (50 for PAD, instead of the 300 of its paper, for cost) and, on the large datasets, use a random subset of at most 60{,}000 training windows per epoch (2{,}048 for PAD, whose windows do not overlap, which affects only SMD and SWaT). The methods that score windows rather than steps (FCM, IGCL, TAP and PAD) assign the score of the history window to the whole horizon.

For EVOLVE, MSL and GECCO have official per-horizon configurations; for the other datasets, for which no configuration is published, we use those of MSL, which was designed for a univariate series. Our runs reproduce the published MSL results closely but are lower on the other benchmarks, by 8.5 VUS-ROC points on GECCO even with its official configuration, for reasons we could not identify; we report both references. We also ran the official code without its per-window normalisation on every dataset and horizon with the three seeds, which raises the average VUS-ROC over the fifteen datasets to 56.4 and VUS-PR to 16.5 (52.2 and 13.6 for the official configuration). In addition, with seed 2021, we ran on the fifteen datasets four configurations formed by the MSL and GECCO hyperparameters with 10 epochs or with the epochs of the official code. Some of these entries repeat a configuration in a separate run: the MSL hyperparameters with the epochs of the official code are the official configuration of every dataset except GECCO, where the GECCO ones are, and at $F=128$ the MSL and GECCO hyperparameters coincide. Two runs of the same configuration and seed can differ by several VUS-ROC points. When used for every dataset, three of them are slightly better than the official configuration in both metrics, namely the GECCO hyperparameters with the epochs of the official code and with 10 epochs and the MSL hyperparameters with 10 epochs (53.6, 52.5 and 52.7 VUS-ROC, and 13.8, 14.8 and 14.1 VUS-PR, against 52.2 and 13.6), whereas the fourth, which on fourteen datasets is a second run of the official configuration, is at the same level (52.4 and 13.6). The four enter the configuration selection of \cref{S:sec:selection} as separate candidates, and the configurations chosen there have also been run with seeds 2022 and 2023.

\begin{algorithm}[t]
\caption{Training and inference of \afs (equation numbers refer to the article)}\label{S:alg:afs}
\footnotesize
\begin{algorithmic}[1]
\Require training split (unlabelled, treated as normal), validation split; $T$, $F$
\State Train $E_\theta,g$ by minimising $\mathcal{L}_{\mathrm{rec}}$ \hfill(2)
\State Fit $\bar{\bm v}$ and $U_\kappa$ of (4) on lagged training vectors
\State Train $f$ by minimising $\mathcal{L}_{\mathrm{unc}}$ with $E_\theta$ frozen \hfill(6)
\State Normalise $e_c$, $p_c$ and $\eta_{c,\tau}$ per channel on the validation split
\State For training origins, score the true continuations: targets $y^{j}_\tau(o)$
\State Train $(\alpha,\beta,\phi)$ of (8) by minimising $\mathcal{L}_{\mathrm{risk}}$
\For{each test origin $o=T+kF$}
  \State State trajectories $\bm s^{\mathrm{rec}}_o,\bm s^{\mathrm{pca}}_o$ from $X_o$ only \hfill(3)--(5)
  \State $r^{j}_\tau(o)$ by Eq.~(8) and $u_\tau(o)$ by Eq.~(7), $\tau=1,\dots,F$
  \State Output $\hat R(o+\tau)=r^{\mathrm{rec}}_\tau(o)+r^{\mathrm{pca}}_\tau(o)+u_\tau(o)$ \hfill(11)
\EndFor
\end{algorithmic}
\end{algorithm}

\section{What the protocol measures}\label{S:sec:problem}

This section analyses what the protocol measures, first through the state of the history (\cref{S:sec:state}) and then through the affiliation F1 (\cref{S:sec:aff}).

\subsection{The state of the history}\label{S:sec:state}

\Cref{S:tab:oracle} shows how much of the protocol is explained by the first term of Eq.~(1) of the article, with a diagnostic on the fifteen datasets of the article. Predicting, for the whole horizon, the fraction of the observed history that is labelled anomalous, a label-based proxy of $\pi$ used with $\rho_\tau=1$ and $h_\tau=0$, which uses labels of the history but never of the future, attains 74.4 VUS-ROC and 48.8 VUS-PR on average, far above every method we ran; it is weak only where events are very short and the history says little about the next steps, as on CalIt2 and Creditcard. A simple unsupervised statistic of the history, the variance of its window, is at the level of EVOLVE in VUS-ROC (51.6 against 52.2) and above it in VUS-PR (17.8 against 13.6, on eleven of the fifteen datasets). TSAP under this protocol is largely about recognising the current anomalous state and its persistence; anticipating onsets matters, but less. The VUS window is set from the median length of the test anomalies, and therefore depends on the test labels. We keep it for comparability with the published results, report chance levels obtained with the same choice (\cref{S:tab:main,S:tab:holdout}) and repeat the comparison with a window that uses no labels (\cref{S:sec:rerun}).

\begin{table}[t]
\centering\footnotesize\setlength{\tabcolsep}{3pt}
\caption{Diagnostic signals under the protocol of Section~2.3 of the article on the fifteen datasets (average of four horizons; EVOLVE and random scores also of three seeds). Bench.: the six benchmarks; Add.: the nine additional datasets. EVOLVE: official code. History variance: variance of the history window, an unsupervised statistic. History oracle: predicts, for the whole horizon, the fraction of the observed history window that is labelled anomalous; it uses labels and is not a valid predictor; it illustrates how much the state of the history explains.}\label{S:tab:oracle}
\fitbox{\begin{tabular}{lcccccc}
\toprule
& \multicolumn{3}{c}{VUS-ROC} & \multicolumn{3}{c}{VUS-PR} \\
\cmidrule(lr){2-4}\cmidrule(lr){5-7}
Signal & Bench. & Add. & All & Bench. & Add. & All \\
\midrule
Uniform random scores & 52.7 & 50.9 & 51.6 & 14.3 & 8.0 & 10.5 \\
EVOLVE (official code) & 53.1 & 51.6 & 52.2 & 17.7 & 10.8 & 13.6 \\
History variance & 51.1 & 51.9 & 51.6 & 19.2 & 16.8 & 17.8 \\
History oracle & 70.2 & 77.3 & 74.4 & 44.7 & 51.5 & 48.8 \\
\bottomrule
\end{tabular}}
\end{table}

\subsection{Affiliation F1}\label{S:sec:aff}

EVOLVE also reports the affiliation F1 \cite{s:huet2022affiliation} of the binary predictions obtained by flagging the top $q$\,\% of the test scores, with the best $q\in\{1,\dots,50\}$ chosen on the test labels. We do not use it, because under this protocol it does not rank anomaly predictors. With the best of the 50 thresholds, uniform random scores obtain between 66.1 and 71.5 on the six benchmarks, above the published EVOLVE results on SWAN and GECCO, and the metric rewards predictions spread over many short segments. On SWAN, whose labels form more than 6{,}000 segments with a median length of one step, the best threshold of EVOLVE yields 13{,}594 predicted segments against 2{,}120 for \afs, with similar affiliation precision (0.54 and 0.55) but higher recall (0.84 and 0.59), in a run with $F=128$ and seed 2022; in the same run, adding Gaussian noise of 0.1, 0.25, 0.5 and 1 standard deviations to the score of \afs, which removes information but fragments the predictions, raises its affiliation F1 from 56.2 to 57.3, 59.7, 62.2 and 63.9. With thresholds fixed without labels, flagging the top 1, 5 and 10\,\% of the scores (all the steps tied at the threshold are flagged), uniform random scores drawn at every step obtain 54.1, 60.1 and 62.4 on the fifteen datasets, more than any of the twelve methods of \cref{S:sec:rerun} except A2P (55.1, 61.6 and 63.4). This agrees with TSB-AD, which finds that affiliation F1 barely separates scores of very different quality and recommends VUS-PR \cite{s:liu2024elephant}.

Other protocols reduce the weight of ongoing anomalies: FCM scores only the first window in which a continuous anomaly appears \cite{s:zhao2024fcm}, and lead-time-aware metrics, such as those of You et al. \cite{s:you2024anomaly}, PATE \cite{s:ghorbani2024pate} and FATE \cite{s:kang2026fate}, reward early detections explicitly.

\section{Comparison with published results and results by dataset}\label{S:sec:results}

This section gives the results on the six benchmarks (\cref{S:sec:six}), their statistical comparison with the published results (\cref{S:sec:pubstats}) and the results on the additional datasets (\cref{S:sec:additional}).

\subsection{Six benchmarks of EVOLVE}\label{S:sec:six}

\Cref{S:tab:main} reports the results on the six benchmarks, next to the scores of uniform random predictions under the same protocol. \afs obtains the best average VUS-ROC and VUS-PR, 2.2 and 2.7 points above the published EVOLVE results and 9.2 and 3.4 points above our runs of the official code, and is the best method on four of six datasets in VUS-ROC and on five of six in VUS-PR. The chance levels qualify these numbers. In VUS-ROC, random scores obtain between 40.6 (SWAN) and 59.1 (Genesis): on GECCO, \afs (58.3) and our EVOLVE runs (57.1) are slightly below the random level (58.8), and only the published EVOLVE is clearly above it, and on SWAN all methods are within seven points of it. The gain of \afs over the published EVOLVE is larger on the development benchmarks (MSL, PSM and SMD: $+3.6$ VUS-ROC and $+3.5$ VUS-PR points) than on the benchmarks run with the frozen model (SWAN, GECCO and Genesis: $+0.8$ and $+2.0$). Our reproduction of EVOLVE matches the published results on MSL but is lower on the other benchmarks, notably on Genesis, PSM and GECCO.

\begin{table*}[t]
\centering\footnotesize
\setlength{\tabcolsep}{3.2pt}
\caption{Results on the six benchmarks of EVOLVE (average of horizons 32, 64, 128 and 192; mean $\pm$ standard deviation over three seeds). Rand.: uniform random scores under the same protocol (mean of three seeds), as a chance reference. EVOLVE$^{\dagger}$: results published in \cite{s:evolve}. EVOLVE: official code run by us. Best value of the three methods in bold.}\label{S:tab:main}
\fitbox{%
\begin{tabular}{lcccccccc}
\toprule
 & \multicolumn{4}{c}{VUS-ROC} & \multicolumn{4}{c}{VUS-PR} \\
\cmidrule(lr){2-5}\cmidrule(lr){6-9}
Dataset & Rand. & EVOLVE$^{\dagger}$ & EVOLVE & AFS & Rand. & EVOLVE$^{\dagger}$ & EVOLVE & AFS \\
\midrule
MSL & 58.6 & 70.2 & \textbf{72.6\,{\scriptsize$\pm$0.6}} & 68.5\,{\scriptsize$\pm$0.9} & 15.5 & 23.8 & \textbf{25.3\,{\scriptsize$\pm$0.7}} & 24.6\,{\scriptsize$\pm$0.4} \\
PSM & 47.7 & 52.7 & 48.7\,{\scriptsize$\pm$0.1} & \textbf{60.6\,{\scriptsize$\pm$1.6}} & 28.0 & 36.1 & 32.9\,{\scriptsize$\pm$0.7} & \textbf{44.2\,{\scriptsize$\pm$1.6}} \\
SMD & 51.6 & 57.8 & 56.5\,{\scriptsize$\pm$0.3} & \textbf{62.5\,{\scriptsize$\pm$0.3}} & 4.53 & 6.93 & 7.76\,{\scriptsize$\pm$0.58} & \textbf{8.53\,{\scriptsize$\pm$0.23}} \\
SWAN & 40.6 & 42.5 & 40.5\,{\scriptsize$\pm$0.7} & \textbf{46.8\,{\scriptsize$\pm$1.9}} & 35.2 & 37.8 & 35.9\,{\scriptsize$\pm$0.5} & \textbf{43.2\,{\scriptsize$\pm$2.0}} \\
GECCO & 58.8 & \textbf{65.6} & 57.1\,{\scriptsize$\pm$1.2} & 58.3\,{\scriptsize$\pm$0.7} & 1.66 & 3.98 & 3.52\,{\scriptsize$\pm$0.33} & \textbf{4.34\,{\scriptsize$\pm$0.96}} \\
Genesis & 59.1 & 72.0 & 43.3\,{\scriptsize$\pm$2.8} & \textbf{77.5\,{\scriptsize$\pm$2.4}} & 0.70 & 2.08 & 1.06\,{\scriptsize$\pm$0.24} & \textbf{2.24\,{\scriptsize$\pm$0.42}} \\
\midrule
Average & 52.7 & 60.1 & 53.1 & \textbf{62.4} & 14.3 & 18.5 & 17.7 & \textbf{21.2} \\
\bottomrule
\end{tabular}
}
\end{table*}

\subsection{Statistical comparison with published results}\label{S:sec:pubstats}

Table~4 of the article compares \afs with the published anomaly prediction methods with the six benchmarks as blocks. The Friedman and Iman--Davenport tests reject the hypothesis that all methods perform equally in both metrics ($p<10^{-3}$). \afs has the best average rank in VUS-ROC (1.33) and VUS-PR (1.00). With \afs as control, Holm's procedure finds it significantly better than PAD, RED-F, TAP and FCM in VUS-ROC (A2P and IGCL, $p_{\mathrm{Holm}}=0.055$) and than the six earlier methods in VUS-PR, but it does not separate \afs from the published EVOLVE in either metric. Paired over the six datasets, \afs exceeds the published EVOLVE by $+2.7$ VUS-PR points (95\,\% bootstrap interval $[+0.6,+5.3]$), on all six datasets, and by $+2.2$ VUS-ROC points ($[-2.3,+5.9]$), on four of six. The gain in VUS-PR is thus consistent across datasets, whereas the gain in VUS-ROC is within the variation between them. With the 24 dataset--horizon cells as blocks, which are not independent, the ranking is the same in VUS-ROC, and in VUS-PR only two pairs of neighbouring methods change places. \Cref{S:sec:rerun} repeats the comparison with our own runs of these methods on the fifteen datasets.

\subsection{Additional datasets}\label{S:sec:additional}

\Cref{S:tab:holdout} reports the nine additional datasets, for which no published results exist. \afs raises the average VUS-ROC of the official EVOLVE code from 51.6 to 63.1 and the average VUS-PR from 10.8 to 14.2. It is better than EVOLVE in both metrics on CalIt2, ECG, PUMP, CICIDS, Creditcard, DLR and SWaT, and below it in both on NYC, a dataset with a single labelled event. On SWaT the official EVOLVE code is far below the random reference in VUS-ROC (34.3 against 54.9), whereas \afs reaches 72.8. On CICIDS and Creditcard, whose anomalies are isolated points, both methods have a low VUS-ROC (44.5 and 46.4 for \afs, 37.8 and 40.4 for EVOLVE, 37.2 and 38.7 for random scores), and a VUS-PR below 0.3, so the differences there carry little weight; on CalIt2 the official EVOLVE code is below the random reference (39.4 against 51.7). SMAP defeats both methods: random scores obtain a VUS-ROC of 53.4, against 44.0 for \afs and 44.8 for EVOLVE.

\begin{table*}[t]
\centering\footnotesize
\setlength{\tabcolsep}{4pt}
\caption{Results on the nine additional datasets, evaluated with the frozen model (average of four horizons; mean $\pm$ standard deviation over three seeds). EVOLVE: official code run by us, with the MSL configuration. Rand.: uniform random scores (mean of three seeds). Best value of EVOLVE and \afs in bold.}\label{S:tab:holdout}
\fitbox{%
\begin{tabular}{lcccccc}
\toprule
 & \multicolumn{3}{c}{VUS-ROC} & \multicolumn{3}{c}{VUS-PR} \\
\cmidrule(lr){2-4}\cmidrule(lr){5-7}
Dataset & Rand. & EVOLVE & AFS & Rand. & EVOLVE & AFS \\
\midrule
CalIt2 & 51.7 & 39.4\,{\scriptsize$\pm$2.6} & \textbf{63.5\,{\scriptsize$\pm$0.8}} & 4.31 & 3.64\,{\scriptsize$\pm$0.19} & \textbf{7.13\,{\scriptsize$\pm$0.50}} \\
NYC & 62.1 & \textbf{64.7\,{\scriptsize$\pm$3.2}} & 64.4\,{\scriptsize$\pm$1.0} & 4.44 & \textbf{5.31\,{\scriptsize$\pm$1.57}} & 4.71\,{\scriptsize$\pm$0.10} \\
ECG & 41.0 & 55.8\,{\scriptsize$\pm$0.8} & \textbf{66.6\,{\scriptsize$\pm$0.1}} & 17.3 & 24.6\,{\scriptsize$\pm$0.5} & \textbf{31.5\,{\scriptsize$\pm$0.2}} \\
PUMP & 57.8 & 56.8\,{\scriptsize$\pm$2.0} & \textbf{74.4\,{\scriptsize$\pm$2.0}} & 14.2 & 18.0\,{\scriptsize$\pm$1.0} & \textbf{20.7\,{\scriptsize$\pm$1.1}} \\
CICIDS & 37.2 & 37.8\,{\scriptsize$\pm$2.7} & \textbf{44.5\,{\scriptsize$\pm$1.7}} & 0.11 & 0.11\,{\scriptsize$\pm$0.01} & \textbf{0.13\,{\scriptsize$\pm$0.01}} \\
Creditcard & 38.7 & 40.4\,{\scriptsize$\pm$0.6} & \textbf{46.4\,{\scriptsize$\pm$0.7}} & 0.19 & 0.20\,{\scriptsize$\pm$0.00} & \textbf{0.29\,{\scriptsize$\pm$0.01}} \\
DLR & 61.7 & 90.5\,{\scriptsize$\pm$1.3} & \textbf{91.7\,{\scriptsize$\pm$0.8}} & 1.79 & 21.2\,{\scriptsize$\pm$2.2} & \textbf{21.9\,{\scriptsize$\pm$7.1}} \\
SMAP & 53.4 & \textbf{44.8\,{\scriptsize$\pm$0.5}} & 44.0\,{\scriptsize$\pm$0.2} & 14.6 & \textbf{12.9\,{\scriptsize$\pm$0.1}} & \textbf{12.9\,{\scriptsize$\pm$0.1}} \\
SWaT & 54.9 & 34.3\,{\scriptsize$\pm$0.4} & \textbf{72.8\,{\scriptsize$\pm$1.2}} & 14.8 & 11.7\,{\scriptsize$\pm$0.0} & \textbf{28.2\,{\scriptsize$\pm$0.4}} \\
\midrule
Average & 50.9 & 51.6 & \textbf{63.1} & 8.0 & 10.8 & \textbf{14.2} \\
\bottomrule
\end{tabular}
}
\end{table*}

\Cref{S:tab:tests} tests the differences with the datasets as units. Over the fifteen datasets, \afs is better than the official EVOLVE code on twelve in VUS-ROC (mean difference $+10.6$ points, exact Wilcoxon $p=0.002$) and on twelve in VUS-PR ($+3.4$, $p=0.003$). On the nine additional datasets alone the gains reach $p=0.020$ and $0.039$, uncorrected for the two metrics; on the six benchmarks they have the same sign but, with six datasets, are not significant on their own.

\begin{table}[t]
\centering\footnotesize\setlength{\tabcolsep}{3pt}
\caption{Paired comparison of \afs and the official EVOLVE code with the datasets as units (each averaged over horizons and seeds). Wins: datasets on which \afs is better. Mean $\Delta$: mean difference (\afs minus EVOLVE) with a 95\,\% bootstrap interval over datasets. $p$: exact two-sided Wilcoxon signed-rank test over datasets. Cells won: dataset--horizon cells on which \afs is better, for reference.}\label{S:tab:tests}
\fitbox{%
\begin{tabular}{llcccc}
\toprule
Datasets & Metric & Wins & Mean $\Delta$ [95\,\% CI] & $p$ & Cells won \\
\midrule
Benchmark (6) & VUS-ROC & 5/6 & $+9.22$ [$+1.0$, $+20.3$] & 0.094 & 18/24 \\
 & VUS-PR & 5/6 & $+3.43$ [$+0.3$, $+7.2$] & 0.062 & 18/24 \\
\midrule
Additional (9) & VUS-ROC & 7/9 & $+11.53$ [$+4.4$, $+20.1$] & 0.020 & 31/36 \\
 & VUS-PR & 7/9 & $+3.31$ [$+0.6$, $+7.1$] & 0.039 & 30/36 \\
\midrule
All (15) & VUS-ROC & 12/15 & $+10.61$ [$+4.8$, $+17.3$] & 0.002 & 49/60 \\
 & VUS-PR & 12/15 & $+3.36$ [$+1.2$, $+6.0$] & 0.003 & 48/60 \\
\bottomrule
\end{tabular}
}
\end{table}

Both methods degrade as the horizon grows: averaged over the fifteen datasets, the VUS-ROC of \afs falls from 64.4 at $F=32$ to 61.4 at $F=192$ and that of EVOLVE from 55.5 to 49.7, and \afs keeps its advantage at every horizon in VUS-ROC and VUS-PR.

\section{Further comparisons with the eleven methods}\label{S:sec:rerun}

\Cref{S:tab:baselines} compares \afs with our runs of the seven anomaly prediction methods and of the four detect-and-hold models of TSLib on the fifteen datasets (\cref{S:sec:setup}). The Friedman and Iman--Davenport tests reject the hypothesis that all the methods perform equally in both metrics ($p<10^{-4}$). \afs has the best average rank in VUS-ROC (2.87) and the second in VUS-PR (4.27, after TimesNet with 4.13), where FCM has the highest mean (18.1 against 17.0 for \afs), owing to DLR, SWaT, NYC and PUMP. Paired over the datasets, \afs is better in VUS-ROC than each anomaly prediction method on at least twelve of the fifteen datasets, significantly for EVOLVE, A2P, FCM, IGCL, TAP and PAD (exact Wilcoxon test with Holm's correction, $p\le0.011$) and not for RED-F ($p=0.051$); the rank-based post-hoc test of \cref{S:tab:baselines}, which compares the twelve methods at once and is less powerful, confirms the differences with FCM, IGCL, TAP and PAD but not with EVOLVE and A2P ($p_{\mathrm{Holm}}=0.051$ and $0.059$); in VUS-PR, both tests find it significantly better than EVOLVE, A2P and TAP, and the post-hoc test leaves PAD at the threshold ($p_{\mathrm{Holm}}=0.050$). In VUS-ROC, five of the seven anomaly prediction methods are below uniform random scores on average (51.6), and EVOLVE is 0.6 points above them. Across the three seeds, the standard deviation of \afs over seeds in each dataset--horizon cell, averaged over the cells, is 2.0 VUS-ROC and 1.3 VUS-PR points, against 3.3 and 1.1 for EVOLVE and between 1.7 and 6.8 VUS-ROC points for the other anomaly prediction methods; the detect-and-hold models, which train one reconstruction model with fixed settings, vary less (0.2 to 0.8). The largest variation of \afs is on GECCO and Genesis (6.4 and 4.4 VUS-ROC), whose test sets contain 22 and 3 events.

A score below chance may rank in the wrong direction, for instance because of an error in a re-implementation, so we also evaluated the opposite of every score on the fifteen datasets (A2P, whose history is shorter, is left out of this summary). No method is inverted on all of them. TAP and PAD are inverted on ten of the fifteen, but their opposites are not good either (48.5 and 48.9 VUS-ROC on average, against 40.0 and 40.4), so their scores carry little information in either direction rather than being reversed. The check also shows that the uniform random reference is optimistic for many of the methods. For a score that is constant over each horizon, as those of the window-level scorers and of the detect-and-hold models are, the VUS-ROC of the score and that of its opposite add up to about 89 instead of 100 (87.9 to 90.0 for these eight methods), while the per-step scores of EVOLVE and RED-F add up to 96.9 and 98.0. We therefore measured a second chance level: a uniform random score drawn once per origin and held over its horizon obtains 44.8 VUS-ROC on average (10.6 VUS-PR), against 51.6 for one drawn at every step. Against this reference IGCL is 1.4 points above, TAP and PAD remain 4.8 and 4.4 points below, and the detect-and-hold models are about 10 points above; \afs, whose score varies along the horizon, is 11.2 points above the per-step reference. Breaking the ties of the held random score with a negligible random perturbation changes its VUS-ROC by less than 0.1 points on average and by at most 0.6 on any dataset, so the difference comes from how the range-based metric credits blocks of equal scores, not from ties, and it affects the window-level predictors and the detect-and-hold baselines alike. Being a few points below the random reference is therefore not in itself a sign of an inverted or broken score. Three datasets stand out in this check: SWaT and SMAP invert the scores of nine of the ten re-run methods checked and CalIt2 those of eight, the detect-and-hold models included, which points to a property of these datasets rather than of the methods; \afs is also below the random reference on SMAP, but not on SWaT (72.8 against 54.9).

For the same reason we also computed the point-wise AUC-ROC and AUC-PR of the twelve methods on the steps covered by the origins (\cref{S:tab:pointwise}). They grant no tolerance window, count ties as half in AUC-ROC, and give random scores the same level whether they are drawn at every step or held over the horizon (49.4 and 49.1 AUC-ROC). \afs has the highest mean (66.2) and the best average rank (4.07) in point-wise AUC-ROC, ahead of the four detect-and-hold models (59.5 to 60.6; ranks 4.47 to 5.20) and of FCM (59.6), and well ahead of the other anomaly prediction methods (44.1 to 55.2). The Wilcoxon test with Holm's correction finds it significantly better than EVOLVE, A2P, TAP and PAD; its advantage over the detect-and-hold models, 5.5 to 6.7 points on seven or eight of the fifteen datasets, is not significant. In point-wise AUC-PR, \afs (17.8) shares the best average rank with TimesNet (4.27), is on a par with FCM (19.5) and the other detect-and-hold models, and is significantly better than EVOLVE, A2P, TAP and RED-F. The ranking of \cref{S:tab:baselines} is therefore not an artefact of the tolerance of the range-based metric.

\begin{table}[t]
\centering\footnotesize\setlength{\tabcolsep}{2.5pt}
\caption{Point-wise AUC-ROC and AUC-PR of the twelve methods of \cref{S:tab:baselines} on the steps covered by the origins (fifteen datasets, each averaged over four horizons and three seeds; ties count as half in AUC-ROC). Bench.: six benchmarks; Add.: nine additional datasets; Rank: average Friedman rank among the twelve methods. $^*$Our implementation; $^h$detect-and-hold. Best value in bold.}\label{S:tab:pointwise}
\fitbox{%
\begin{tabular}{lcccccccc}
\toprule
 & \multicolumn{4}{c}{Point-wise AUC-ROC} & \multicolumn{4}{c}{Point-wise AUC-PR} \\
\cmidrule(lr){2-5}\cmidrule(lr){6-9}
Method & Bench. & Add. & All & Rank & Bench. & Add. & All & Rank \\
\midrule
\afs & 65.4 & \textbf{66.7} & \textbf{66.2} & \textbf{4.07} & 25.0 & 13.1 & 17.8 & \textbf{4.27} \\
EVOLVE (ours) & 57.3 & 50.8 & 53.4 & 7.87 & 17.9 & 8.6 & 12.3 & 8.40 \\
A2P & 50.4 & 48.4 & 49.2 & 8.07 & 13.5 & 6.8 & 9.5 & 9.13 \\
FCM & 53.9 & 63.4 & 59.6 & 5.73 & 20.2 & \textbf{19.0} & \textbf{19.5} & 5.40 \\
IGCL$^*$ & 52.7 & 52.0 & 52.3 & 6.80 & 17.4 & 8.2 & 11.9 & 7.47 \\
TAP$^*$ & 48.9 & 40.9 & 44.1 & 10.00 & 14.3 & 5.9 & 9.3 & 10.27 \\
PAD$^*$ & 45.4 & 46.3 & 45.9 & 8.93 & 16.0 & 8.2 & 11.3 & 6.87 \\
RED-F$^*$ & 60.5 & 51.7 & 55.2 & 6.93 & 20.0 & 9.1 & 13.5 & 7.60 \\
TimesNet$^h$ & 66.4 & 56.1 & 60.2 & 5.20 & \textbf{25.8} & 11.9 & 17.5 & \textbf{4.27} \\
PatchTST$^h$ & \textbf{66.7} & 54.7 & 59.5 & 4.47 & 23.5 & 11.8 & 16.5 & 5.07 \\
DLinear$^h$ & 63.9 & 58.4 & 60.6 & 4.73 & 22.1 & 12.3 & 16.2 & 4.33 \\
iTransformer$^h$ & 63.7 & 56.7 & 59.5 & 5.20 & 21.8 & 12.0 & 15.9 & 4.93 \\
\midrule
Random, every step & 50.2 & 48.9 & 49.4 & -- & 12.8 & 6.3 & 8.9 & -- \\
Random, held over the horizon & 49.9 & 48.5 & 49.1 & -- & 13.1 & 6.8 & 9.3 & -- \\
Friedman $p$ & \multicolumn{4}{c}{$<10^{-4}$} & \multicolumn{4}{c}{$<10^{-4}$} \\
\bottomrule
\end{tabular}
}
\end{table}

The VUS window of the protocol uses the test labels (\cref{S:sec:problem}), so we also re-evaluated all the methods with a window equal to the horizon $F$, which uses none. With the label-free window, \afs is first by a wide margin: it obtains 70.9 VUS-ROC on average, against 63.3 for the next methods, RED-F and DLinear, and 61.2 and 52.2 for random scores drawn at every step and once per origin; its average rank is 2.73, it is ahead of each of the other eleven methods on at least eleven datasets, and the Bayesian signed-rank test gives a probability between 0.98 and 1.00 that it is better than each of them. In VUS-PR it has the highest mean (24.8, level with DLinear) and the best average rank (3.80), on a par with the detect-and-hold models and FCM and ahead of EVOLVE (20.8) and the other anomaly prediction methods.

The detect-and-hold models give a different picture. Generic reconstruction detectors whose state is held constant over the horizon obtain 54.7 to 55.5 in VUS-ROC, more than any of the anomaly prediction methods, and are on a par with \afs in VUS-PR (16.5 to 17.1, against 17.0), with no significant difference. \afs is ahead of them in VUS-ROC by 7.3 to 8.1 points on average and on eleven or twelve of the fifteen datasets, but not significantly once corrected for the eleven comparisons (Wilcoxon $p=0.051$). A test of significance can only fail to separate methods; the Bayesian signed-rank test \cite{s:benavoli2017time}, with a region of practical equivalence of one point, estimates instead how probable it is that one method is better, practically equivalent or worse. In VUS-ROC it gives a probability between 0.98 and 1.00 that \afs is better than each of the four detect-and-hold models, and of at least 0.99 against each anomaly prediction method. In VUS-PR, practical equivalence is the most probable outcome against PatchTST, DLinear and iTransformer (0.57 to 0.72), \afs is more probably better than worse against TimesNet (0.47 against 0.34) and FCM (0.61 against 0.39), and it is better than EVOLVE with probability 0.76. On SWaT, CalIt2 and SMAP the four models are below random scores in VUS-ROC (32.1 to 41.2 on SWaT, against 54.9), whereas on DLR, whose single event lasts 108 steps, three of them reach a VUS-PR of about 50, against 21.9 for \afs. On the six benchmarks, TimesNet with its held state obtains a higher VUS-PR than the published EVOLVE results and than \afs (21.4 against 18.5 and 21.2).

VUS-PR is dominated by the datasets with many anomalous steps, and a region of practical equivalence of one point is wide on datasets whose chance level is below one point, such as CICIDS and Creditcard. Dividing the VUS-PR of each dataset by that of random scores leaves the ranks unchanged; in geometric mean, \afs obtains 1.86 times the chance level, against 2.00 for TimesNet, 1.72 to 1.79 for FCM and the other detect-and-hold models, 1.44 for EVOLVE and 0.93 to 1.57 for the other anomaly prediction methods. With a relative region of practical equivalence of 5\,\%, the Bayesian test finds \afs better than EVOLVE, A2P, IGCL, TAP, PAD and RED-F with probability above 0.92, and no clear difference with FCM and the detect-and-hold models. Three datasets, Genesis, NYC and DLR, have fewer than five labelled events, so that a single event can decide their averages. Without them, \afs is better than each of the other eleven methods in VUS-ROC (59.1 against at most 50.5, on at least nine of the twelve datasets; Holm $p\le0.054$, and below 0.05 for nine of the eleven), and it has the highest mean (18.8) and the best average rank (3.83) in VUS-PR, where its differences with FCM and the detect-and-hold models, 0.9 to 2.9 points, are not significant (Wilcoxon $p\ge0.092$).

Our runs differ from the published ones on the six benchmarks. Our runs of A2P match the published average VUS-ROC (51.0 against 51.6), those of RED-F exceed it (57.7 against 49.2), and those of IGCL, TAP, PAD and FCM are 7 to 10 points lower (43.9, 41.4, 36.9 and 43.6 against 52.5, 51.0, 46.9 and 50.4). Three of these four are our own implementations, whose undocumented details may differ from those of the authors; for FCM, we use the model of the official code, with its training and scoring reproduced from that code and the configuration of its MSL script. Against either set of results, \afs ranks first in VUS-ROC.

Our runs of EVOLVE are also below its published results, by 28.7 VUS-ROC points on Genesis (\cref{S:tab:main}), so we checked that the comparison does not rest on a few datasets. Without Genesis and SWaT, the two datasets that contribute most to the difference between \afs and EVOLVE, the first of which is also the one with the largest reproduction gap, \afs is still ahead of EVOLVE by 6.7 VUS-ROC and 2.5 VUS-PR points on average (median differences 6.0 and 0.8) and on ten of the thirteen datasets ($p=0.006$ and $0.013$, exact Wilcoxon test). The configuration of EVOLVE without per-window normalisation is better than the official one on our runs, so we also ran it on the fifteen datasets with the four horizons and three seeds (\cref{S:sec:setup}). It obtains 56.4 VUS-ROC and 16.5 VUS-PR, against 52.2 and 13.6 for the official configuration, and its mean VUS-ROC would be the second highest of \cref{S:tab:baselines}. \afs remains ahead of it in VUS-ROC, with 62.8 against 56.4, on eleven of the fifteen datasets ($p=0.012$, exact Wilcoxon test; the Bayesian test gives a probability above 0.99 that \afs is better). In VUS-PR the two are level (17.0 against 16.5, $p=0.30$): without the normalisation EVOLVE reaches 45.6 VUS-PR on SWaT, against 28.2 for \afs.

\begin{table*}[t]
\centering\footnotesize
\caption{Comparison with our runs of the anomaly prediction methods and of four detect-and-hold models on the fifteen datasets, with the datasets as blocks (each averaged over four horizons and three seeds). Mean: average over the datasets. Rank: average Friedman rank among the twelve methods (1 is best). $p_{\mathrm{Holm}}$: post-hoc Holm test with \afs as control. EVOLVE and A2P: official code; FCM: official model, with its training and scoring reproduced from its code; $^*$: our implementation from the paper (\cref{S:sec:setup}). Detect-and-hold: TSAD models of TSLib whose score of the history window, an exponentially weighted mean of the reconstruction error, is held over the horizon. Random: uniform random scores drawn at every step or once per origin and held over its horizon, not ranked. Best value in bold.}\label{S:tab:baselines}
\fitbox{%
\begin{tabular}{lcccccc}
\toprule
 & \multicolumn{3}{c}{VUS-ROC} & \multicolumn{3}{c}{VUS-PR} \\
\cmidrule(lr){2-4}\cmidrule(lr){5-7}
Method & Mean & Rank & $p_{\mathrm{Holm}}$ & Mean & Rank & $p_{\mathrm{Holm}}$ \\
\midrule
\afs & \textbf{62.8} & \textbf{2.87} & -- & 17.0 & 4.27 & -- \\
\multicolumn{7}{l}{\emph{Anomaly prediction}} \\
EVOLVE (ours) & 52.2 & 6.40 & 0.051 & 13.6 & 8.00 & 0.041 \\
A2P & 50.0 & 6.27 & 0.059 & 11.2 & 8.73 & 0.007 \\
FCM & 51.0 & 7.00 & 0.014 & \textbf{18.1} & 5.20 & 1.00 \\
IGCL$^*$ & 46.2 & 7.60 & 0.003 & 11.8 & 7.67 & 0.069 \\
TAP$^*$ & 40.0 & 10.53 & $<10^{-4}$ & 9.9 & 10.73 & $<10^{-4}$ \\
PAD$^*$ & 40.4 & 9.60 & $<10^{-4}$ & 11.7 & 7.87 & 0.050 \\
RED-F$^*$ & 54.4 & 5.53 & 0.13 & 15.2 & 6.93 & 0.26 \\
\multicolumn{7}{l}{\emph{Detect-and-hold (TSLib)}} \\
TimesNet & 54.7 & 6.00 & 0.087 & 16.8 & \textbf{4.13} & 1.00 \\
PatchTST & 55.0 & 5.27 & 0.14 & 17.1 & 4.47 & 1.00 \\
DLinear & 55.5 & 5.07 & 0.14 & 16.7 & 4.87 & 1.00 \\
iTransformer & 54.7 & 5.87 & 0.091 & 16.5 & 5.13 & 1.00 \\
\multicolumn{7}{l}{\emph{Chance level}} \\
Random, per step & 51.6 & -- & -- & 10.5 & -- & -- \\
Random, held over the horizon & 44.8 & -- & -- & 10.6 & -- & -- \\
\midrule
Friedman $p$ & \multicolumn{3}{c}{$<10^{-4}$} & \multicolumn{3}{c}{$<10^{-4}$} \\
Iman--Davenport $p$ & \multicolumn{3}{c}{$<10^{-4}$} & \multicolumn{3}{c}{$<10^{-4}$} \\
\bottomrule
\end{tabular}
}
\end{table*}

The three benchmarks on which the model was designed (MSL, PSM and SMD) are part of these averages, so we repeated the comparison without them. On the remaining twelve datasets \afs obtains 62.6 VUS-ROC, against 62.8 on all fifteen, and its average rank is 2.83, with the next method at 5.33. It is ahead of each of the other eleven methods on at least nine of the twelve datasets, and on all twelve against TAP; the Wilcoxon test gives $p<0.05$ against every one of them before correction and against EVOLVE, IGCL, PAD and TAP after Holm's correction. In VUS-PR its rank (4.42) is second to that of TimesNet (4.17), as on the fifteen datasets. The advantage of \afs is therefore not tied to the data used to design it.

\section{Per-cell configuration selection}\label{S:sec:selection}

The main results use a single configuration of \afs for every dataset and horizon and the official configurations of EVOLVE. TAB evaluates several hyperparameter settings of each method and reports the best results \cite{s:tab2025}, and the official scripts of EVOLVE use a different configuration for each dataset and horizon. To compare under this practice, this section lets each method choose, for every dataset and horizon, one configuration from a grid fixed in advance, with the same rule for both: the configuration with the best mean rank in VUS-ROC and VUS-PR within the grid, ties broken by VUS-PR. The grid of \afs contains the model, the model without future uncertainty and the three volatility variants described in \cref{S:sec:variants}; that of EVOLVE contains the six entries of \cref{S:sec:setup}, some of which are separate runs of the same configuration. The selection covers the fifteen datasets and uses the test labels, as in TAB and EVOLVE, and is therefore optimistic for both methods; as a check, the configuration is also chosen with seed 2021 and evaluated on seeds 2022 and 2023.

Table~7 of the article compares the methods when each chooses its configuration for every dataset and horizon. Against the published EVOLVE results, which already reflect per-horizon configurations, \afs raises the average VUS-ROC from 60.1 to 64.2 and VUS-PR from 18.5 to 22.4, on 18 and 20 of the 24 cells; with the datasets as units, the VUS-PR gain holds on all six benchmarks (exact Wilcoxon $p=0.031$) and the VUS-ROC gain on four ($p=0.16$). The selection raises the averages of \afs over its single configuration by 1.8 VUS-ROC and 1.2 VUS-PR points on these datasets, and choosing the configuration with seed 2021 and evaluating it on seeds 2022 and 2023 gives almost the same averages (63.5 and 22.0). Against our runs of EVOLVE on the fifteen datasets, with both methods choosing their configuration with seed 2021 and evaluated on the three seeds in the 60 cells, \afs is better in VUS-ROC (63.9 against 59.0; twelve of fifteen datasets, $p=0.012$) and VUS-PR (20.1 against 18.0; thirteen of fifteen, $p=0.035$), and evaluating on seeds 2022 and 2023 alone, which take no part in the choice, gives the same conclusions. SMAP and SWaT are the datasets on which EVOLVE is ahead in both metrics. On SMAP both methods remain below the random level in VUS-ROC (53.4), whereas on SWaT EVOLVE chooses the configuration without per-window normalisation in every cell, which raises its VUS-ROC from 34.3 with the official configuration, below the random level (54.9), to 74.6, against 72.3 for \afs. With seed 2021, as in the comparison with our runs, \afs chooses the model itself for 16 of the 60 cells, a volatility variant for 31 and the variant without uncertainty for 13, and EVOLVE chooses the configuration without per-window normalisation for 24 cells, the official one for 4 and one of the four additional configurations for the other 32.

New seeds do not show whether a choice carries over to new data, so we also split every test series into two halves. Each method chooses its configuration in each cell on the first half and is evaluated on the second, and we compare this with the choice made on the second half itself, as the protocol does with the whole test set. For this check, \afs uses the mean of its three seeds and EVOLVE seed 2021, and the VUS window is computed once from the labels of the whole test series. Eleven of the fifteen datasets have events in both halves (DLR, NYC and CICIDS have none in the second and Genesis none in the first). Choosing on the second half raises the default configuration of EVOLVE by 16.4 VUS-ROC and 11.7 VUS-PR points on that half, and that of \afs by 1.6 and 1.0. Choosing on the first half raises them by only 3.5 and 1.2 for EVOLVE, and changes those of \afs by 0.1 and $-0.6$. The largest difference is on SWaT, where the configuration of EVOLVE without per-window normalisation is chosen on the second half in all four cells but never on the first one; without SWaT, the gains of EVOLVE are 11.4 and 6.5 points against 3.8 and 1.4. Selection on the test labels therefore inflates the results of a method whose configurations differ widely far beyond what carries over to new data. With the choice made on the first half, \afs is ahead of EVOLVE on the second half in VUS-ROC (62.6 against 51.7; eight of eleven datasets, $p=0.042$) and VUS-PR (25.6 against 20.8; eight of eleven, $p=0.067$). With the choice made on the second half itself, EVOLVE is slightly ahead (64.5 against 64.1 and 31.2 against 27.1, with \afs better on five and three of the eleven datasets, $p=0.90$ and $p=0.21$). This bears on the published EVOLVE results, which come from a selection on the test set, and it is the reason why our main comparisons use a single configuration.

\section{Success and failure cases}\label{S:sec:cases}

\begin{figure*}[t]
\centering
\includegraphics[width=\textwidth]{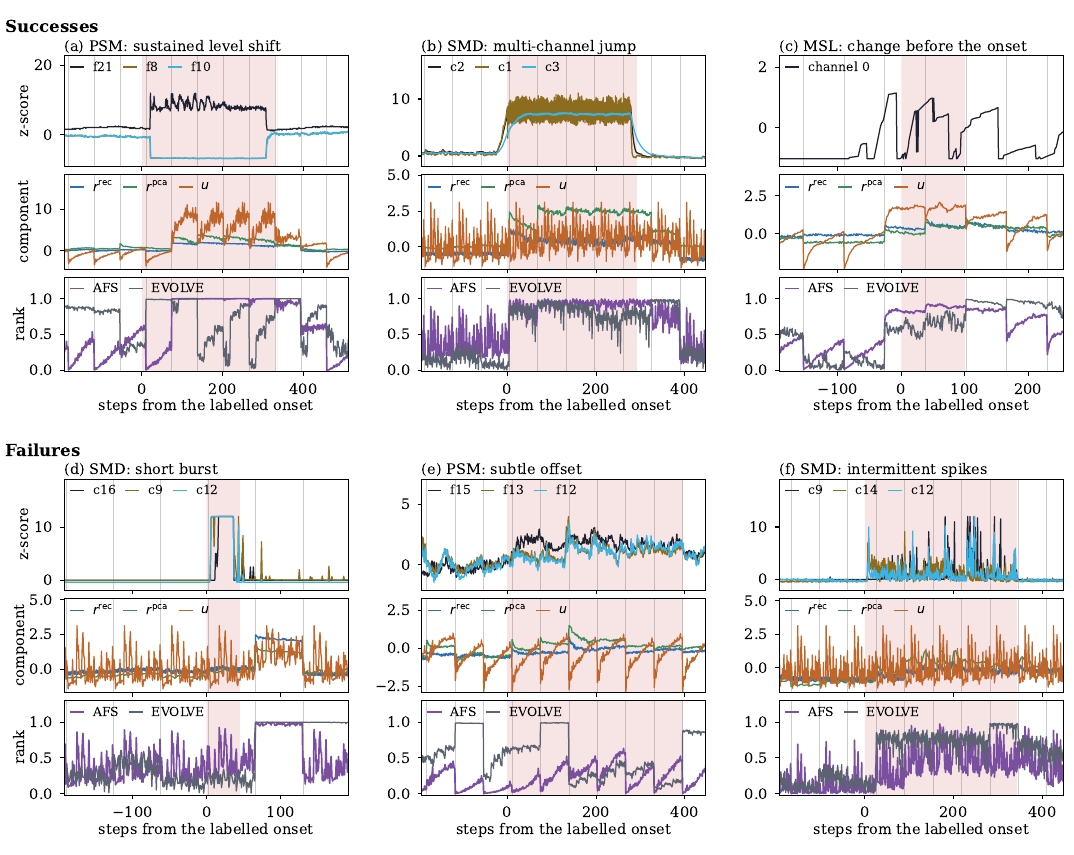}
\caption{Success and failure cases at the level of channels ($F=64$, seed 2021). For each event, top: up to three channels whose deviation grows most during the event, as z-scores with respect to the training split (clipped at $\pm12$; in (a), channels f8 and f10 overlap); middle: the components $r^{\mathrm{rec}}$, $r^{\mathrm{pca}}$ and $u$ of the risk of \afs, in standardised units; bottom: percentile rank of the risk of \afs and of the risk score of EVOLVE (the disagreement among its trajectories) among all scored test steps of the run (1 is the highest). Channel names are those of the datasets. Shading: labelled anomaly. Vertical lines: forecasting origins, every $F$ steps; each origin predicts the $F$ steps up to the next one.}\label{S:fig:cases}
\end{figure*}

To see where the predictions of \afs succeed and fail, we examined the labelled anomalous events of the six benchmarks in the run with $F=64$ and seed 2021. For each event we computed the mean percentile rank of the predicted risk over its steps, among all scored test steps, and chose, among the events of at least 40 steps, three in which \afs ranks the anomalous steps high and three in which it does not (\cref{S:fig:cases}). They illustrate mechanisms and are not a representative sample; \cref{S:sec:ablation,S:sec:onsets} give the aggregate analysis. \Cref{S:tab:cases} gives the mean ranks.

We start with the three events that \afs ranks high. In (a), three channels of PSM shift abruptly and stay at their new level for 331 steps. EVOLVE flags the first horizon after the onset, whose history contains the transition, and then falls back as the history fills with the new level. \afs reacts one origin later, when the shifted level enters its history: the state streams and, above all, the uncertainty component, which rises sharply because the forecaster has never seen such levels, keep the risk at the top of the ranking until the end of the event and one horizon beyond (mean rank 0.82 against 0.69; 0.83 for the uncertainty alone and 0.79 for the persistence term alone, \cref{S:tab:cases}). In (b), three channels of SMD jump together by about seven standard deviations for 293 steps; the cross-channel stream carries most of the risk, and both methods rank the event high (0.90 and 0.80). In (c), the univariate MSL signal starts to rise about 30 steps before the labelled onset; at the first origin after this change, 26 steps before the onset, the uncertainty component rises and \afs assigns a high risk to the whole horizon that contains the onset (0.86 against 0.64 over the event). Anticipation of this kind requires a change that is already visible in the history before the labelled onset.

The three failures are of a different kind. In (d), a burst of 46 steps saturates three channels of SMD. It starts two steps before an origin, too late to change the state observed there, and ends before the next one, so both methods assign the highest risk to the horizon that follows it, when the system is normal again: the event is missed (0.42 and 0.22) and the next normal steps are ranked high (0.82 and 0.74). Short events of this kind dominate SWAN, whose labels form thousands of segments with a median length of one step. In (e), three correlated channels of PSM move up by one to two training standard deviations for 397 steps. Neither state stream reacts, the persistence term has nothing to persist, and the risk follows the uncertainty component, which grows along each horizon and draws a sawtooth unrelated to the event (0.26 against 0.44 for EVOLVE; the uncertainty alone reaches 0.45, through its ramp rather than through the event). In (f), an intermittent anomaly of SMD alternates spikes in three channels with quiet stretches for 344 steps. The state streams respond only partly, and the step-to-step variation of the risk is dominated by the noisy uncertainty component, whereas the trajectories of EVOLVE disagree throughout the event (0.42 against 0.74).

\section{Ablation, instances and sensitivity}\label{S:sec:ablation}

This section presents the ablation of the components of \afs (\cref{S:sec:abl}), other instances of the formulation (\cref{S:sec:instances}) and the sensitivity to its hyperparameters and to the form of its risk head (\cref{S:sec:sensitivity}).

\subsection{Ablation}\label{S:sec:abl}

\Cref{S:tab:ablation} isolates the components of \afs on the fifteen datasets. All variants are computed from the same trained models. \emph{Without future uncertainty} is $r^{\mathrm{rec}}_\tau+r^{\mathrm{pca}}_\tau$, and \emph{future uncertainty only} is $u_\tau$. \emph{Persistence only} keeps the persistence terms of Eq.~(8) of the article, $\sum_j\big(\mathrm{softplus}(\alpha_{j\tau})\hat s^{j}_o+\beta_{j\tau}\big)$, without the correction and the uncertainty. The \emph{stream only} variants are $r^{\mathrm{rec}}_\tau$ or $r^{\mathrm{pca}}_\tau$, with their corrections. Finally, the \emph{held state} variants use no risk head at all: they hold $\hat s^{\mathrm{rec}}_o+\hat s^{\mathrm{pca}}_o$, or one of its terms, constant over the horizon, which gives a parameter-free detect-and-hold baseline built on the same detectors.

The first thing the table shows is that forecasting the score is what generalises, also without the uncertainty. Over the fifteen datasets, the forecast of the two state scores (without future uncertainty) reaches 59.7 VUS-ROC, against 54.1 for the held state of the same detectors and 54.8 for the persistence term, and the uncertainty raises it to the 62.8 of the full model. On the six benchmarks the held state is not far behind the forecast (58.0 against 61.0), but on the nine additional datasets it drops to 51.5, while the forecast obtains 58.9 and the full model 63.1. The advantage of the full model over the held state does not depend on the tolerance of the range-based metric: under the point-wise AUC-ROC, which gives no credit for risk raised near an event, the full model obtains 66.2 and the held state 60.5.

The uncertainty of the continuation is the component that transfers best. Alone it obtains 62.4 VUS-ROC and 18.6 VUS-PR, and on the additional datasets it is the best single component (65.2). Removing it costs 3.1 VUS-ROC points on average and 4.2 on the additional datasets. Added to the held state or to the persistence term, the controls in the lower part of the table, it brings them to 60.8 and 61.8 VUS-ROC, close to the full model; \cref{S:sec:instances} develops this observation.

Since the predicted variance of a forecast grows with the lead time, $u_\tau$ increases along each horizon, and one may ask whether the uncertainty helps only through this ramp. The last rows of \cref{S:tab:ablation} answer the question. A score equal to the lead time $\tau$, which knows nothing about the series, obtains 48.7 VUS-ROC. Removing the ramp from $u_\tau$, by standardising it with the mean and standard deviation of the validation values at each step $\tau$ instead of a single scale, changes little: the uncertainty alone goes from 62.4 to 61.6 and the full model from 62.8 to 62.0. What makes the uncertainty informative is how far the continuation departs from what the forecaster finds predictable, not its growth along the horizon. The two state streams, in turn, complement each other: the cross-channel stream is the better one on the benchmarks (61.3 against 58.4) and the reconstruction stream on the additional datasets (62.6 against 56.3), and their held states follow the same pattern. The full model is the only variant that is close to the best on both groups.

VUS-PR tells a different story, and we report it as it is: six of the eight variants in the upper part of the table are above the full model on average (20.1 for the held reconstruction state, 18.8 for the persistence term and 18.6 for the uncertainty, against 17.0), although none of them is the best on both groups of datasets. The sum gives up a little precision at the top of the ranking in exchange for a ranking that holds across datasets and horizons.

\begin{table}[t]
\centering\footnotesize\setlength{\tabcolsep}{3pt}
\caption{Ablation of the components of \afs on the fifteen datasets (average of four horizons and three seeds). Bench.: the six benchmarks; Add.: the nine additional datasets. Variants defined in \cref{S:sec:abl}; the held-state variants use no risk head. In the ramp controls, the uncertainty is standardised separately for each horizon step on the validation split, which removes its ramp. Best value in bold.}\label{S:tab:ablation}
\fitbox{%
\begin{tabular}{lcccccc}
\toprule
 & \multicolumn{3}{c}{VUS-ROC} & \multicolumn{3}{c}{VUS-PR} \\
\cmidrule(lr){2-4}\cmidrule(lr){5-7}
Variant & Bench. & Add. & All & Bench. & Add. & All \\
\midrule
AFS (full) & 62.4 & 63.1 & \textbf{62.8} & 21.2 & 14.2 & 17.0 \\
w/o future uncertainty & 61.0 & 58.9 & 59.7 & 21.7 & 12.7 & 16.3 \\
future uncertainty only & 58.3 & \textbf{65.2} & 62.4 & 19.5 & 17.9 & 18.6 \\
persistence only & 58.6 & 52.2 & 54.8 & 23.0 & 16.0 & 18.8 \\
reconstruction stream only & 58.4 & 62.6 & 60.9 & 19.7 & 17.2 & 18.2 \\
cross-channel stream only & 61.3 & 56.3 & 58.3 & 21.9 & 11.5 & 15.6 \\
held state, no risk head & 58.0 & 51.5 & 54.1 & 22.8 & 15.9 & 18.6 \\
held reconstruction state & 54.4 & 57.7 & 56.3 & 19.5 & \textbf{20.5} & \textbf{20.1} \\
held cross-channel state & 57.3 & 48.7 & 52.1 & \textbf{24.1} & 12.9 & 17.4 \\
\midrule
\multicolumn{7}{l}{\emph{Controls with the future uncertainty added}} \\
held state $+$ future uncertainty & 62.2 & 59.8 & 60.8 & 22.1 & 14.8 & 17.7 \\
persistence $+$ future uncertainty & \textbf{62.6} & 61.3 & 61.8 & 21.7 & 14.7 & 17.5 \\
\midrule
\multicolumn{7}{l}{\emph{Controls for the horizon ramp}} \\
AFS, uncertainty without ramp & 61.2 & 62.5 & 62.0 & 21.0 & 12.9 & 16.2 \\
uncertainty without ramp only & 58.0 & 63.9 & 61.6 & 19.7 & 16.8 & 18.0 \\
lead time $\tau$ only & 49.8 & 47.9 & 48.7 & 14.8 & 8.3 & 10.9 \\
\bottomrule
\end{tabular}
}
\end{table}

\Cref{S:tab:cases} looks at the same variants on the six events of \cref{S:sec:cases}. The uncertainty is the best component in four of them, including the two successes in which the forecaster meets levels it has never seen, (a) and (c), and it is noisy where the state is already informative, as in (b) and (f). Cases (d) and (e) show limits of the formulation rather than of the components: a burst that ends before the next origin cannot be tracked from the history, and a detector trained on normal data alone cannot recognise an offset that stays within the normal range.

\begin{table}[t]
\centering\footnotesize\setlength{\tabcolsep}{3pt}
\caption{Mean percentile rank (1 is the highest) of the predicted risk over the anomalous steps of the six events of \cref{S:fig:cases} and over the normal steps among the $F$ that follow each event ($F=64$, seed 2021). Variants as in \cref{S:tab:ablation}: w/o unc., without future uncertainty; Pers., persistence only; Unc., future uncertainty only. Best value over the anomalous steps in bold.}\label{S:tab:cases}
\fitbox{%
\begin{tabular}{llrccccccc}
\toprule
 & & & \multicolumn{5}{c}{Anomalous steps of the event} & \multicolumn{2}{c}{Normal steps in the next $F$} \\
\cmidrule(lr){4-8}\cmidrule(lr){9-10}
Case & Dataset & Length & \afs & w/o unc. & Pers. & Unc. & EVOLVE & \afs & EVOLVE \\
\midrule
(a) & PSM & 331 & 0.82 & 0.80 & 0.79 & \textbf{0.83} & 0.69 & 0.93 & 0.99 \\
(b) & SMD & 293 & 0.90 & \textbf{0.94} & \textbf{0.94} & 0.68 & 0.80 & 0.85 & 0.86 \\
(c) & MSL & 101 & 0.86 & 0.77 & 0.84 & \textbf{0.95} & 0.64 & 0.84 & 0.94 \\
\midrule
(d) & SMD & 46 & 0.42 & 0.42 & 0.43 & \textbf{0.45} & 0.22 & 0.82 & 0.74 \\
(e) & PSM & 397 & 0.26 & 0.16 & 0.19 & \textbf{0.45} & 0.44 & 0.20 & 0.83 \\
(f) & SMD & 344 & 0.42 & 0.42 & 0.60 & 0.46 & \textbf{0.74} & 0.47 & 0.67 \\
\bottomrule
\end{tabular}
}
\end{table}

\subsection{Other instances of the formulation}\label{S:sec:instances}

The ablation shows that the future uncertainty is the component that transfers best, and the formulation of Eq.~(11) of the article allows any detector trained on normal data to supply the state term. \Cref{S:tab:instances} therefore instantiates \afs with the persistence forecast, that is, with the current score of a detector held over the horizon plus the future uncertainty $u_\tau$, for our two detectors, for the four TSAD models of TSLib of \cref{S:sec:rerun} and for VACE \cite{s:cencillo2026vace}. The held score of each TSLib model is taken on a logarithmic scale, like the errors of our detectors in Eq.~(3) of the article, and standardised at each origin with the mean and standard deviation of the scores of the earlier origins of the run (an expanding window; the first two origins receive zero and the result is clipped to $[-10,10]$), without labels and without any later observation. No component is retrained.

VACE is run from its official code with its published configuration: patches of 96 steps with unit stride, the channel-aware encoder with instance normalisation and a channel expansion of 8, 20 iterations of the velocity-consistency loss with batches of 512 and a learning rate of $10^{-4}$, the Mahalanobis score with a full covariance, and a velocity bank of at most 500 centres with an offset of 48 steps, three neighbours and a weight of 1. Three changes make its score causal and independent of the test set. First, the encoder, the Gaussian and the velocity bank are fitted on the training part of the training split, and the two component scores are scaled with their minimum and maximum on the validation part, instead of those of the test series. Second, each step receives the score of the patch that ends at it, instead of the average over all the patches that cover it, and the velocity is taken backwards, between the patch that ends at the step and the one that ends 48 steps earlier. Third, the score of the history at each origin is the exponentially weighted mean (half-life of 16 steps) of the scores of its steps, as for the TSLib models, and it is standardised with the earlier origins in the same way but without the logarithm, since it is a scaled distance and not a reconstruction error. The detector does not depend on the horizon, so it is trained once for each dataset and seed. We must point out that, since each step is scored with the patch of 96 steps that ends at it and with the one that ends 48 steps earlier, the held score at an origin depends on the last 239 observations instead of 96, which at the first origins include the end of the training part.

Every instance is a strong anomaly predictor. With respect to the held score alone, the standardised held score plus $u_\tau$ raises the VUS-ROC of the four TSLib models by 6.6 to 9.0 points, on eleven to fourteen of the fifteen datasets (exact Wilcoxon $p\le0.011$), and adding $u_\tau$ raises that of the held state of our detectors by 6.7 points, on fourteen datasets ($p<10^{-3}$). The point-wise AUC-ROC rises by 4.6 to 7.6 points, and the VUS-PR of the TSLib models by 1.4 to 2.3 points. For VACE, the gains are 8.0 VUS-ROC points, on thirteen datasets ($p<10^{-3}$), 4.2 VUS-PR points and 4.6 points of point-wise AUC-ROC. The six instances obtain 60.8 to 63.7 VUS-ROC, close to the default \afs (62.8), with no significant difference from any of them, and each is better than every one of the seven anomaly prediction methods of \cref{S:sec:rerun} on at least ten of the fifteen datasets. The uncertainty alone, without a state term, obtains 62.4 VUS-ROC on average, but it is the weakest option on the six benchmarks (58.3 against 62.2 to 62.6 for our detectors with it, \cref{S:tab:ablation}) and in the accelerator, where the anomaly is in the current state, the held state of our detectors without any risk head is the best variant (\cref{S:sec:accelerator}); the state term is what makes a sustained anomaly visible. With TimesNet as the state detector, the instance reaches the highest VUS-ROC of the study (63.7) and 19.1 VUS-PR, and it shares the highest point-wise AUC-ROC with the VACE instance (67.8). What carries over to new data is the formulation itself, the state of a detector trained on normal data combined with the score that a forecasting detector is expected to assign, and not one particular detector. With respect to the held state of our detectors plus the uncertainty (60.8 VUS-ROC, \cref{S:tab:ablation}), the persistence terms of the risk head add a learned decay along the horizon (61.8), and its bounded correction, Eq.~(8) of the article, raises the result to the 62.8 of the default instance.

\begin{table}[t]
\centering\footnotesize\setlength{\tabcolsep}{3pt}
\caption{Instances of \afs with the persistence forecast: the score of a detector held over the horizon, alone (detect-and-hold) and with the future uncertainty $u_\tau$ added to the standardised held score (fifteen datasets, each averaged over four horizons and three seeds). The default \afs, with the risk head, and the best of the seven anomaly prediction methods of \cref{S:tab:baselines,S:tab:pointwise} in each metric are given for reference ($^*$our implementation). Best value in bold.}\label{S:tab:instances}
\fitbox{\begin{tabular}{lcccccc}
\toprule
 & \multicolumn{2}{c}{VUS-ROC} & \multicolumn{2}{c}{VUS-PR} & \multicolumn{2}{c}{Point-wise AUC-ROC} \\
\cmidrule(lr){2-3}\cmidrule(lr){4-5}\cmidrule(lr){6-7}
State detector & Held & $+\,u_\tau$ & Held & $+\,u_\tau$ & Held & $+\,u_\tau$ \\
\midrule
\afs detectors (rec.\ $+$ cross-channel) & 54.1 & 60.8 & 18.6 & 17.7 & 60.5 & 65.1 \\
TimesNet & 54.7 & \textbf{63.7} & 16.8 & \textbf{19.1} & 60.2 & \textbf{67.8} \\
PatchTST & 55.0 & 62.2 & 17.1 & 18.5 & 59.5 & 65.9 \\
DLinear & 55.5 & 62.2 & 16.7 & 18.7 & 60.6 & 66.1 \\
iTransformer & 54.7 & 61.8 & 16.5 & 18.5 & 59.5 & 65.6 \\
VACE & 54.9 & 62.9 & 14.8 & 19.0 & 63.2 & \textbf{67.8} \\
None (future uncertainty only) & -- & 62.4 & -- & 18.6 & -- & 66.0 \\
\midrule
\afs (default, risk head) & \multicolumn{2}{c}{62.8} & \multicolumn{2}{c}{17.0} & \multicolumn{2}{c}{66.2} \\
Best anomaly prediction method & \multicolumn{2}{c}{54.4 (RED-F$^*$)} & \multicolumn{2}{c}{18.1 (FCM)} & \multicolumn{2}{c}{59.6 (FCM)} \\
\bottomrule
\end{tabular}}
\end{table}

\subsection{Sensitivity to hyperparameters}\label{S:sec:sensitivity}

The architecture and the hyperparameters of \afs were fixed on three of the benchmarks (Section~4.1 of the article), so a natural concern is that the model is tuned to them. We therefore retrained it on the fifteen datasets, with four horizons and three seeds, varying one choice at a time: the half-life of the persistence term (8 and 32 instead of 16), the variance kept by the cross-channel subspace (90 and 99\,\% instead of 95\,\%) and the masking rate of the reconstruction detector (0.2 and 0.6 instead of 0.4). We also changed the form of the risk head, removing either the bound of the correction or the persistence term together with the bound, so that the head regresses the future scores directly. All the head variants share the encoder, the forecasting head and the subspace of the default run, and only the masking rates require new encoders. \Cref{S:tab:sensitivity} reports the results, together with the number of datasets on which each variant beats the default and the probability of practical equivalence (one point) given by the Bayesian signed-rank test.

\begin{table}[t]
\centering\footnotesize\setlength{\tabcolsep}{2.5pt}
\caption{Sensitivity of \afs to its hyperparameters and to the form of its risk head (fifteen datasets, four horizons and three seeds; only the choice in each row differs from the default run in the first row, which uses a half-life of 16, 95\,\% of the variance in the subspace, a masking rate of 0.4 and the bounded correction; without the persistence term the head regresses the future scores directly, also without the bound). Wins: datasets on which the variant has a higher VUS-ROC than the default. $P$(equivalent): probability that the difference with the default lies within one point, from the Bayesian signed-rank test \cite{s:benavoli2017time}.}\label{S:tab:sensitivity}
\fitbox{%
\begin{tabular}{lccccccc}
\toprule
 & \multicolumn{3}{c}{VUS-ROC} & VUS-PR & & \multicolumn{2}{c}{$P$(equivalent)} \\
\cmidrule(lr){2-4}\cmidrule(lr){7-8}
Variant & Bench. & Add. & All & All & Wins & ROC & PR \\
\midrule
\afs (default) & 61.0 & 62.6 & 61.9 & 17.0 & -- & -- & -- \\
\midrule
Half-life 8 & 61.1 & 62.9 & 62.2 & 17.2 & 12 & 1.00 & 1.00 \\
Half-life 32 & 61.2 & 62.5 & 62.0 & 16.9 & 7 & 1.00 & 1.00 \\
Subspace variance 90\,\% & 60.2 & 63.8 & 62.4 & 17.4 & 10 & 0.95 & 0.97 \\
Subspace variance 99\,\% & 60.6 & 63.2 & 62.1 & 17.0 & 8 & 0.99 & 1.00 \\
Masking rate 0.2 & 61.2 & 63.0 & 62.3 & 17.6 & 7 & 0.95 & 0.99 \\
Masking rate 0.6 & 61.9 & 62.8 & 62.4 & 18.1 & 9 & 0.97 & 0.99 \\
Unbounded correction (no $\tanh$) & 61.4 & 62.9 & 62.3 & 17.2 & 7 & 0.99 & 0.99 \\
No persistence term & 61.3 & 64.7 & 63.3 & 20.0 & 9 & 0.91 & 0.96 \\
\bottomrule
\end{tabular}
}
\end{table}

None of the hyperparameters matters much. The six variants are within 0.5 VUS-ROC points of the default on average and, except for a masking rate of 0.6 (+1.1), within 0.6 VUS-PR points. Each of them beats it on some datasets and loses on others, and the probability that the difference is within one point is 0.95 or more in VUS-ROC and 0.97 or more in VUS-PR. The largest changes on a single dataset come from the masking rate on GECCO, where both rates raise the VUS-ROC by about seven points, which is the size of the variation that we observed between seeds on that dataset (\cref{S:sec:rerun}), and from retaining 90\,\% of the variance on PUMP, which raises it by 5.5 points. The default run itself differs slightly from the run reported in the rest of the paper, 61.9 against 62.8 VUS-ROC on average, with the largest difference again on GECCO; the shared parts are retrained with the same seed and the head with a different random state. The values chosen on MSL, PSM and SMD are therefore not a source of the results: any of the alternatives would have led to the same conclusions.

The form of the risk head matters little as well, and what it shows is worth stating plainly. Removing the bound of the correction changes nothing (62.3 against 61.9 VUS-ROC). Removing the persistence term together with the bound, and with them the guarantee of Eq.~(10) of the article, is not worse on average in either metric and is clearly better on two datasets, SWaT and PUMP (79.7 against 70.9 and 83.5 against 73.9 VUS-ROC); without them the average difference is 0.2 points. Over the fifteen datasets, the Bayesian test still finds practical equivalence the most probable outcome (0.91), with a probability of 0.09 that the direct regression is better. The learned persistence weights tell the same story: $\mathrm{softplus}(\alpha_{j\tau})$ stays close to its initial value of 0.69 in about nine runs out of ten (0.71 at the first step of the horizon and 0.66 at the last, on average), so that the persistence term acts as a slightly shrunk copy of the current state that decays slowly along the horizon. We keep the persistence term and the bound in \afs because they give the model a property that no amount of training can remove, namely that the learned part of the head cannot reverse, in the forecast score of each stream $r^{j}_\tau$, the order of two origins whose states differ by more than $2/\mathrm{softplus}(\alpha_{j\tau})$ (the guarantee concerns these two forecasts; the uncertainty, which is added to them, is not bounded by it), and because they cost nothing in accuracy on average. They should be read as a guarantee rather than as the source of the accuracy of \afs, which comes from forecasting the three scores (\cref{S:sec:abl}); a direct regression is a reasonable alternative when that guarantee is not needed.

\section{Onsets and persistence}\label{S:sec:onsets}

The decomposition of Eq.~(1) of the article suggests a finer question than the average metrics answer: how much of each method's score comes from tracking anomalies that are under way, and how much from anticipating new ones? \Cref{S:tab:decomp} separates the two for \afs, four of its variants and the eleven baselines of \cref{S:sec:rerun}. The anomalous steps of every run are split into \emph{onset} steps, which lie in the horizon that contains the onset of their event and are therefore predicted before the event can be observed (47\,\% of the anomalous steps), and \emph{persistence} steps, the remaining ones. Among the onset steps we further single out the \emph{new anomalies}, the onset steps of the events whose history window contains no anomalous step at all (28\,\% of the anomalous steps). Each group is compared with the normal steps by the point-wise AUC-ROC. For the new anomalies the comparison uses only the normal steps whose history window is also normal: a normal step that follows an anomaly inherits a high score from the state, and as a negative it would penalise any method that holds the state.

One precaution is needed. Onset steps tend to lie late in their horizon and the last steps of a continuing event early in theirs, so any score that grows with the lead time $\tau$ obtains a high onset AUC and a low persistence AUC without knowing anything about anomalies. The table removes this effect by comparing anomalous and normal steps at similar lead times, in eight bins of $\tau$.

New anomalies turn out to be out of reach for every method. For the twelve methods, their AUC lies between 49.1 and 55.1 over the fifteen datasets, and between 48.7 and 52.3 on the ten datasets that contain at least ten such events, where \afs obtains 49.6. Over the fifteen datasets \afs has the highest value of the twelve methods (55.1), but this average includes datasets with very few events, and the safe reading is that no method, dedicated or not, is distinguishable from chance on new anomalies. A bootstrap over the datasets supports this reading: the 95\,\% intervals of the mean contain 50 for all twelve methods (for \afs, [49.2, 61.9] over the fifteen datasets and [46.0, 52.6] over the ten with at least ten new anomalies), and those of the paired differences between \afs and each of the other methods contain zero. The predictable signal is in the persistence steps, and there the methods differ widely: \afs reaches 68.9 and the detect-and-hold models between 64.6 and 69.8, while the seven anomaly prediction methods stay between 40.4 and 65.1, three of them below chance.

The table also shows how the components of \afs divide the work. The held state and the persistence term are excellent on the persistence steps of the benchmarks (83.3) but barely above chance on those of the additional datasets (about 55), where the uncertainty is the best component (72.6). The full model is the balanced one, with 69.3 and 68.5 on the two groups.

\begin{table*}[t]
\centering\footnotesize
\caption{Point-wise AUC-ROC of three groups of anomalous steps against the normal steps at similar lead times (eight bins of $\tau$): new anomalies (events whose history window is normal), all onset steps and persistence steps. Averages over datasets of the runs that contain steps of each group (four horizons, three seeds). Bench.: six benchmarks; Add.: nine additional datasets; $\ge$10: the ten datasets with at least ten new anomalies. $^{*}$Our implementation. Creditcard has no persistence steps: it enters the share of steps of the last three columns with zero, but not their AUC or their number of datasets. Best value in bold.}\label{S:tab:decomp}
\fitbox{%
\begin{tabular}{lcccccccccc}
\toprule
 & \multicolumn{4}{c}{New anomalies} & \multicolumn{3}{c}{All onsets} & \multicolumn{3}{c}{Persistence} \\
\cmidrule(lr){2-5}\cmidrule(lr){6-8}\cmidrule(lr){9-11}
Method & Bench. & Add. & All & $\ge$10 & Bench. & Add. & All & Bench. & Add. & All \\
\midrule
\afs & 52.3 & 56.9 & \textbf{55.1} & 49.6 & 54.9 & 61.3 & 58.8 & 69.3 & 68.5 & 68.9 \\
w/o future uncertainty & \textbf{53.0} & 55.6 & 54.6 & 50.4 & 53.9 & 58.6 & 56.7 & 72.6 & 64.5 & 68.0 \\
persistence only & 47.8 & 53.1 & 51.0 & 48.3 & 54.4 & 54.6 & 54.5 & \textbf{83.3} & 54.7 & 66.9 \\
future uncertainty only & 51.3 & \textbf{57.2} & 54.8 & 48.9 & \textbf{55.3} & \textbf{61.9} & \textbf{59.2} & 61.2 & \textbf{72.6} & 67.7 \\
held state, no risk head & 47.8 & 53.2 & 51.0 & 48.2 & 54.3 & 54.8 & 54.6 & \textbf{83.3} & 55.0 & 67.1 \\
\multicolumn{11}{l}{\emph{Anomaly prediction}} \\
EVOLVE (ours) & 46.7 & 53.3 & 50.7 & 51.5 & 49.8 & 55.8 & 53.4 & 67.3 & 51.9 & 58.5 \\
A2P & 50.6 & 49.7 & 50.1 & 50.0 & 50.6 & 49.2 & 49.8 & 52.4 & 44.3 & 47.8 \\
FCM & 44.7 & 52.6 & 49.4 & 48.7 & 47.1 & 53.1 & 50.7 & 61.6 & 67.7 & 65.1 \\
IGCL$^*$ & 52.7 & 50.8 & 51.5 & 50.6 & 50.9 & 50.7 & 50.8 & 51.5 & 54.0 & 52.9 \\
TAP$^*$ & 50.2 & 48.4 & 49.1 & 50.5 & 49.7 & 48.1 & 48.8 & 48.5 & 34.4 & 40.4 \\
PAD$^*$ & 51.2 & 51.0 & 51.1 & 49.8 & 47.5 & 49.6 & 48.8 & 42.6 & 43.6 & 43.2 \\
RED-F$^*$ & 50.3 & 54.5 & 52.8 & \textbf{52.3} & 52.0 & 57.1 & 55.1 & 66.8 & 53.8 & 59.4 \\
\multicolumn{11}{l}{\emph{Detect-and-hold (TSLib)}} \\
TimesNet & 48.0 & 55.2 & 52.3 & 49.6 & 53.9 & 58.5 & 56.6 & 81.0 & 61.4 & \textbf{69.8} \\
PatchTST & 50.4 & 55.4 & 53.4 & 52.0 & 55.1 & 58.7 & 57.2 & 77.9 & 58.0 & 66.5 \\
DLinear & 50.6 & 56.0 & 53.9 & 51.7 & 54.7 & 60.2 & 58.0 & 73.6 & 58.3 & 64.9 \\
iTransformer & 50.7 & 55.2 & 53.4 & 52.1 & 55.1 & 59.8 & 57.9 & 73.0 & 58.3 & 64.6 \\
\midrule
Share of steps (\%) & 30 & 27 & 28 & 22 & 42 & 51 & 47 & 58 & 49 & 53 \\
Datasets & 6 & 9 & 15 & 10 & 6 & 9 & 15 & 6 & 8 & 14 \\
\bottomrule
\end{tabular}
}
\end{table*}

\section{Alternative designs}\label{S:sec:variants}

The ablation above removes parts of \afs. We also asked the opposite question, whether the model improves when something is added or replaced, and ran eleven alternatives on the fifteen datasets with four horizons and three seeds each. \Cref{S:tab:variants} compares them with \afs with the datasets as blocks: the Friedman test over the twelve variants, the Nemenyi critical difference for their average ranks and the Wilcoxon signed-rank test of \afs against each alternative, corrected by Holm's procedure.

A first group changes only the way the three components are combined, and is computed from the same trained models. \afs adds the two forecast streams, in the units of their targets, to the uncertainty standardised on the validation split. The alternatives standardise the three components on the validation split before adding them; replace each component by its conformal $p$-value with respect to the normal validation scores \cite{s:bates2023testing} and add the corresponding normal scores; do the same with ranks computed over the whole test set, which is not causal; or use a causal empirical distribution that grows with the test data already seen, as the composite indicators of systemic stress do \cite{s:hollo2012ciss}.

A second group extends the model. In the \emph{cross-channel forecaster}, a head with two layers of attention across channels predicts the mean and the variance of the continuation of all channels jointly, and its variance replaces that of the per-channel head; in a further variant its standardised residual also replaces the linear cross-channel detector (the first $T$ steps of each series, which have no forecast, take the residual of the next step, so the first origin of each run sees one step of its horizon). The \emph{channel-attention risk head} gives the risk head the score history and the latent of every channel, with attention across channels, instead of summaries aggregated over channels. The \emph{pretrained forecaster} takes the uncertainty from a frozen forecasting foundation model, Chronos-Bolt \cite{s:ansari2024chronos}, as the logarithm of the squared width of its 10--90\,\% predictive interval for the same 96-step context. The \emph{exceedance probability} variant follows the practice of probabilistic forecasting \cite{s:cerqueira2022exceedance}: a second head estimates the variance of each forecast score, and the risk is the logarithm of the probability that the score of either detector exceeds the 99th percentile of its normal validation values.

The third group is self-supervised in the stricter sense of creating labels. Copies of the training series receive synthetic anomalies (shifts, added noise or frozen values on a random subset of channels, with durations drawn log-uniformly between 4 and 384 steps, until their durations add up to 15\,\% of the series, overlaps included). In the first variant the risk head is trained on the real and the perturbed series alike and a learned gate chooses, for every step of the horizon, between holding the current state and the forecast. In the second, an additional head predicts the injection mask itself and its output is added as a fourth component.

\begin{table*}[t]
\centering\footnotesize
\caption{Alternative designs compared with \afs on the fifteen datasets (each averaged over four horizons and three seeds). Mean: average over the datasets. Rank: average Friedman rank among the twelve variants (lower is better). $p_{\mathrm{Holm}}$: Wilcoxon signed-rank test against \afs with the Holm correction over the eleven comparisons. Best mean and rank in bold.}\label{S:tab:variants}
\fitbox{%
\begin{tabular}{lcccccc}
\toprule
 & \multicolumn{3}{c}{VUS-ROC} & \multicolumn{3}{c}{VUS-PR} \\
\cmidrule(lr){2-4}\cmidrule(lr){5-7}
Variant & Mean & Rank & $p_{\mathrm{Holm}}$ & Mean & Rank & $p_{\mathrm{Holm}}$ \\
\midrule
\afs & \textbf{62.8} & \textbf{4.20} & -- & 17.0 & \textbf{4.80} & -- \\
\multicolumn{7}{l}{\emph{Fusion rules (same trained models)}} \\
Sum standardised on validation & 62.1 & 6.13 & 0.27 & 16.7 & 6.53 & 1.00 \\
Conformal $p$-values (validation) & 60.8 & 6.80 & 1.00 & \textbf{21.1} & 5.67 & 1.00 \\
Rank sum over the test set & 62.8 & 5.20 & 1.00 & 18.8 & 5.93 & 1.00 \\
Causal empirical CDF & 62.1 & 6.60 & 0.95 & 18.3 & 5.87 & 1.00 \\
\multicolumn{7}{l}{\emph{Model extensions}} \\
Cross-channel forecaster & 60.7 & 7.07 & 1.00 & 16.6 & 6.93 & 1.00 \\
Cross-channel forecaster as detector & 60.9 & 6.33 & 1.00 & 18.0 & 6.07 & 1.00 \\
Channel-attention risk head & 62.8 & 4.53 & 1.00 & 17.3 & 5.20 & 1.00 \\
Pretrained forecaster & 57.5 & 8.20 & 0.27 & 16.9 & 7.60 & 1.00 \\
Exceedance probability & 58.5 & 9.33 & 0.009 & 15.0 & 9.33 & 0.26 \\
\multicolumn{7}{l}{\emph{Self-supervised training with injected anomalies}} \\
Injected anomalies and gate & 62.1 & 6.07 & 1.00 & 16.8 & 5.53 & 1.00 \\
Injection-mask head & 59.8 & 7.53 & 0.15 & 15.8 & 8.53 & 0.17 \\
\midrule
Friedman $p$ & \multicolumn{3}{c}{0.004} & \multicolumn{3}{c}{0.013} \\
Nemenyi critical difference & \multicolumn{3}{c}{4.30} & \multicolumn{3}{c}{4.30} \\
\bottomrule
\end{tabular}
}
\end{table*}

None of the eleven alternatives is better than \afs. The Friedman test rejects the hypothesis that the twelve variants perform equally in both metrics ($p=0.004$ and 0.013), and \afs has the best average rank in both. The largest departures are losses. The exceedance probability is significantly worse in VUS-ROC ($p_{\mathrm{Holm}}=0.009$) and beyond the Nemenyi critical difference in VUS-ROC and VUS-PR, and the pretrained forecaster loses on eleven datasets in VUS-ROC. The remaining nine cannot be separated from \afs after the correction, which with fifteen datasets does not prove that they are equivalent; what the data do show is that none of them is ahead of \afs in average rank in either metric, so there is no reason to prefer a more complex design. The Bayesian signed-rank test with a one-point region of practical equivalence \cite{s:benavoli2017time} turns this into probabilities. In VUS-ROC, no alternative has a probability above 0.08 of being better than \afs; the pretrained forecaster, the exceedance probability and the injection-mask head are worse with probability 0.97 or more; and the standardised sum, the rank sum over the test set and the channel-attention head are practically equivalent to \afs, with probabilities between 0.90 and 1.00. In VUS-PR the probability that an alternative is better stays below 0.14 for all eleven, and practical equivalence is the most probable outcome for ten of them; for the injection-mask head, a loss is about as probable as equivalence (0.50 against 0.48). Some obtain a higher mean VUS-PR, but the gain comes from one or two datasets. On SWaT, where one component has very heavy tails, the rank-based rules more than double the VUS-PR of the sum (from 28.2 to about 58), and the conformal variant gains another 29 points on DLR, where its score saturates into a few tied values and its VUS-ROC falls by 28, so that gain should not be read as better ranking. On the remaining datasets these rules are at the level of \afs or below it.

What the alternatives have in common is that each helps on some datasets and hurts on others. The cross-channel forecaster is a clear example. In a preliminary comparison it reached a better validation likelihood than the per-channel head on four of five datasets, yet its uncertainty is a worse indicator of anomalies on average, and using its residual as detector raises VUS-ROC by 5.9 points on PUMP and lowers it by 17.0 on Genesis. The pretrained forecaster behaves in the same way: its zero-shot uncertainty adds 9.3 VUS-ROC points on GECCO and takes away between 12 and 20 on CalIt2, CICIDS, Genesis and PUMP. Letting the risk head attend to individual channels changes almost nothing, which suggests that the aggregated summaries already contain what the head can use. As for the fusion rules, standardising the forecast streams removes the shrinkage that their regression training gives them, by which a stream that is hard to predict contributes less, and \afs is better than that variant on thirteen of the fifteen datasets in VUS-ROC.

The self-supervised variants deserve a closer look, because injecting anomalies is a common way of training detectors and predictors \cite{s:jhin2023precursor}. They do not improve on \afs either, and a diagnostic run explains why. We trained the injection-mask head on PUMP with one kind of perturbation at a time (one seed). With shifts alone its point-wise AUC-ROC on the real anomalies is 12.5 at $F=32$, far below chance; with noise alone it is 86.7. The same noise-only head, however, obtains 33.3 on DLR. The perturbation that resembles the real anomalies of one dataset is thus the opposite of those of another, and without labels there is no way of choosing it. This agrees with what has been reported for self-supervised anomaly detection, where the benefit of an augmentation depends on its alignment with the true anomalies and a misaligned one can be worse than none \cite{s:yoo2023dataaug}, and for label-free model selection, where no surrogate criterion, synthetic anomalies included, is reliable across datasets \cite{s:goswami2023unsupervised}. \afs avoids the problem by construction: its targets are the scores of detectors trained on normal data, and it assumes nothing about the shape of the anomalies.

The risk head is the most elaborate part of \afs, so we also asked whether a simpler forecaster of the two scores would do as well. Three alternatives replace it and keep everything else, namely the encoder, the forecasting head that gives the uncertainty, the cross-channel detector and the normalisations. The first is a linear model for each stream, which maps the last 96 values of that score to its next $F$ values. The second is DLinear \cite{s:zeng2023dlinear}, which splits the same history into a moving-average trend of 25 steps and a remainder and gives each part its own linear layer. The third forecasts and then detects: the mean forecast of the heteroscedastic head is appended to the history and scored by the same two detectors, without training anything else. Each run trains the shared parts once and fits the four forecasters on top of them, and each forecaster is evaluated with and without the uncertainty, so the eight variants are paired within every run. In these runs the risk head reproduces \afs up to the variation between runs (61.9 VUS-ROC against 62.8 in \cref{S:tab:baselines} on the same datasets, with the largest difference on GECCO, as in \cref{S:sec:sensitivity}). \Cref{S:tab:alt} gives the results on fifteen datasets.

\begin{table*}[t]
\centering\footnotesize
\caption{Other forecasters of the detector scores, with the same encoder, forecasting head, cross-channel detector and normalisations as \afs, trained together in each run (fifteen datasets, each averaged over four horizons and three seeds). Bench.: the six benchmarks; Add.: the additional datasets; All: their mean. Wins: datasets on which the variant is better than \afs. Bayes: probabilities that the variant is worse than \afs, practically equivalent (within one point) and better, by the Bayesian signed-rank test. Every stage is retrained in these runs, the risk head with a different random state, so the values differ slightly from those of \cref{S:tab:baselines}. EVOLVE: our run, on the same datasets.}\label{S:tab:alt}
\fitbox{\begin{tabular}{lcccccccccc}
\toprule
 & \multicolumn{3}{c}{VUS-ROC} & \multicolumn{3}{c}{VUS-PR} & \multicolumn{2}{c}{VUS-ROC vs \afs} & \multicolumn{2}{c}{VUS-PR vs \afs} \\
\cmidrule(lr){2-4}\cmidrule(lr){5-7}\cmidrule(lr){8-9}\cmidrule(lr){10-11}
Forecaster & Bench. & Add. & All & Bench. & Add. & All & Wins & Bayes & Wins & Bayes \\
\midrule
\multicolumn{11}{l}{\emph{With the future uncertainty}} \\
Risk head (\afs) & 61.0 & 62.6 & 61.9 & 21.0 & 14.4 & 17.0 & -- & -- & -- & -- \\
Linear & 61.8 & 61.6 & 61.7 & 21.9 & 14.4 & 17.4 & 9 & 0.12 / 0.84 / 0.05 & 10 & 0.00 / 0.98 / 0.02 \\
DLinear & 61.7 & 61.7 & 61.7 & 21.8 & 14.4 & 17.4 & 9 & 0.08 / 0.89 / 0.03 & 10 & 0.00 / 0.98 / 0.01 \\
Forecast, then detect & 59.6 & 60.9 & 60.4 & 20.7 & 13.1 & 16.1 & 9 & 0.59 / 0.07 / 0.34 & 7 & 0.10 / 0.88 / 0.02 \\
\multicolumn{11}{l}{\emph{Without the future uncertainty}} \\
Risk head (\afs) & 58.7 & 58.5 & 58.6 & 21.2 & 13.2 & 16.4 & 2 & 0.97 / 0.03 / 0.00 & 4 & 0.07 / 0.93 / 0.00 \\
Linear & 59.7 & 56.6 & 57.8 & 22.9 & 13.0 & 16.9 & 4 & 0.97 / 0.02 / 0.01 & 6 & 0.02 / 0.94 / 0.04 \\
DLinear & 59.6 & 56.7 & 57.9 & 22.9 & 13.0 & 17.0 & 4 & 0.97 / 0.02 / 0.01 & 7 & 0.02 / 0.94 / 0.04 \\
Forecast, then detect & 58.7 & 57.5 & 58.0 & 20.5 & 10.7 & 14.6 & 5 & 0.96 / 0.00 / 0.04 & 5 & 0.60 / 0.40 / 0.00 \\
\midrule
EVOLVE & 53.1 & 51.6 & 52.2 & 17.7 & 10.8 & 13.6 & -- & -- & -- & -- \\
\bottomrule
\end{tabular}}
\end{table*}

The form of the forecaster matters little. With the uncertainty, the linear model and DLinear are within 0.2 VUS-ROC and 0.4 VUS-PR points of the risk head on average and win on nine of the fifteen datasets in VUS-ROC, and practical equivalence is their most probable outcome in both metrics (probability between 0.84 and 0.98). The two give almost the same scores; they are slightly better than the risk head on the benchmarks (61.8 and 61.7 against 61.0 VUS-ROC) and slightly worse on the additional datasets (61.6 and 61.7 against 62.6). Forecasting and then detecting also wins on nine datasets in VUS-ROC, but its differences are larger in both directions (on SWaT it obtains 53.1 against 70.9, which accounts for most of its average loss of 1.6 points), and the test does not decide (0.59 worse, 0.34 better); in VUS-PR, practical equivalence is again the most probable outcome (0.88).

What does matter is the uncertainty. Removing it lowers VUS-ROC by 2.4 to 3.9 points for every forecaster, on twelve or thirteen of the fifteen datasets, and each forecaster without it is worse than \afs with probability 0.96 or more. Without the uncertainty the four forecasters are again close to one another (57.8 to 58.6 VUS-ROC). All of them are above our run of EVOLVE, which obtains 52.2 VUS-ROC on the same datasets. With the uncertainty the gain is between 8.1 and 9.7 points, the variant wins on between ten and twelve datasets, and the probability that the variant is better is at least 0.99; without it the gain shrinks to between 5.6 and 6.4 points. The advantage over EVOLVE is therefore not tied to the risk head. It comes from forecasting the scores of detectors trained on normal data and adding the expected score of a forecasting detector, whichever forecaster is used. We keep the risk head because its persistence term and the bound of Eq.~(10) of the article guarantee that the forecast keeps the order of two origins whose states differ by more than a fixed margin, a property that the linear forecasters do not have, and because it costs nothing in accuracy.

Four simpler variants had been evaluated earlier, on the first twelve datasets (the six benchmarks and the first six additional datasets, CalIt2 to Creditcard) after the model had been fixed, and were not adopted either. We have completed their evaluation on DLR, SMAP and SWaT, so that the means given below for the additional datasets cover the nine of them. A fusion that maps each component to the upper-tail probability of its validation distribution and sums the negative logarithms of these probabilities (Fisher's method) improves the six benchmarks (VUS-ROC 63.0 and VUS-PR 21.7) but not the nine additional datasets (62.7 and 13.9, against 63.1 and 14.2 for \afs). A multi-scale persistence term, with exponentially weighted means of half-lives 4, 16 and 64 steps instead of a single one of 16, leaves the results almost unchanged (62.0 and 21.3 on the benchmarks, against 62.4 and 21.2 for \afs, and 63.1 and 14.9 on the nine additional datasets, where the gain of 0.8 VUS-PR points comes from DLR). A state-gated uncertainty, $u_\tau(o)\,\mathbb{1}[\hat s^{\mathrm{rec}}_o+\hat s^{\mathrm{pca}}_o\le2]$, which drops the uncertainty when the observed state is clearly anomalous, was fixed before its evaluation together with the criterion of improving the mean VUS-ROC and VUS-PR on both groups of datasets; it raises VUS-ROC on the benchmarks (62.7) but lowers VUS-PR (20.9) and both metrics on the nine additional datasets (VUS-ROC 59.3 and VUS-PR 11.8), and was therefore not adopted. Finally, a third state stream, the volatility of the history (the variance of each channel over the last 96 steps, averaged over channels; in its forecast form the head receives this variance at each of the 96 steps of the history, so that it looks back up to 191 steps), was developed on MSL, PSM and SMD in three forms, forecast by the risk head, added as a held state standardised on the validation split, or both, with the criterion fixed in advance of improving on \afs in the largest number of the nine dataset--metric cells of the development datasets (at that stage we also used the affiliation F1), ties broken by the mean affiliation F1. The selected form, the forecast stream plus the held state, improved all of them, as did the held state alone, on the three development datasets (on average $+0.6$ VUS-ROC and $+1.1$ VUS-PR points), but not on the other twelve: it lowered VUS-ROC on GECCO (51.6 against 58.3), Genesis (74.7 against 77.5), CalIt2 (52.2 against 63.5) and CICIDS (39.2 against 44.5) and raised it by more than one point only on NYC and Creditcard. The sign of the relation between volatility and anomalies depends on the dataset: at $F=128$, the AUC-ROC of the held volatility alone for origins whose horizon contains an anomaly is between 59 and 80 on MSL, PSM, SMD, SWAN, GECCO and ECG, but 30.5 on Genesis, 43.1 on PUMP and 46.6 on CICIDS, and without labels a fixed positive weight cannot adapt to it. The volatility variants are therefore not part of \afs; they are part of its grid in the configuration selection of \cref{S:sec:selection}.

\section{Computational cost}\label{S:sec:cost}

\Cref{S:tab:cost} reports the cost of one run of \afs and of the official EVOLVE code on each benchmark ($F=128$, seed 2021), measured one run at a time on the same GPU, an NVIDIA RTX 5090. For \afs the total is the wall-clock time of the whole process, from loading the data to saving the scores of the test set; for EVOLVE it is the time from the start of the process until the scores of the test set are available, which leaves out the computation of the metrics. Over the six benchmarks, the runs of \afs take 451\,s and those of EVOLVE 6{,}712\,s, fifteen times more. Most of the time of EVOLVE is training, which on SMD takes 4{,}650\,s, against 145\,s for the whole run of \afs. Training the reconstruction encoder (stage 1) takes about two thirds of the time of \afs; scoring the test set takes about one second for EVOLVE and is part of the feature extraction of \afs, which takes at most 22\,s. Genesis, the smallest dataset, is the exception: early stopping, which counts optimisation steps rather than epochs, lets the encoder and the forecasting head of \afs train for 13{,}000 steps each, and its run takes 115\,s against 28\,s for EVOLVE. We also measured the cost of inference on all fifteen datasets, for $F=128$ and one seed, on an NVIDIA RTX 4090. Scoring the whole test set takes between 0.03 and 1.3\,ms per origin (0.55\,ms on average), from MSL with one channel to CICIDS with 72, and at most 4.2\,s per dataset (SMD, 5{,}533 origins). In a streaming setting, where each new origin is scored as it arrives from a buffer with the last $T+L$ steps, of which the model uses the last $T$, the latency is 7.6 to 9.8\,ms per origin and barely depends on the number of channels, so \afs can issue a new risk forecast far faster than any of these series produces data. A complete run, training included, takes between one and eight minutes on this GPU.

\begin{table}[t]
\centering\footnotesize
\caption{Cost of one run, in seconds ($F=128$, seed 2021), measured one run at a time on an NVIDIA RTX 5090. Train steps: length of the training part, including the 20\,\% used for validation. \afs: stage 1 (reconstruction encoder) and whole run, from loading the data to saving the test scores. EVOLVE: training and time until the test scores are available, without the computation of the metrics. Ratio: total of \afs over total of EVOLVE. Totals are computed before rounding.}\label{S:tab:cost}
\fitbox{%
\begin{tabular}{lrrrrrrr}
\toprule
 & & & \multicolumn{2}{c}{\afs} & \multicolumn{2}{c}{EVOLVE} & \\
\cmidrule(lr){4-5}\cmidrule(lr){6-7}
Dataset & Channels & Train steps & Stage 1 & Total & Training & Total & Ratio \\
\midrule
Genesis & 18 & 3{,}604 & 86 & 115 & 23 & 28 & 4.11 \\
MSL & 1 & 58{,}317 & 33 & 50 & 351 & 356 & 0.14 \\
GECCO & 9 & 69{,}260 & 20 & 35 & 429 & 433 & 0.08 \\
SWAN & 38 & 60{,}000 & 20 & 40 & 393 & 397 & 0.10 \\
PSM & 25 & 132{,}481 & 43 & 65 & 838 & 842 & 0.08 \\
SMD & 38 & 708{,}405 & 103 & 145 & 4{,}650 & 4{,}656 & 0.03 \\
\midrule
Total & & & 305 & 451 & 6{,}684 & 6{,}712 & 0.07 \\
\bottomrule
\end{tabular}
}
\end{table}

\section{Case study: fault precursors in a particle accelerator}\label{S:sec:accelerator}

In particle accelerators, unplanned interruptions are costly and monitoring data are abundant. At the Spallation Neutron Source (SNS) of Oak Ridge National Laboratory, high-voltage converter modulators (HVCM) deliver the pulsed power of the klystrons that feed the radio-frequency system of the linear accelerator, and their faults interrupt beam operation \cite{s:radaideh2022dsp,s:radaideh2022dib}. Machine learning for these systems has so far been approached as the detection or classification of abnormal pulses \cite{s:radaideh2022dsp,s:radaideh2023ijphm}, and related work at SNS predicts errant beam pulses from the preceding pulse \cite{s:rajput2024errant}. We use a public HVCM dataset to test whether \afs, unchanged, flags fault precursors promptly and persistently in this setting. The precursors are degradations induced by the experimenters, so the task is the detection of a sustained abnormal state and the forecast of its persistence, not the anticipation of a fault.

Next, we describe the data (\cref{S:sec:rftf-data}), the formulation (\cref{S:sec:rftf-formulation}), the metrics (\cref{S:sec:rftf-metrics}), the results (\cref{S:sec:rftf-results}) and the scope of this case study (\cref{S:sec:rftf-scope}).

\subsection{Data}\label{S:sec:rftf-data}
The dataset of the SNS RF Test Facility (RFTF) \cite{s:radaideh2023dib} contains 21 experiments recorded in July 2022 on an HVCM that reproduces the operating conditions of SNS. In each experiment, after 26 normal pulses (182\,s), a degradation was introduced progressively, in successive adjustments that combine magnetic flux compensation and changes in the start pulse width; it degrades waveform characteristics such as the output voltage and current without reaching a breakdown, and every pulse from that point is labelled as a fault precursor \cite{s:radaideh2023dib,s:radaideh2023ijphm}. One pulse is recorded every 7\,s, and each record contains 12 waveforms of 1.5\,ms sampled every 400\,ns (3{,}753 samples): currents of the six insulated-gate bipolar transistors (IGBT), modulator current and voltage, magnetic flux of the three phases and capacitor bank voltage. The dataset also provides 5{,}000 normal pulses for training. We verified that none of the 2{,}112 test pulses appears in the training files.

\subsection{Formulation}\label{S:sec:rftf-formulation}
We build a pulse-stream series in which each waveform is reduced to 32 points by block averaging (117 samples, 46.8\,$\mu$s per point) and consecutive pulses are concatenated, so that the series has $C=12$ channels and one pulse every 32 steps. The protocol of Section~2.3 of the article is applied without changes: the history of $T=96$ steps covers the last three pulses (21\,s), and the horizons $F\in\{32,64,128,192\}$ correspond to the next 1, 2, 4 and 6 pulses, that is, warnings from 7 to 42\,s ahead. The training part is the stream of the 5{,}000 normal pulses (160{,}000 steps; the last 20\,\% is the validation split), and the test part is the sequence of the 21 experiments (67{,}584 steps). The split is by complete experiment, never by pulse, and test steps whose history and target belong to different experiments (\rftfmasked\ of the scored steps) are excluded from the evaluation. Neither \afs nor EVOLVE was modified or tuned for this case: both use the same hyperparameters as on the benchmarks (EVOLVE with the MSL configuration) and three seeds.

\subsection{Metrics}\label{S:sec:rftf-metrics}
The precursor covers 74.1\,\% of the test pulses and forms, in each experiment, a single segment that lasts until the end. The VUS window of the protocol, twice the median anomaly length (4{,}800 steps), is then longer than any experiment, and uniform random scores obtain a VUS-ROC of \rftfrandvus. We therefore also report the point-wise AUC-ROC and AUC-PR, give uniform random scores as reference, and measure the early warning directly. For each origin, the warning value is the mean predicted risk over the horizon, and a warning is issued when it exceeds a threshold. We use two thresholds for each run: the 99th percentile of the warning values on the validation origins, which contain only normal training pulses and can therefore be set before deployment; and, to compare the methods at the same false-alarm budget, the 95th percentile of the warning values of the origins before the onsets, which gives between 5.2 and 6.3\,\% false warnings depending on the horizon. For each experiment we compute four quantities: (i) the false-warning rate, the fraction of the origins whose whole horizon precedes the onset of the precursor that issue a warning; (ii) whether any warning is issued at or after the onset; (iii) the coverage, the fraction of origins at or after the onset that issue a warning; and (iv) the delay between the onset and the first warning at or after it, set to the time until the end of the experiment when there is none. Since the origins are $F$ steps apart, the delay is measured with a resolution of $F/32$ pulses, that is, one pulse (7\,s) at $F=32$.

\begin{table*}[t]
\centering\footnotesize
\caption{Fault precursors in the SNS RF Test Facility (21 experiments; average of four horizons, mean $\pm$ standard deviation over three seeds). Scores: point-wise AUC-ROC and AUC-PR on the test steps. Threshold from normal validation pulses: false warnings, fraction of the origins before the onset of the precursor whose warning exceeds the 99th percentile of the validation warnings; warned, experiments with a warning at or after the onset (out of 21); coverage, fraction of the origins at or after the onset that issue a warning; delay, median time from the onset to the first warning, counting the rest of the experiment when there is none. 5\,\% false warnings: the same quantities with the 95th percentile of the warnings of the origins before the onsets as threshold (5.2 to 6.3\,\% false warnings, depending on the horizon), chosen on the test set and therefore not deployable. Z-score: mean over channels of the squared deviation from the normal training pulses, averaged over the last pulse of the history and held over the horizon. Best value of EVOLVE and \afs in bold.}\label{S:tab:rftf}
\fitbox{%
\begin{tabular}{lccccccccc}
\toprule
 & \multicolumn{2}{c}{Scores} & \multicolumn{4}{c}{Threshold from normal validation pulses} & \multicolumn{3}{c}{5\,\% false warnings} \\
\cmidrule(lr){2-3}\cmidrule(lr){4-7}\cmidrule(lr){8-10}
Method & AUC-ROC & AUC-PR & False w. (\%) & Warned & Coverage (\%) & Delay (s) & Warned & Coverage (\%) & Delay (s) \\
\midrule
Uniform random scores & 49.9\,{\scriptsize$\pm$0.3} & 77.1\,{\scriptsize$\pm$0.2} & 0.8\,{\scriptsize$\pm$0.6} & 5.1\,{\scriptsize$\pm$2.6} & 0.9\,{\scriptsize$\pm$0.3} & 451\,{\scriptsize$\pm$40} & 14.8\,{\scriptsize$\pm$1.8} & 5.0\,{\scriptsize$\pm$1.2} & 236\,{\scriptsize$\pm$55} \\
EVOLVE (official code) & 52.8\,{\scriptsize$\pm$0.3} & 79.0\,{\scriptsize$\pm$0.2} & \textbf{2.0\,{\scriptsize$\pm$1.0}} & 15.7\,{\scriptsize$\pm$2.5} & 15.1\,{\scriptsize$\pm$4.8} & 234\,{\scriptsize$\pm$76} & 19.4\,{\scriptsize$\pm$1.3} & 24.5\,{\scriptsize$\pm$2.9} & 126\,{\scriptsize$\pm$55} \\
EVOLVE without per-window normalisation & 71.2\,{\scriptsize$\pm$5.0} & 89.1\,{\scriptsize$\pm$2.5} & 2.1\,{\scriptsize$\pm$0.8} & 20.2\,{\scriptsize$\pm$0.7} & 68.6\,{\scriptsize$\pm$12.6} & 105\,{\scriptsize$\pm$43} & 20.6\,{\scriptsize$\pm$0.4} & 73.3\,{\scriptsize$\pm$11.2} & 68\,{\scriptsize$\pm$22} \\
Z-score of the last pulse, held & 84.7\,{\scriptsize$\pm$0.0} & 96.2\,{\scriptsize$\pm$0.0} & 1.4\,{\scriptsize$\pm$0.0} & 21.0\,{\scriptsize$\pm$0.0} & 81.2\,{\scriptsize$\pm$0.0} & 28\,{\scriptsize$\pm$0} & 21.0\,{\scriptsize$\pm$0.0} & 83.0\,{\scriptsize$\pm$0.0} & 21\,{\scriptsize$\pm$0} \\
\afs & \textbf{76.1\,{\scriptsize$\pm$1.0}} & \textbf{90.5\,{\scriptsize$\pm$0.4}} & 4.1\,{\scriptsize$\pm$3.8} & \textbf{21.0\,{\scriptsize$\pm$0.0}} & \textbf{98.5\,{\scriptsize$\pm$0.3}} & \textbf{14\,{\scriptsize$\pm$0}} & \textbf{21.0\,{\scriptsize$\pm$0.0}} & \textbf{98.7\,{\scriptsize$\pm$0.1}} & \textbf{13\,{\scriptsize$\pm$1}} \\
\quad persistence only & 83.8\,{\scriptsize$\pm$2.5} & 94.7\,{\scriptsize$\pm$0.6} & 1.9\,{\scriptsize$\pm$0.1} & 21.0\,{\scriptsize$\pm$0.0} & 98.6\,{\scriptsize$\pm$0.0} & 14\,{\scriptsize$\pm$0} & 21.0\,{\scriptsize$\pm$0.0} & 98.8\,{\scriptsize$\pm$0.1} & 12\,{\scriptsize$\pm$0} \\
\quad held state, no risk head & 98.4\,{\scriptsize$\pm$0.1} & 99.6\,{\scriptsize$\pm$0.0} & 2.0\,{\scriptsize$\pm$0.1} & 21.0\,{\scriptsize$\pm$0.0} & 98.6\,{\scriptsize$\pm$0.0} & 14\,{\scriptsize$\pm$0} & 21.0\,{\scriptsize$\pm$0.0} & 98.8\,{\scriptsize$\pm$0.1} & 12\,{\scriptsize$\pm$0} \\
\bottomrule
\end{tabular}
}
\end{table*}

\begin{figure*}[t]
\centering
\includegraphics[width=\textwidth]{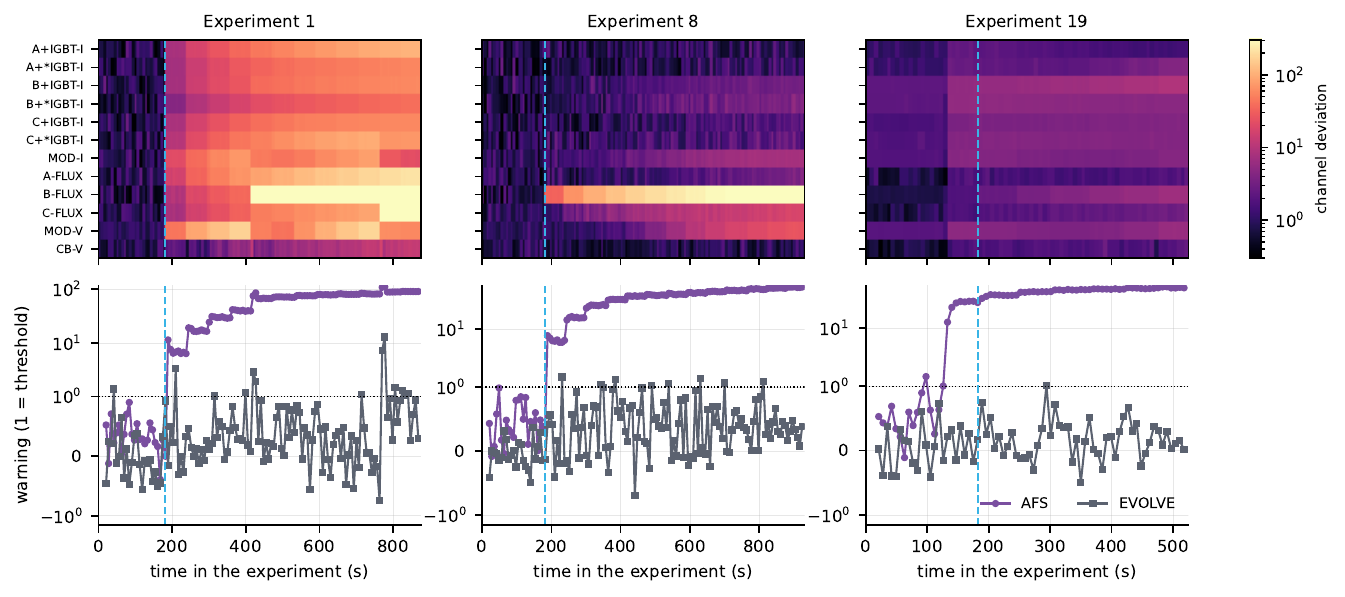}
\caption{Three experiments of the SNS RF Test Facility. Top: deviation of each waveform from the first 26 pulses of the experiment (root mean square over the pulse, in units of the standard deviation of those pulses; for visualisation only). Bottom: warning value of \afs and EVOLVE at each origin for $F=\rftffigF$ (seed 2021), rescaled with the validation split of each method so that 0 is the median and 1 is the alarm threshold (99th percentile; symmetric logarithmic scale). The dashed line marks the labelled onset of the precursor. In experiment 19 the waveforms already change eight pulses (56\,s) before the labelled onset; the warnings issued from that point count as false warnings in \cref{S:tab:rftf}. Channel names as in the dataset \cite{s:radaideh2023dib}. Seed 2021 is the seed with the most false warnings.}\label{S:fig:rftf}
\end{figure*}

\subsection{Results}\label{S:sec:rftf-results}
\Cref{S:tab:rftf} and \cref{S:fig:rftf} show a clear separation between \afs and the official EVOLVE code. EVOLVE is close to uniform random scores in point-wise AUC-ROC (52.8 against 49.9), whereas \afs reaches 76.1; under the VUS of the protocol, every score is close to the maximum: with the evaluation code of EVOLVE, its twelve runs obtain a VUS-ROC between 93.4 and 93.9, and with the boundary mask of the other metrics, at $F=32$, uniform random scores obtain 94.0 and \afs 97.2 (seed 2021), which confirms that VUS hardly separates the methods in this setting. With the threshold set on normal validation pulses, \afs warns after the onset in all 21 experiments in every run, keeps the warning active in 98.5\,\% of the origins after the onset and issues the first warning a median of 14\,s after the onset (7\,s at $F=32$). EVOLVE warns in 15.7 of the 21 experiments on average, covers 15.1\,\% of the origins after the onset and has a median delay of 234\,s. The validation threshold is too low for \afs: its warnings exceed it in 4.1\,\% of the origins before the onset (1.9--3.8\,\% at $F\le128$ and 9.0\,\% at $F=192$, and 8.5\,\% with seed 2021 against 1.9 and 2.0\,\% with the other seeds), that is, 8.6 false warnings per hour of normal operation, with at least one in 4.2 of the 21 experiments on average, against 2.0\,\% and 3.9 per hour for EVOLVE: the normal validation pulses vary very little, and the normal pulses at the start of the experiments are slightly shifted with respect to them. At an equal rate of about 5\,\% false warnings, \afs covers 98.7\,\% of the origins after the onset with a median delay of 13\,s, against 24.5\,\% and 126\,s for EVOLVE and 5.0\,\% and 236\,s for random scores.

What this task requires is to score the state of the history against the normal training pulses and to keep it; neither the risk head nor the forecast uncertainty of \afs is needed. Holding the state of the two detectors over the horizon, without any risk head, gives a point-wise AUC-ROC of 98.4, and the persistence term alone 83.8, against 76.1 for the full model: the correction and the uncertainty add variation that lowers the ranking of precursor steps and raises the false warnings with the validation threshold (4.1\,\% against 2.0 and 1.9\,\%), although all three warn in every experiment with both thresholds. Most of the failure of EVOLVE comes from its normalisation. Its forecaster normalises each input window by its own mean and standard deviation, as in reversible instance normalisation \cite{s:kim2022revin}, so that a sustained change of level, once it fills the history window, no longer differs from normal operation, and only the windows that contain the onset produce isolated peaks of disagreement among the trajectories (bottom row of \cref{S:fig:rftf}). Run without this normalisation, EVOLVE reaches a point-wise AUC-ROC of 71.2 instead of 52.8 and, at 5\,\% false warnings, covers 73.3\,\% of the origins after the onset instead of 24.5\,\%, with a median delay of 68\,s; it remains below \afs (76.1, 98.7\,\% and 13\,s). A trivial detector makes the same point from the other side: the squared deviation of the last pulse from the normal training pulses, held over the horizon, obtains an AUC-ROC of 84.7, warns in all 21 experiments with its validation threshold and covers 81.2\,\% of the origins after the onset with a median delay of 28\,s. What separates the methods in this case is whether they score the state against normal data, and \afs does so with fewer missed origins than the z-score and a shorter delay. The quality of the warnings of \afs depends on how many pulses the history covers: with 16 points per pulse (six pulses of history) it obtains an AUC-ROC of 81.6 and a coverage of 97.2\,\%, and with 64 points (one and a half pulses) 65.2 and 85.5\,\%; it warns in all 21 experiments in both cases.

\subsection{Scope}\label{S:sec:rftf-scope}
The onset of the degradation is set by the experimenters and cannot be anticipated from the preceding pulses; what a predictor can do is recognise the precursor as soon as it is visible and forecast that the next pulses will remain abnormal. The case study therefore illustrates a failure mode of window-normalised forecasters and the value of scoring against normal data, rather than early warning of faults. The operational HVCM dataset of SNS \cite{s:radaideh2022dib} records isolated pulses before real faults and periodic normal snapshots, without a continuous history, and therefore does not support the TSAP formulation used here. A supervised ensemble trained with labelled precursor pulses detects the precursor in 20 of the 21 RFTF experiments \cite{s:radaideh2023ijphm}; \afs is trained on normal pulses only and uses no labels, so the two results are not directly comparable.

\end{document}